\documentclass[lettersize,journal]{IEEEtran}
\usepackage{amsmath,amsfonts}
\usepackage{array}      %
\usepackage{booktabs}   %
\usepackage{textcomp}
\usepackage{stfloats}   %
\usepackage{url}
\usepackage{graphicx}
\usepackage{cite}
\usepackage{xcolor}
\usepackage{longtable}
\usepackage{needspace}
\usepackage{orcidlink}   %
\hypersetup{hidelinks}   %
\newif\ifauthorphotos \authorphotostrue
\newcommand{\authorbio}[3]{%
  \ifauthorphotos
    \begin{IEEEbiography}[{\IfFileExists{#1}%
      {\includegraphics[width=1in,height=1.25in,clip,keepaspectratio]{#1}}%
      {\fbox{\parbox[c][1.2in][c]{0.93in}{\centering\footnotesize photo}}}}]{#2}#3%
    \end{IEEEbiography}%
  \else
    \begin{IEEEbiographynophoto}{#2}#3\end{IEEEbiographynophoto}%
  \fi}

\newcommand{\mainref}[2]{\ref{#1}}
\newcommand{\coderepo}{\url{https://github.com/EmirMontazeri/LoRA-DINO}}

\begin{document}

\bstctlcite{IEEEexample:BSTcontrol}

\title{What Validation Misses: Evaluating Low-Rank Adaptation of DINOv2 for Aerial Semantic Segmentation}

\author{Amirmohammad~Montazeri\,\orcidlink{0009-0000-1199-3544},
        L.~Minh~Dang\,\orcidlink{0000-0001-7691-3453},
        and Hyeonjoon~Moon\,\orcidlink{0000-0001-7668-3838}%
\thanks{This work has been submitted to the IEEE for possible publication. Copyright may be transferred without notice, after which this version may no longer be accessible.}%
\thanks{This work was supported by Basic Science Research Program through the National Research Foundation of Korea (NRF) funded by the Ministry of Education (2020R1A6A1A03038540). (Corresponding
author: Hyeonjoon Moon.)}
\thanks{A.~Montazeri and H.~Moon are with the Department of Computer Science and Engineering, Sejong University, Seoul 05006, South Korea (e-mail: a.montazeri@sju.ac.kr;
hmoon@sejong.ac.kr).}%
\thanks{L.~M.~Dang is with Ho Chi Minh City Open University, Ho Chi Minh City, Vietnam (e-mail: minh.dlien@ou.edu.vn).}%
}

\markboth{}%
{Montazeri \MakeLowercase{\textit{et al.}}: What Validation Misses}

\maketitle

\begin{abstract}
Foundation models such as DINOv2 are adapted to aerial image segmentation by full
or parameter-efficient fine-tuning, such as low-rank adaptation (LoRA). Choices
between them are usually made, and often reported, on validation, because benchmarks
such as LoveDA withhold test labels. We test whether validation
conclusions hold on held-out test areas by adapting a frozen DINOv2 with LoRA,
varying rank, backbone size, labeled fraction and decoder head, against full
fine-tuning. Configurations are trained three times, and all 103 LoveDA runs are
scored on the official test server, none chosen on test. On LoveDA test,
validation conclusions about small differences fail: each rank doubling adds 0.41
points of mean intersection over union on validation but 0.06 on test, full
fine-tuning, below LoRA on validation, is 0.98 points above it on test, and LoRA's
gain over the frozen model no longer grows with model size. Validation and test
scores correlate at 0.80 across all runs but 0.05 within the rank sweep:
validation separates large differences, not the small ones that decide adaptation
choices; these should be selected on validation and confirmed with repeated test
runs. On test, adapting at all, a
larger backbone rather than a larger adapter, and more labels still help. On
iSAID, with many small objects and validation labels only, adaptation adds 7.4 to
13.0 points; resolution limits small objects, context large ones. Stronger decoder
heads help frozen features far more than adapted ones. We also measure six
evaluation pitfalls. Code and run records are available at {\coderepo}.

\end{abstract}


\section{Introduction}\label{sec:intro}

\IEEEPARstart{V}{ision} foundation models such as DINOv2~\cite{oquab2024dinov2}
provide features that transfer to new tasks without fine-tuning, and remote
sensing segmentation increasingly builds on them (Section~\ref{sec:related}). Such
a model can be kept frozen under a trained decoder head, adapted with a
parameter-efficient fine-tuning (PEFT) method such as low-rank adaptation
(LoRA)~\cite{hu2022lora}, which trains a low-rank update to frozen weights, or
fully fine-tuned. Frozen DINOv2 is already a strong starting point for aerial
images~\cite{LUO2025domain}, so the practical questions are whether adapting it
pays, how much capacity an adapter needs, and whether full fine-tuning is worth
its cost.

These choices are usually made, and often reported, on validation data: the
land-cover benchmark LoveDA~\cite{wang2021loveda} withholds its test labels and
scores test predictions only on a server~\cite{XU2022codebench}, and many papers
report validation results instead (Section~\ref{sec:related-eval}). Whether this
matters depends on the size of the differences. On new test sets for CIFAR-10 and
ImageNet, accuracy fell by 3 to 15 and by 11 to 14 percentage points, yet the
relative order of the models, which differed widely in accuracy, was almost
exactly preserved~\cite{recht2019imagenet}. Adaptation choices for one backbone,
such as the LoRA rank, change the mean intersection over union (mIoU) by a few
points or less, and LoveDA's training, validation and test areas are spatially
independent~\cite{wang2021loveda}. We ask whether validation conclusions about
such choices hold on these held-out areas.

We adapt a frozen DINOv2 base vision transformer (ViT-B/14) ~\cite{dosovitskiy2020vit} with
registers~\cite{darcet2024visionregisters} using LoRA on the query and value
projections, and vary the rank from 1 to 32, the backbone size, the labeled
fraction and the decoder head, with full fine-tuning as the reference.
Configurations are trained three times and evaluated at their final epoch, and all
103 LoveDA runs that the server can score are reported, none chosen on test.
iSAID~\cite{zamir2019isaid} is the second dataset because its small objects in
large scenes test the 14-pixel token grid in a way LoveDA's land cover does not;
its test labels are not public, so we state its results as validation evidence
and weigh them against the validation-test shifts measured on LoveDA
(Section~\ref{sec:isaid-capacity}).

\begin{figure}[!t]
\centering
\includegraphics{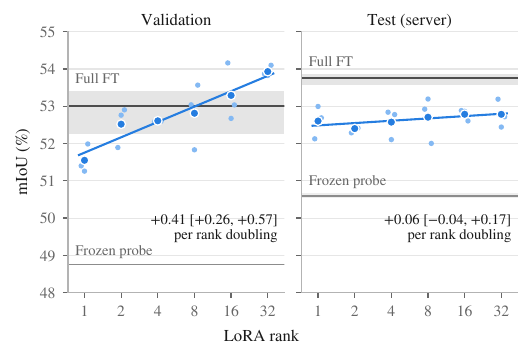}
\caption{LoveDA mIoU against LoRA rank (ViT-B/14) on validation (left) and test
(right). Small dots: runs; large dots: means; line: least-squares fit on
$\log_2 r$ over the 18 runs, with its slope per doubling and 95\% interval. Gray
bands: the frozen-probe and full fine-tuning runs.}
\label{fig:rank}
\end{figure}

On LoveDA test, three conclusions that validation supports do not hold
(Section~\ref{sec:loveda-gap}): each doubling of the rank adds $+0.41$ mIoU on
validation but $+0.06$ on test (Fig.~\ref{fig:rank}); full fine-tuning scores
$0.93$ below LoRA $r=32$ on validation but $0.98$ above it on test; and LoRA's
gain over the frozen probe grows with the backbone on validation only. Validation
and test mIoU correlate at 0.80 across all 103 runs, which span 11 points on
validation, but at 0.05 within the rank sweep, which spans 3: validation ranks
large differences, not the small ones that separate adaptation choices.

This paper makes four contributions. First, it measures how far LoveDA validation
conclusions about adaptation carry over to held-out test areas: 6 of the 17
conclusions we check are not seen on test (Table~\ref{tab:ledger}), and
Section~\ref{sec:disc-pitfalls} sizes six evaluation pitfalls. Second, it
identifies what does hold on test: adapting at all ($+2.00$ mIoU over the probe at
$r=1$), backbone size rather than adapter rank ($+1.93$ from ViT-B to ViT-L,
against $+0.18$ from $r=1$ to $r=32$), more labels, and full fine-tuning ahead of
LoRA. Third, it shows on iSAID, as validation evidence, that adaptation adds 7.4
to 13.0 mIoU over the probe and that the token grid limits small objects while
context limits large ones (Section~\ref{sec:isaid}). Fourth, it locates the
remaining ceiling in the features rather than the decoder: stronger heads help
frozen features much more than LoRA, and most errors on the non-background classes
are pixels predicted as background (Section~\ref{sec:heads}).

\begin{table*}[!t]
\centering
\caption{LoveDA validation conclusions checked on test. $\Delta$: mIoU of a minus
b with a Welch 95\% interval; slopes per rank doubling with a $t$ interval;
$^{\uparrow}$/$^{\downarrow}$: all three runs of a above/below all three of b. A
conclusion holds if both intervals agree (same sign, or neither excludes zero)
and is validation-only if the difference vanishes, reverses or appears only on
test. Backbone gains use one batch-8 probe run per backbone; label rows count
chains or same-image pairs.}
\label{tab:ledger}
\small
\begin{tabular}{@{}llll@{}}
\toprule
Comparison (a $-$ b) & Validation $\Delta$ [95\% CI] & Test $\Delta$ [95\% CI] & On test \\
\midrule
\multicolumn{4}{@{}l}{\textit{Adaptation and capacity}} \\
LoRA r1 $-$ frozen probe & +2.79 [+1.84, +3.75]$^{\uparrow}$ & +2.00 [+0.94, +3.06]$^{\uparrow}$ & holds \\
LoRA r8 $-$ frozen probe & +4.06 [+1.85, +6.27]$^{\uparrow}$ & +2.11 [+0.58, +3.63]$^{\uparrow}$ & holds \\
Rank r1--r32, slope per doubling & +0.41 [+0.26, +0.57] & +0.06 [$-$0.04, +0.17] & validation-only \\
LoRA r32 $-$ r1 & +2.38 [+1.54, +3.22]$^{\uparrow}$ & +0.18 [$-$0.76, +1.12] & validation-only \\
Full FT $-$ LoRA r32 & $-$0.93 [$-$2.41, +0.56]$^{\downarrow}$ & +0.98 [+0.19, +1.78]$^{\uparrow}$ & validation-only \\
ViT-L $-$ ViT-B, LoRA r32 (batch 8) & +1.39 [+0.53, +2.26]$^{\uparrow}$ & +1.93 [+1.44, +2.43]$^{\uparrow}$ & holds \\
LoRA gain grows S $<$ B $<$ L (r32, batch 8) & +2.74 / +4.24 / +5.05 & +2.88 / +1.65 / +2.92 & validation-only \\
\multicolumn{4}{@{}l}{\textit{Labels (nested chains)}} \\
5\% $\rightarrow$ 100\% of labels, gain $>$ 0 & 6/6 chains & 6/6 chains & holds \\
LoRA r32 $>$ r1 at the same images & 15/15 pairs & 8/15 pairs & validation-only \\
\multicolumn{4}{@{}l}{\textit{Heads, head layers, loss}} \\
MLP $-$ linear head, frozen & +0.91 [+0.57, +1.26]$^{\uparrow}$ & +1.33 [+0.71, +1.96]$^{\uparrow}$ & holds \\
MLP + context $-$ linear head, frozen & +1.33 [+0.62, +2.04]$^{\uparrow}$ & +1.78 [+1.18, +2.38]$^{\uparrow}$ & holds \\
MLP $-$ linear head, LoRA r8 & +0.09 [$-$2.04, +2.21] & $-$0.08 [$-$1.36, +1.19] & holds \\
MLP + context $-$ linear head, LoRA r8 & $-$0.09 [$-$1.99, +1.82] & +0.07 [$-$1.21, +1.34] & holds \\
Layers 3/6/9/12 $-$ last layer, LoRA r8 & +0.15 [$-$1.66, +1.97] & +0.10 [$-$1.38, +1.57] & holds \\
CE + 0.5 Lov\'{a}sz $-$ CE, LoRA r8 & +0.34 [$-$1.91, +2.60] & $-$0.03 [$-$1.41, +1.36] & holds \\
\multicolumn{4}{@{}l}{\textit{Placement}} \\
q/k/v/o r8 $-$ q/v r16 (matched params) & +0.27 [$-$1.43, +1.97] & +0.39 [+0.03, +0.75]$^{\uparrow}$ & validation-only \\
\multicolumn{4}{@{}l}{\textit{Urban $\rightarrow$ Rural (server scores both domains together)}} \\
Rank r1--r32, slope per doubling & +0.21 [$-$0.25, +0.67] & -- & untestable \\
\bottomrule
\end{tabular}

\end{table*}

\section{Related Work}\label{sec:related}

\subsection{PEFT for Vision Foundation Models}\label{sec:related-peft}

LoRA~\cite{hu2022lora} adapts a frozen weight matrix with a trainable low-rank
update. Its usual scaling divides the update by the rank, which slows
learning at high ranks; rsLoRA divides by the square root of the rank
instead~\cite{kalajdzievski2023rankFT}. How PEFT compares with full fine-tuning
depends on the setting: in domain-generalized segmentation of driving scenes, the
PEFT method Rein surpasses full fine-tuning of vision foundation
models~\cite{wei2024domain}, whereas in language models LoRA learns less than full
fine-tuning but also forgets less~\cite{biderman2024lora}. In remote sensing,
adapters designed for foundation models report accuracy close to full
fine-tuning, and above it on some datasets, while training 0.7--5.4\% of the
parameters~\cite{hu2024AiRs,dong2024UPetu,hu2024TEA}, and LoRA matches or exceeds
full fine-tuning on several Earth-observation
datasets~\cite{marti2026FTsmarter}. For cross-domain segmentation,
Earth-Adapter~\cite{hu2026earth}, CrossEarth-Gate~\cite{Cao2026crossrearth},
Bridge~\cite{wang2026Bridge} and D2FT-Net~\cite{shen2026d2ft} add modules
designed for remote sensing images to foundation models such as DINOv2. These
works propose new methods; we ask what plain LoRA adds to a frozen DINOv2, and
which of its effects hold on held-out test areas.

\subsection{DINOv2 in Remote Sensing}\label{sec:related-dinov2}

DINOv2~\cite{oquab2024dinov2} trains vision transformers without labels on 142
million curated natural images, and its features can be used without
fine-tuning; register tokens remove high-norm artifact tokens from its feature
maps and improve dense prediction~\cite{darcet2024visionregisters}. Among
foundation models compared for cross-domain remote sensing segmentation, frozen
DINOv2 ViT-L performed best, and frozen models outperformed fully fine-tuned
ones~\cite{LUO2025domain}. Archaeoscape~\cite{perron2024archaeoscape} adapted
DINOv2 ViT-S with LoRA at several ranks on aerial images with LiDAR elevation:
lower ranks did best, and all stayed behind full fine-tuning. On LoveDA test,
too, higher ranks do not help and full fine-tuning leads
(Section~\ref{sec:loveda}). Models pretrained on remote sensing images, such as
RingMo~\cite{sun2023ringmo}, RVSA~\cite{wang2023plainT}, MTP~\cite{wang2024mtp}
and SelectiveMAE~\cite{Wang2025masked}, are the alternative, and
DINOv3~\cite{simeoni2025dinov3} adds weights pretrained on 493 million satellite
images. We keep DINOv2 because our
question concerns adaptation and its evaluation rather than the best backbone
(Section~\ref{sec:disc-limits}).

\subsection{Evaluation Practice in RS Segmentation}\label{sec:related-eval}

Remote sensing data are spatially dependent, so accuracy measured near the
training samples overstates accuracy elsewhere~\cite{karasiak2022spatial}, and a
model's validated performance holds only where the inputs resemble its training
data~\cite{meyer2021unknown}. Benchmarks of geospatial foundation models find
evaluation inconsistent across studies~\cite{marsocci2026pangaea} and recommend
confidence intervals over repeated runs~\cite{lacoste2023geobench}, and how a
model is selected is part of the method~\cite{gulrajani2021domain}.

LoveDA's test labels are withheld~\cite{wang2021loveda,XU2022codebench}, and
published work, including in IEEE TGRS, handles this in three ways. Several
studies evaluate on Val and say
so~\cite{zhu2024samba,zhu2024segLSTM,Wasalathilaka2026benchmark,hu2026earth};
DSCT~\cite{dong2023distilling} uses Val for testing, and SAM-Assisted
segmentation~\cite{ma2024SAMassisted} reports the official Urban Val as its test
set. FreDNet~\cite{li2026denoising} re-splits the dataset into its own training,
validation and test sets, and DecoupleNet~\cite{lu2024decouplenet} scores its
test predictions on the server. Validation and test can also rank models
differently: on UAVid, pretrained baselines that trail a model on validation
match or exceed it on the official test split~\cite{jeong2026DRSCA}. To our
knowledge, what reporting Val instead of test changes has not been measured;
Section~\ref{sec:loveda-gap} measures it.

\section{Setup and Evaluation Protocol}\label{sec:setup}

\subsection{Datasets and Metrics}\label{sec:data}

LoveDA~\cite{wang2021loveda} contains 5,987 images of $1024\times1024$ pixels
(0.3~m) from urban and rural areas of Nanjing, Changzhou and Wuhan, labeled with
seven land-cover classes, background included. Its Train (2,522 images), Val
(1,669) and Test (1,796) splits come from disjoint areas; the test labels are
withheld, and test predictions are scored by the official server on
Codabench~\cite{XU2022codebench}. iSAID~\cite{zamir2019isaid} labels 15 object
classes, such as ships, planes, vehicles and sports fields, against a background
class in 2,806 aerial images of widely varying size. Its test labels are not
public, so we train on its 1,411 training images and report on its 458 validation
images.

Images are evaluated as $518\times518$ tiles on a regular grid flush with the
image border; where tiles overlap, each pixel is scored once, and the LoveDA test
maps are stitched the same way. The mIoU is computed from one confusion matrix
over the whole set; on LoveDA test it is the server's mean over all seven classes.
For iSAID we also report the mean over the 15 object classes (fg-mIoU). Tables~S1
and~S2 give the per-class IoU.

\subsection{Model and Adaptation}\label{sec:model}

The backbone is DINOv2 with registers~\cite{oquab2024dinov2,darcet2024visionregisters},
ViT-B/14 unless stated otherwise, loaded through
Transformers~\cite{wolf2020transformers}. A $518\times518$ tile gives
$37\times37$ patch tokens. A linear head maps each patch token of the last block,
after the final layer normalization, to class logits, which are upsampled
bilinearly to the tile; Section~\ref{sec:heads} compares larger heads. One screen
instead concatenates, along the channel dimension, the normalized patch tokens of
blocks 3, 6, 9 and 12 ($4\times768$ features per token) before the same linear
head, with no learned fusion weights.

The frozen probe trains only the head. LoRA~\cite{hu2022lora} also trains a
low-rank update of the query and value projections in every block, so that a
frozen weight $W_0\in\mathbb{R}^{d\times k}$ computes
\begin{equation}
W_0 x + \frac{\alpha}{\sqrt{r}}\,BAx, \qquad
A\in\mathbb{R}^{r\times k},\quad B\in\mathbb{R}^{d\times r}.
\label{eq:lora}
\end{equation}
$A$ is initialized randomly and $B$ at zero, so training starts from the frozen
model. The factor $\alpha/\sqrt{r}$ is the rank-stabilized
scaling~\cite{kalajdzievski2023rankFT}; with $\alpha=8$ and
$r\in\{1,2,4,8,16,32\}$, the scale of the update falls from 8 to 1.41 as the rank
grows. Full fine-tuning trains every backbone weight with the head. The
backbone-size study uses the ViT-S/14 and ViT-L/14 versions of the same model.

\subsection{Training}\label{sec:training}

All configurations share one recipe. Each epoch draws one random
$518\times518$ crop per LoveDA image, and one per $518\times518$ of image area on
iSAID, with random horizontal and vertical flips and ImageNet normalization. The
loss is pixel-wise cross-entropy; one screen adds the Lov\'{a}sz-Softmax
loss~\cite{Berman2018lovasz} with weight 0.5, computed per image over the classes
present in it and averaged over the batch. The loss is minimized with
AdamW~\cite{loshchilov2018decoupled} under a cosine decay to zero without
warm-up, in bfloat16 mixed precision. At batch size 32, the head learns at
$2\times10^{-3}$ (weight decay $10^{-4}$), LoRA at $2\times10^{-4}$ (none) and,
in full fine-tuning, the backbone at $10^{-5}$ (0.05); the backbone-size study
uses batch size 8 and divides the head and LoRA rates by four. Training lasts 30
epochs on LoveDA (2,340 steps) and 16 on iSAID; the label-fraction runs train for
proportionally more epochs. All training ran on one NVIDIA RTX 3090 Ti with a
lowered power limit, and every timing was measured at 292.5~W, which changes the
speed, not the computation (Table~S18).

\subsection{Evaluation Protocol}\label{sec:protocol}

Every model is trained on Train alone and evaluated with its final-epoch weights;
validation is logged but selects nothing~\cite{cawley2010overfitting}, and no
test-time augmentation is used. Apart from 12 urban-to-rural runs, which the
server cannot score because it scores urban and rural images together, we
submitted all 103 LoveDA runs and report every score; no configuration, seed or
checkpoint was chosen on test~\cite{gulrajani2021domain}.

The batch size, learning rates, $\alpha$ and epochs were set before these
experiments and never tuned; a later one-at-a-time check left them unchanged
(Table~S4). The full fine-tuning learning rate was chosen on Val from $10^{-5}$
and $5\times10^{-5}$, and the unselected value also scores above every LoRA
$r=32$ run on test (Table~S3). iSAID reuses the LoveDA settings. Its one
validation-based choice is the training length: one $r=8$ run each at 2, 4, 8 and
16 epochs gained less with every doubling ($+0.7$ mIoU for the last;
Table~S15), and since another doubling would double the cost of every run, the
iSAID results are at a fixed budget, not at convergence.

\subsection{Statistics and Reproducibility}\label{sec:stats}

Each configuration is trained three times (seeds 0--2) unless marked as a single
run. Runs of different configurations are independent, even at the same seed,
because the data order is drawn after the model is built. We compare two
configurations by the difference of their means with a Welch 95\%
interval~\cite{welch1947generalization} and show every
run~\cite{agarwal2021deer}. The rank trend is the least-squares slope on
$\log_2 r$ over the 18 rank-sweep runs. The label-fraction runs are the one
paired design: each seed's subsets are nested and shared by $r=1$ and $r=32$, so
we fit one slope per seed and test whether the three are equal with an $F$ test.
When all three runs of one configuration score above all three of another, we
report it without a test (with no true difference, its probability is 1/20 for a
direction fixed in advance). Every run records its code commit (Table~S17), and one script
builds every table and figure from these records; both are available with the code.

\section{LoveDA: Validation Versus Test}\label{sec:loveda}

\subsection{Validation and Test Disagree}\label{sec:loveda-gap}

Fig.~\ref{fig:rank} shows the rank sweep on both splits. On validation, mIoU
rises by $+0.41$ $[+0.26, +0.57]$ per rank doubling, and $r=32$ ends $+2.38$
$[+1.54, +3.22]$ above $r=1$. On test the slope is $+0.06$ $[-0.04, +0.17]$,
$r=32$ is $+0.18$ $[-0.76, +1.12]$ above $r=1$, and the six rank means lie within
0.4 mIoU of each other (52.40 to 52.78). The high ranks lose most from validation
to test: a run's test score minus its validation score averages $+1.05$ at $r=1$
but $-1.15$ at $r=32$ (Table~S7).

Table~\ref{tab:ledger} applies one rule to every LoveDA comparison in this paper:
a conclusion holds if the two 95\% intervals agree (the same sign, or neither
excludes zero), and it is validation-only if the validation result vanishes,
reverses or appears only on test. Of 17 conclusions, 10 hold, 6 are
validation-only and 1 cannot be tested. Besides the rank trend, the clearest
failure is full fine-tuning against LoRA $r=32$: all three full fine-tuning runs
score below all three LoRA runs on validation ($-0.93$ $[-2.41, +0.56]$) and
above them on test ($+0.98$ $[+0.19, +1.78]$). LoRA's gain over the probe grows
with the backbone on validation ($+2.74$, $+4.24$ and $+5.05$ for ViT-S, ViT-B
and ViT-L) but not on test ($+2.88$, $+1.65$, $+2.92$; one probe run per
backbone), and the matched-parameter placement screen shows the reverse case, a
difference seen on test only ($+0.39$ $[+0.03, +0.75]$). The urban-to-rural runs
cannot be tested, because the server scores urban and rural images together
(Table~S6).

Validation does rank runs correctly when they differ a lot. Over all 103
test-scored runs, whose validation mIoU spans 11.1 points, validation and test
mIoU correlate at 0.80, as in- and out-of-distribution accuracy usually do across
models~\cite{miller2021accuracy}; within the 18 runs of the rank sweep, which span
2.9 points, the correlation is 0.05. A narrower range lowers any correlation, but
the consequence is practical: among similar configurations, validation can select
the worst one. In the sensitivity check (Table~S4), the $r=1$ setting that scored
best on validation scored worst of the ten runs on test, an instance of
over-fitting the selection criterion~\cite{cawley2010overfitting}.

We cannot attribute the gap to one cause, but two facts fit it. Validation is the
noisier split: over the 18 full-data configurations, the pooled run-to-run
standard deviation (SD) is 0.61 mIoU on validation and 0.32 on test (Table~S7).
And the splits draw on different places~\cite[Table~8]{wang2021loveda}: Train has
no images from Changzhou, which supplies 53\% of Test, and Val rests on four
areas, one of which supplies 40\% of its images, whereas Test spans six. Where
nearby samples are alike, accuracy measured close to the training data overstates
accuracy elsewhere~\cite{karasiak2022spatial,meyer2021unknown}. We treat this as
a hypothesis (Section~\ref{sec:disc-limits}).

\subsection{What Holds on Held-Out Areas}\label{sec:loveda-hold}

Adapting the backbone at all is the largest effect that survives. On test, LoRA
$r=1$ scores $+2.00$ $[+0.94, +3.06]$ above the frozen probe and $r=8$ scores
$+2.11$ $[+0.58, +3.63]$, with all three runs above all three probe runs in both
cases: half to three quarters of the validation gains ($+2.79$ and $+4.06$).

\begin{figure}[!t]
\centering
\includegraphics{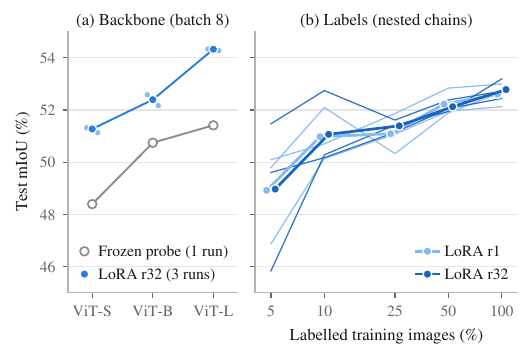}
\caption{LoveDA test mIoU. (a) Backbone size at batch size 8: frozen probe (one
run, hollow) and LoRA $r=32$ (three runs, line through the means). (b) Share of
labeled Train images (log axis): thin lines are the three nested chains and thick
lines their mean, for $r=1$ (light) and $r=32$ (dark); the 100\% points are the
rank-sweep runs.}
\label{fig:scale}
\end{figure}

Capacity matters in the backbone rather than in the adapter
(Fig.~\ref{fig:scale}(a)). At batch size 8, LoRA $r=32$ scores 51.27, 52.40 and
54.33 mIoU with ViT-S, ViT-B and ViT-L (three runs each, SD at most 0.21), and
ViT-L is $+1.93$ $[+1.44, +2.43]$ above ViT-B, whereas raising the rank of ViT-B
from 1 to 32 at batch size 32 adds $+0.18$ $[-0.76, +1.12]$. Full fine-tuning of
ViT-B scores $+0.98$ $[+0.19, +1.78]$ above LoRA $r=32$ ($53.77 \pm 0.18$ against
$52.78 \pm 0.38$), and its unselected learning rate also scores above every
$r=32$ run (Section~\ref{sec:protocol}), in line with evidence from language models that
LoRA learns less than full fine-tuning~\cite{biderman2024lora};
Section~\ref{sec:disc-published} discusses remote sensing results that point the
other way.

More labels help in every chain (Fig.~\ref{fig:scale}(b)). In each of the six
nested chains (three seeds, at $r=1$ and $r=32$), test mIoU is higher with all
the labels than with 5\% of them, by $+1.25$ to $+7.36$, and 25\% of the labels
already gives 95.5--98.0\% of the full-data score (Table~S5). Fitting each
chain's slope on $\log_2$ of the fraction~\cite{sun2017revisiting}, the chains
gain $+0.18$ to $+1.49$ mIoU per doubling; for $r=32$ the slopes differ
($F(2,9)=7.4$, $p=0.012$; for $r=1$, $F=1.7$, $p=0.23$), so we report no common
rate. At 5\% of the labels the three $r=32$ chains span 5.6 mIoU, against 0.7
with all of them. Rank does not interact with the amount of labels on test
either: $r=32$ scores above $r=1$ on the same images in 15 of 15 pairs on
validation but in 8 of 15 on test.

\subsection{Context: Published Test Results}\label{sec:loveda-published}

Published LoveDA test results (Table~S19) differ from ours, and from each other,
in the training split (three of ten train on Train and Val, 66\% more labeled
images), test-time augmentation (worth 0.6 to 1.2 mIoU in the dataset
paper~\cite{wang2021loveda}), checkpoint selection on validation and the number of
runs, so a difference of about one point between two papers is not a controlled
comparison. Our scores, trained on Train alone, without augmentation, at the final
epoch and averaged over three submitted runs (52.78 for LoRA on ViT-B, 53.77 for
full fine-tuning, 54.33 for LoRA on ViT-L), lie within the published range of
49.79 to 57.36. We do not claim state-of-the-art accuracy: the best published
single model trained on Train alone reaches 56.16~\cite{Dimitrovski2024Unet}. The
behaviour in Section~\ref{sec:loveda-gap} thus concerns models of typical accuracy
for this benchmark.

\section{iSAID: Capacity, Resolution, and Context}\label{sec:isaid}

\subsection{Adaptation Capacity}\label{sec:isaid-capacity}

On iSAID, adaptation matters far more than on LoveDA (Table~\ref{tab:isaid}).
Over the frozen probe, LoRA raises validation mIoU by $+7.41$ at $r=1$, $+9.78$ at
$r=8$ and $+10.83$ at $r=32$, and full fine-tuning by $+13.01$. Rank keeps paying,
by $+0.69$ $[+0.60, +0.78]$ mIoU per doubling over the nine LoRA runs, and full
fine-tuning is $+2.18$ $[+1.53, +2.83]$ above $r=32$, with all three runs above
all three; fg-mIoU follows the same order.

Rank alone cannot show that this is capacity: with Eq.~\eqref{eq:lora} and a
fixed $\alpha$, the update scale falls as the rank
grows~\cite{kalajdzievski2023rankFT}. Full fine-tuning has no such coupling and
the most capacity, so its lead over $r=32$ is the cleaner evidence, in line with
full fine-tuning learning updates of much higher rank than
LoRA~\cite{biderman2024lora}.

These are validation results, and iSAID's training length was chosen on the same
split (Section~\ref{sec:protocol}). On LoveDA, a run's test score minus its
validation score varies by configuration from $-1.15$ to $+2.30$ (Table~S7), so a
validation difference of up to about 3.4 points could vanish on test. If iSAID
behaved similarly, an assumption we cannot check, the gains from adaptation
($+7.4$ to $+13.0$) would lie far outside this range, the rank effect from $r=1$
to $r=32$ ($+3.42$) at its edge, and the lead of full fine-tuning over $r=32$
($+2.18$) inside it. We therefore state the gain from adaptation firmly and treat
the orderings by rank and by full fine-tuning as validation evidence.

\subsection{Resolution and Context}\label{sec:isaid-split}

Part of what remains is set by the token grid: a $518\times518$ tile becomes
$37\times37$ tokens of 14 pixels, and iSAID's objects are often small parts of
large scenes~\cite{zheng2020foreground,ma2022factseg}. Even the exact class
fractions of each token, upsampled bilinearly as the logits are, reach only 96.46
mIoU on LoveDA validation and 84.95 on iSAID, or 93.95 on 259-pixel tiles, where
a token covers 7 pixels (Table~S16).

A finer grid also shows each token less of the scene, the trade-off between local
detail and global context described in~\cite{chen2019memory}. To separate the
two, we trained the probe and LoRA $r=8$ in two more settings, three runs each,
with the same 35,797 training crops per epoch: 259-pixel regions upscaled to
$518\times518$ (2$\times$ input), and 266-pixel crops at native resolution, whose
$19\times19$ tokens see about the same view (position embeddings resized). All
are scored at native resolution. The 2$\times$ input minus the 266-pixel crops
measures resolution at a fixed view, and the 266-pixel crops minus the native
crops measure context at a fixed token size. Resolution adds $+3.64$
$[+3.40, +3.88]$ for the probe and $+3.84$ $[+3.48, +4.21]$ for LoRA; the smaller
view costs $-4.08$ $[-4.25, -3.92]$ and $-2.79$ $[-3.19, -2.40]$. In net, the
2$\times$ input gives LoRA $r=8$ $+1.05$ $[+0.71, +1.39]$, as much as raising its
rank to 32 ($+1.06$), but needs about four times as many tiles.

\begin{figure*}[!t]
\centering
\includegraphics{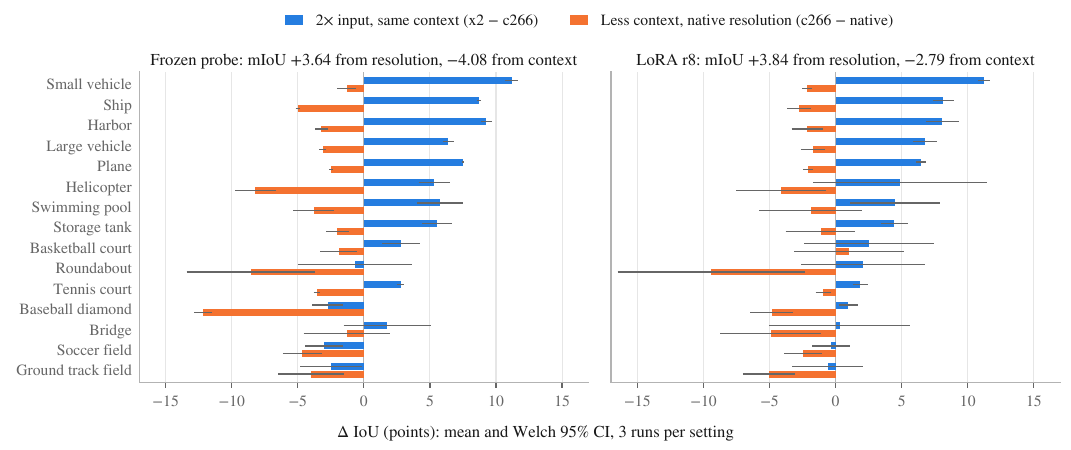}
\caption{iSAID validation, per-class effects for the frozen probe (left) and LoRA
$r=8$ (right): resolution (blue; 2$\times$ input minus 266-pixel crops, the same
view at half the token size) and context (orange; 266-pixel minus native
518-pixel crops, the same token size). Bars: difference of means of three runs
each, with Welch 95\% intervals; classes ordered by LoRA's resolution effect;
background excluded.}
\label{fig:isaid-split}
\end{figure*}

Fig.~\ref{fig:isaid-split} splits both effects by class (per-class IoU in
Table~S2). Resolution helps small objects most: small vehicles gain $+11.2$ with
either model, and ships, harbors, planes and large vehicles $+6$ to $+9$. Losing
context costs the large classes most, such as baseball diamonds ($-12.1$ frozen,
$-4.8$ LoRA) and roundabouts ($-8.6$ and $-9.4$). With frozen features, the finer
grid also lowers IoU on three of the four field-scale classes, baseball diamonds, ground track fields and soccer fields ($-2.75$, $-2.50$ and $-3.00$, all
three runs below all three in each case), whereas with LoRA these effects are $+0.97$, $-0.59$ and $-0.35$: adaptation removes the cost of the upscaled input on
large objects. Small objects are thus limited by the token grid and large ones by
context.

\begin{table}[!t]
\centering
\caption{iSAID validation results (ViT-B/14). mIoU: mean $\pm$ SD of three runs;
fg-mIoU: mean over the 15 object classes. $\Delta$: difference from the probe
with a Welch 95\% interval; $^{\uparrow}$: all three runs above all three. Per
rank $\times 2$: slope over the nine LoRA runs, with a $t$ interval.}
\label{tab:isaid}
\footnotesize\setlength{\tabcolsep}{4pt}
\begin{tabular}{@{}lllr@{}}
\toprule
 & mIoU & fg-mIoU & $\Delta$ vs probe [95\% CI] \\
\midrule
Probe & 53.48 $\pm$ 0.08 & 50.47 & -- \\
LoRA r1 & 60.89 $\pm$ 0.15 & 58.36 & +7.41 [+7.09, +7.73]$^{\uparrow}$ \\
LoRA r8 & 63.26 $\pm$ 0.17 & 60.88 & +9.78 [+9.43, +10.12]$^{\uparrow}$ \\
LoRA r32 & 64.32 $\pm$ 0.21 & 62.00 & +10.83 [+10.37, +11.30]$^{\uparrow}$ \\
Full FT & 66.50 $\pm$ 0.32 & 64.33 & +13.01 [+12.27, +13.75]$^{\uparrow}$ \\
\midrule
Per rank $\times$2 &  &  & +0.69 [+0.60, +0.78] \\
Full FT $-$ r32 &  &  & +2.18 [+1.53, +2.83]$^{\uparrow}$ \\
\bottomrule
\end{tabular}

\end{table}

\section{Where the Ceiling Is: Heads and Diagnostics}\label{sec:heads}

\subsection{Decoder Heads}\label{sec:heads-decoder}

Table~\ref{tab:heads} replaces the linear head with two larger ones, trained at
the same learning rate: a per-token multilayer perceptron (MLP) with one hidden
layer of 256 units, and the same MLP with two residual $3\times3$ depthwise
convolutions on the token grid, which give each token its $5\times5$
neighbourhood for about 2.5\% more parameters and can reproduce the plain MLP
exactly. With frozen features, both heads help: the MLP with context adds $+1.78$
$[+1.18, +2.38]$ on LoveDA test and $+5.38$ $[+5.00, +5.75]$ on iSAID, and the
plain MLP $+1.33$ and $+4.06$. With LoRA $r=8$, the plain MLP and the MLP with
context make no measurable difference on LoveDA ($-0.08$ and $+0.07$) and add
less on iSAID ($+1.41$ and $+0.72$). LoRA's lead over the probe thus shrinks as
the head gets stronger, on LoveDA test from $+2.11$ with the linear head to
$+0.69$ and $+0.39$, and on iSAID from $+9.78$ to $+7.12$ and $+5.12$. A better
head reads part of what LoRA adds from frozen features, but once the backbone is
adapted, the limit lies in the features.

\subsection{What Limits the Features}\label{sec:heads-features}

On LoveDA, neither resolution nor class boundaries explain the remaining errors:
the token grid allows 96.46 mIoU (Section~\ref{sec:isaid-split}), and tokens
that are at least 99\% one class hold 84\% of the validation pixels and 75\% of
LoRA's errors (Table~S11). The classes overlap in the features themselves: a
linear classifier on validation tokens, split by image, reaches 74.7\% balanced
accuracy on frozen features and $77.8 \pm 0.2$\% with LoRA $r=8$ (Table~S9).
Class frequency plays a small part: post-hoc logit
adjustment~\cite{menon2021longtail} adds at most $+0.43$ (LoRA) and $+0.46$
(frozen) on LoveDA and $+0.64$ and $+1.20$ on iSAID, upper bounds because they
are chosen on validation (Table~S13), and a readout fitted with balanced classes
scores 4.11 lower than one fitted with the natural frequencies (Table~S10).

\begin{figure*}[!t]
\centering
\definecolor{qlBackground}{RGB}{255,255,255}
\definecolor{qlBuilding}{RGB}{220,20,20}
\definecolor{qlRoad}{RGB}{255,215,0}
\definecolor{qlWater}{RGB}{30,90,230}
\definecolor{qlBarren}{RGB}{160,120,190}
\definecolor{qlAgriculture}{RGB}{240,180,120}
\definecolor{qiBackground}{RGB}{0,0,0}
\definecolor{qiSmallVehicle}{RGB}{255,255,0}
\providecommand*{\qlegend}[2]{%
  \fcolorbox{black!60}{#1}{\rule{0pt}{0.5em}\rule{0.5em}{0pt}}\,#2\quad}
\footnotesize
\setlength{\tabcolsep}{1pt}
\begin{tabular}{@{}ccccc@{}}
Image & Ground truth & Frozen probe (5.4K\,/\,12.3K) & LoRA $r=32$ (1.19M) & Full FT (86.6M) \\[2pt]
\includegraphics[width=0.194\textwidth]{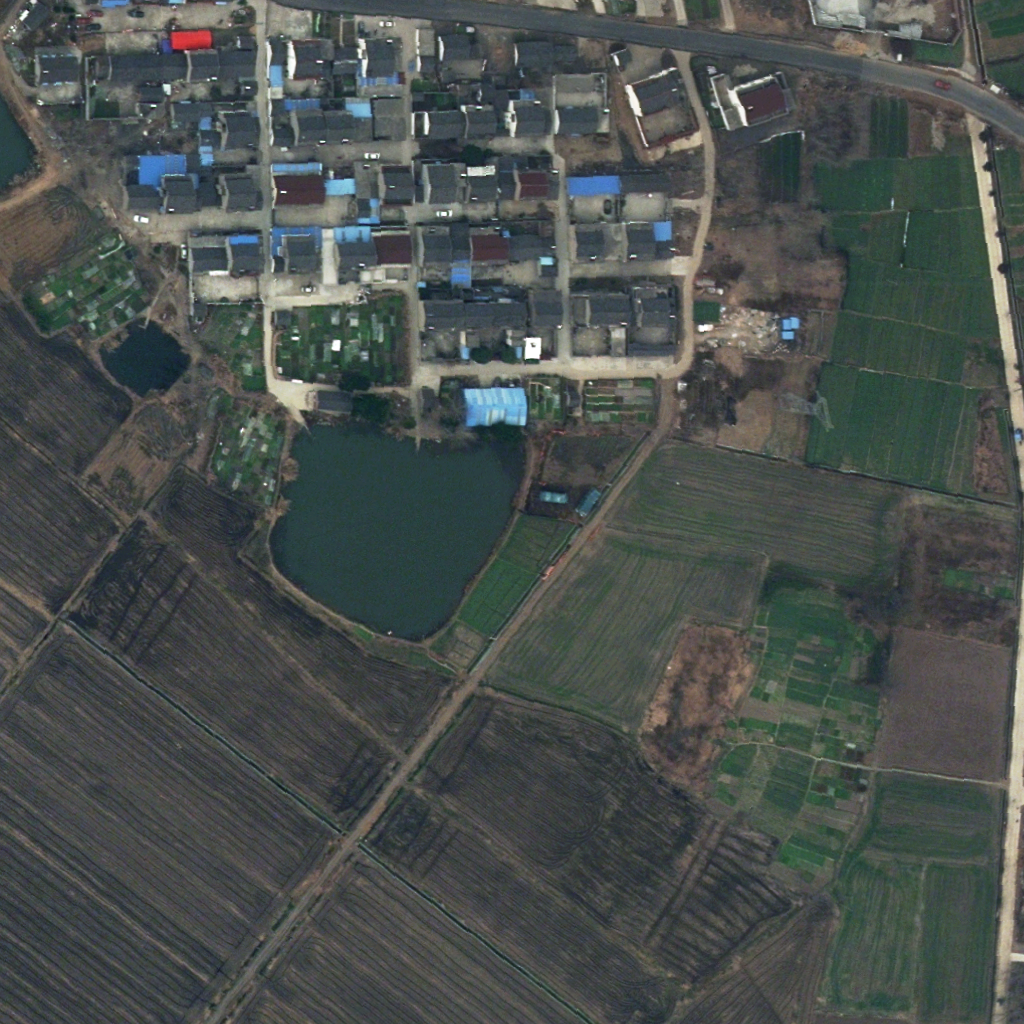} &
\includegraphics[width=0.194\textwidth]{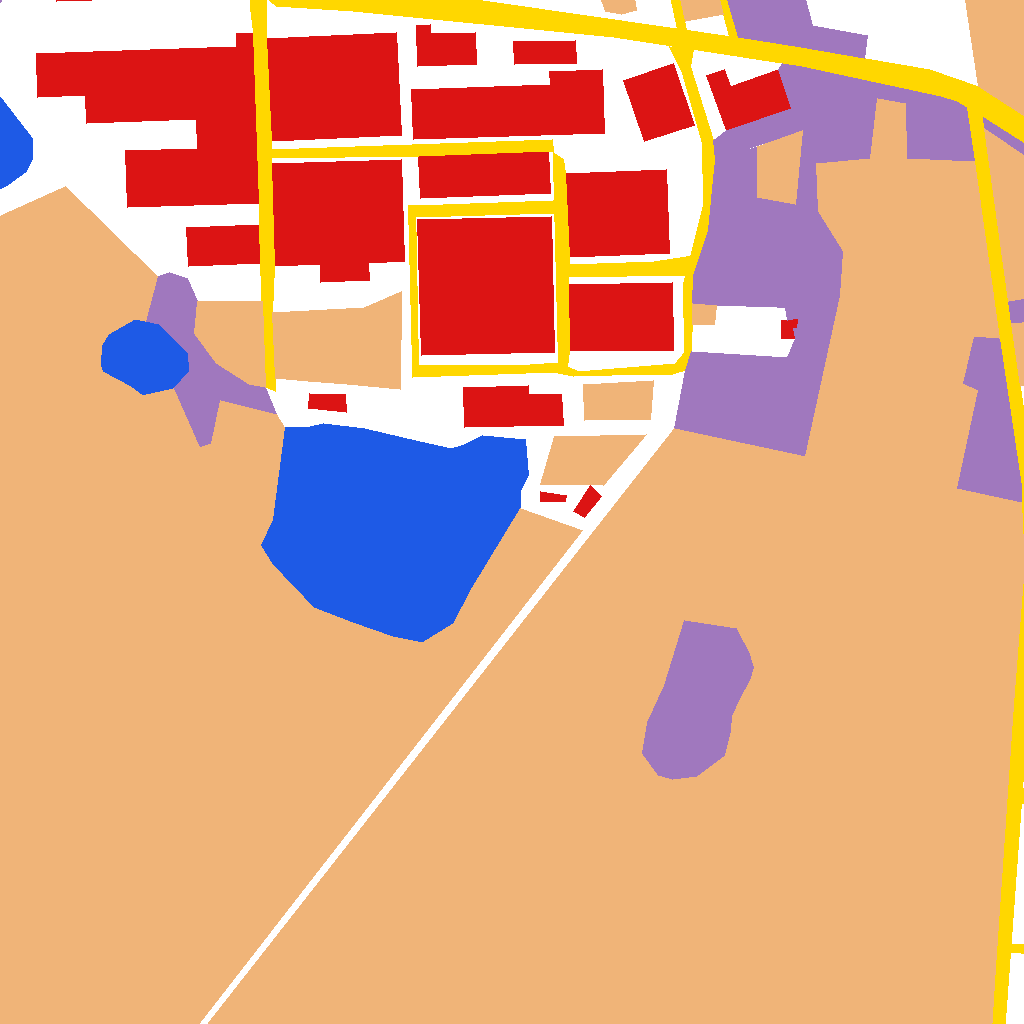} &
\includegraphics[width=0.194\textwidth]{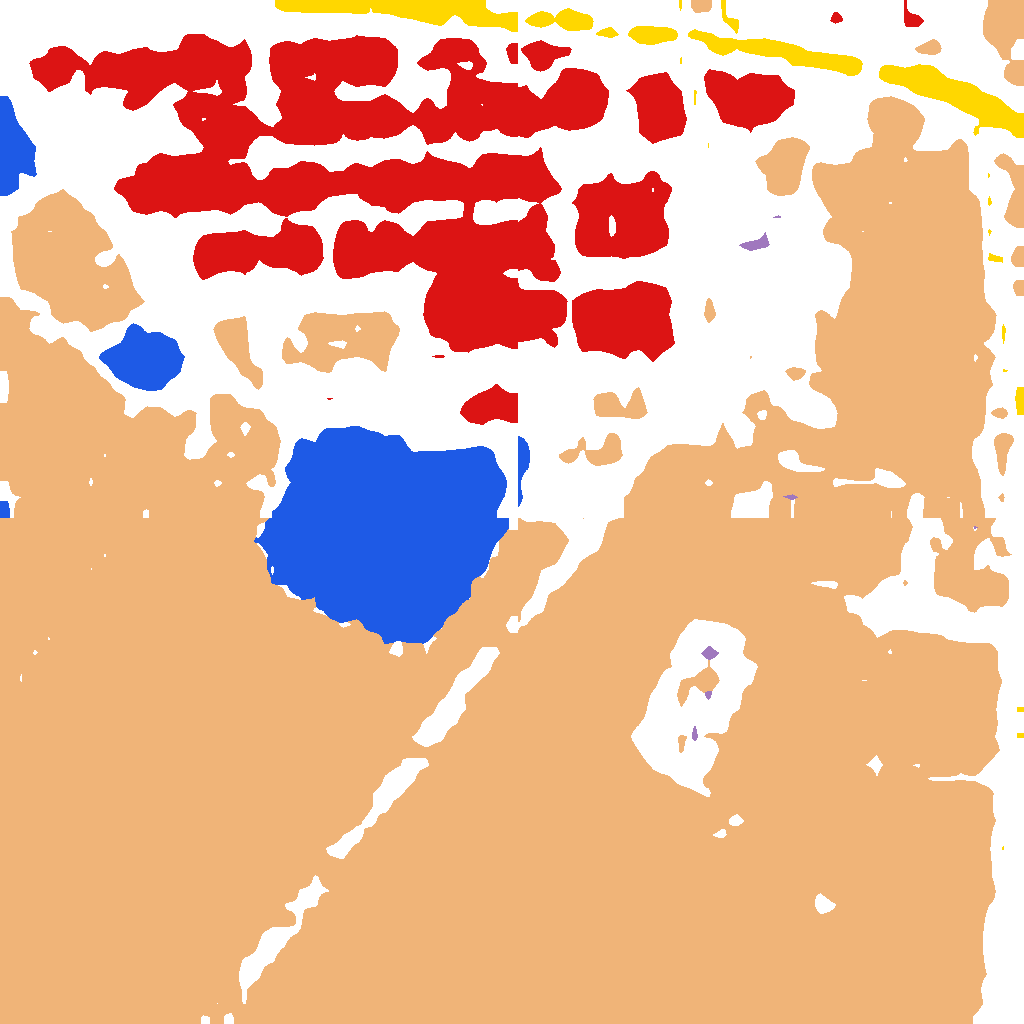} &
\includegraphics[width=0.194\textwidth]{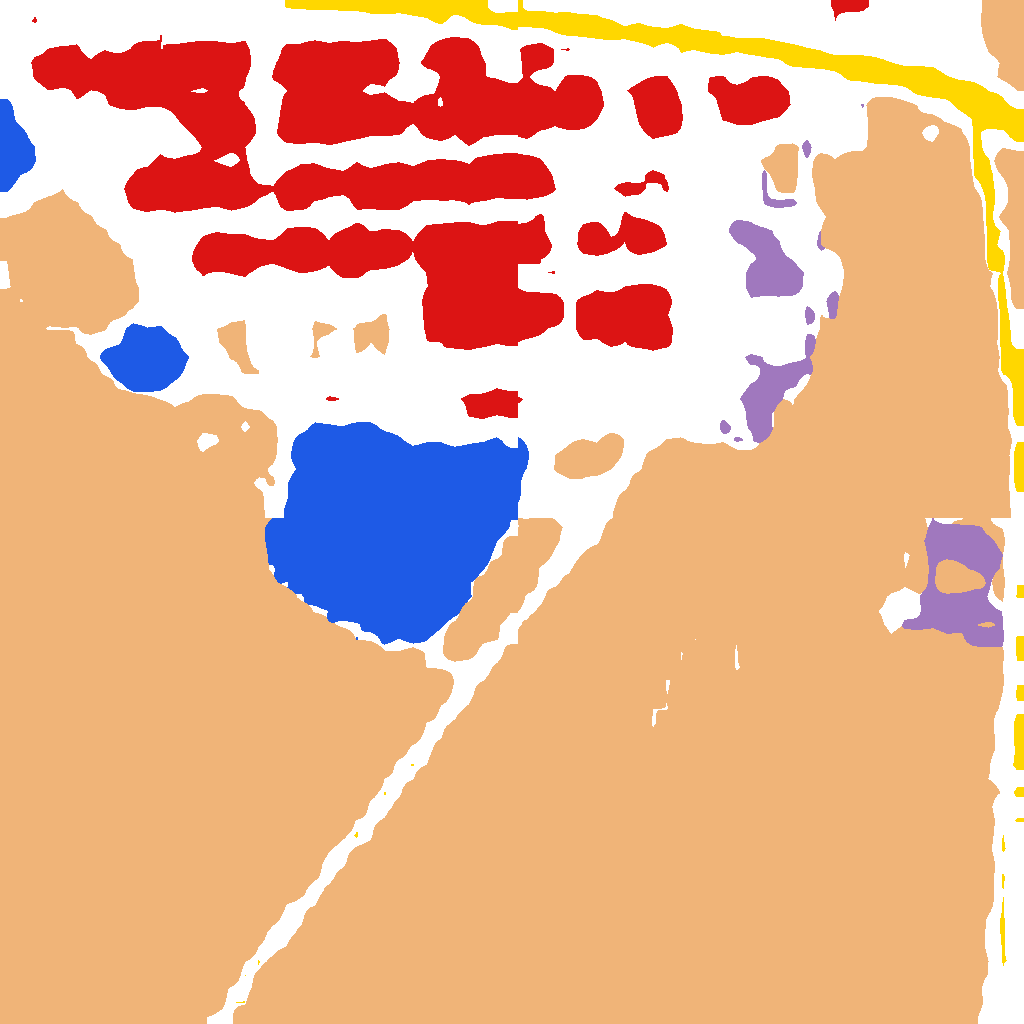} &
\includegraphics[width=0.194\textwidth]{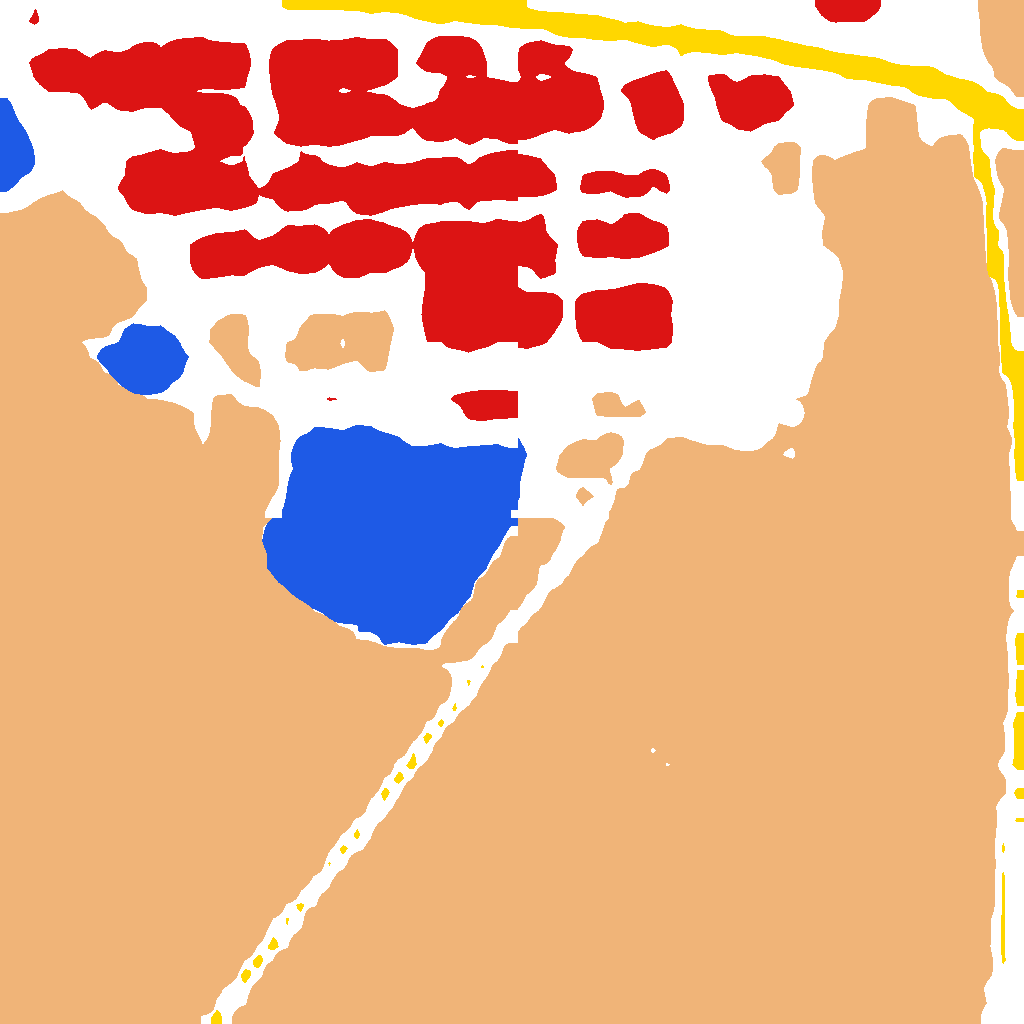} \\
\multicolumn{5}{@{}l@{}}{(a) LoveDA Val, 2919.png (Rural)\qquad
  \qlegend{qlBackground}{background}\qlegend{qlBuilding}{building}%
  \qlegend{qlRoad}{road}\qlegend{qlWater}{water}\qlegend{qlBarren}{barren}%
  \qlegend{qlAgriculture}{agriculture}} \\[6pt]
\includegraphics[width=0.194\textwidth]{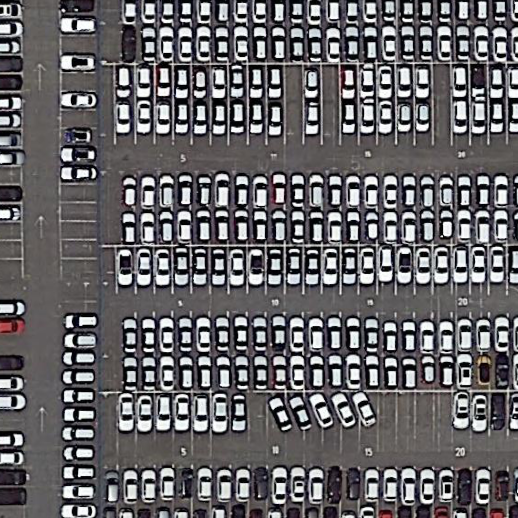} &
\includegraphics[width=0.194\textwidth]{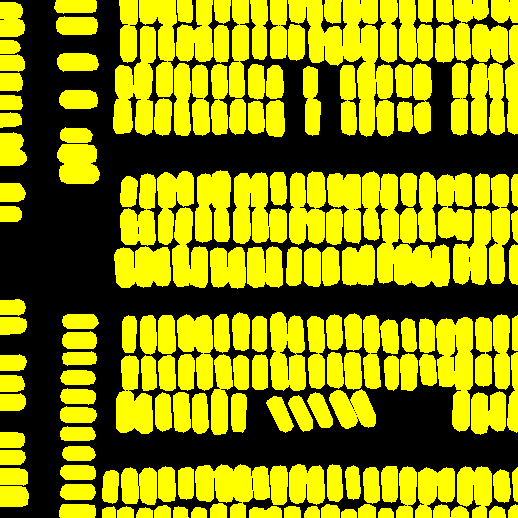} &
\includegraphics[width=0.194\textwidth]{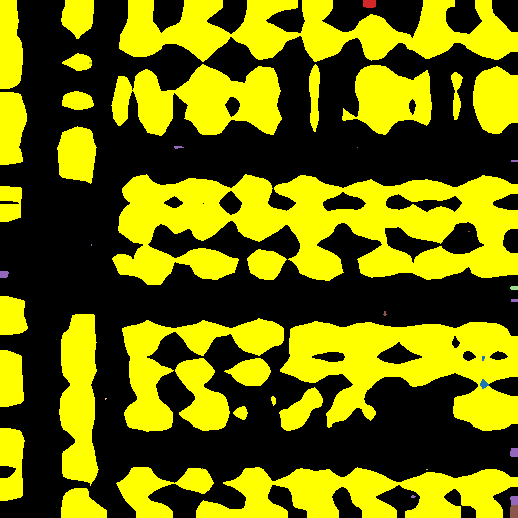} &
\includegraphics[width=0.194\textwidth]{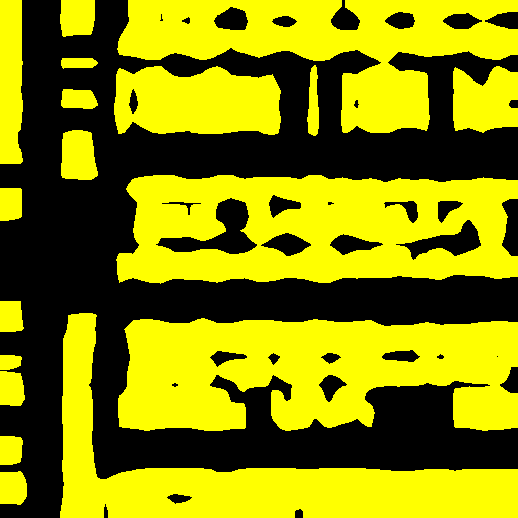} &
\includegraphics[width=0.194\textwidth]{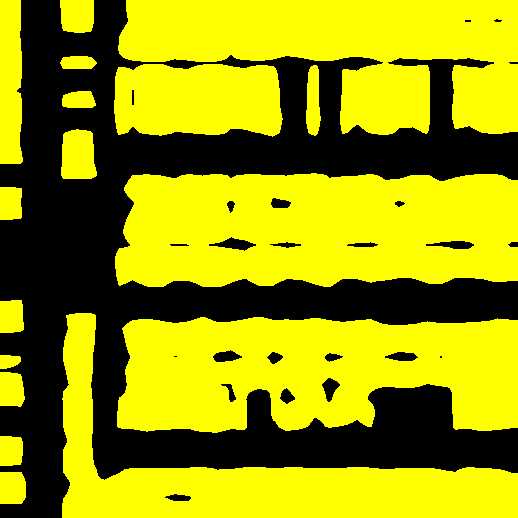} \\
\multicolumn{5}{@{}l@{}}{(b) iSAID validation, P1478.png, tile at $(489, 906)$\qquad
  \qlegend{qiBackground}{background}\qlegend{qiSmallVehicle}{small vehicle}} \\
\end{tabular}

\caption{Predictions of the frozen probe, LoRA $r=32$ and full fine-tuning
(ViT-B/14, seed 0, final epoch), with their trainable parameters in parentheses (the probe's
linear head has 7 outputs on LoveDA and 16 on iSAID). (a) LoveDA Val, as the test labels are withheld:
the Rural image at the median per-image gain of LoRA over the probe, among images
in which at least three classes each cover 5\% of the labeled pixels; per-image mIoU
51.2, 55.8 and 56.0. (b) The iSAID validation tile with the most small-vehicle
pixels; pixel accuracy 74.2, 81.9 and 85.4. Further rule-selected examples are in Figs.~S1 and~S2; classes under 0.2\% of a panel are not keyed. The panels
show types of error, not effect sizes: on LoveDA, LoRA's validation gain over
the probe is more than twice its test gain ($+5.2$ against $+2.2$). Tile positions: row and column of the top-left pixel.}
\label{fig:qualitative}
\end{figure*}

The dominant error is that objects are absorbed by the background. On LoveDA,
background is predicted 1.17 times as often as it occurs for LoRA and 1.26 times
for the frozen probe, barren land is recalled at only 28.8\% and 22.2\%, and of
all errors on the other classes, 81.1\% are pixels predicted as background
(82.6\% for the probe; Table~S12). On iSAID, where background covers 97.1\% of
the validation pixels, 86.8\% of misclassified object pixels go to background
(89.8\% for the probe; Table~S14), the foreground--background imbalance
described for this dataset~\cite{zheng2020foreground}. Fig.~\ref{fig:qualitative}
shows both errors: all three models miss most of the barren land and many thin
roads in the LoveDA image, and every model, full fine-tuning included, merges
neighbouring cars into blocks in the iSAID tile, the limit of the 14-pixel token
grid. On LoveDA, what limits LoRA is therefore how well the
features separate the land-cover classes, not resolution, the head or class
frequency.

\begin{table*}[!t]
\centering
\caption{Decoder heads on frozen and LoRA $r=8$ features (ViT-B/14), LoveDA test
and iSAID validation. mIoU: mean $\pm$ SD of three runs. $\Delta$: difference from
the linear head on the same backbone or, in the bottom block, LoRA minus frozen
with the same head, with Welch 95\% intervals; $^{\uparrow}$: all three runs above
all three. Heads as in Section~\ref{sec:heads-decoder}.}
\label{tab:heads}
\small
\begin{tabular}{@{}lllll@{}}
\toprule
 & \multicolumn{2}{c}{LoveDA (test)} & \multicolumn{2}{c}{iSAID (val)} \\
\cmidrule(lr){2-3} \cmidrule(lr){4-5}
Head & mIoU & $\Delta$ [95\% CI] & mIoU & $\Delta$ [95\% CI] \\
\midrule
\multicolumn{5}{@{}l}{\textit{Frozen backbone}} \\
Linear & 50.60 $\pm$ 0.07 & -- & 53.48 $\pm$ 0.08 & -- \\
MLP & 51.93 $\pm$ 0.27 & +1.33 [+0.71, +1.96]$^{\uparrow}$ & 57.55 $\pm$ 0.08 & +4.06 [+3.89, +4.24]$^{\uparrow}$ \\
MLP + context & 52.38 $\pm$ 0.26 & +1.78 [+1.18, +2.38]$^{\uparrow}$ & 58.86 $\pm$ 0.18 & +5.38 [+5.00, +5.75]$^{\uparrow}$ \\
\multicolumn{5}{@{}l}{\textit{LoRA r8}} \\
Linear & 52.71 $\pm$ 0.62 & -- & 63.26 $\pm$ 0.17 & -- \\
MLP & 52.62 $\pm$ 0.37 & $-$0.08 [$-$1.36, +1.19] & 64.67 $\pm$ 0.10 & +1.41 [+1.07, +1.75]$^{\uparrow}$ \\
MLP + context & 52.77 $\pm$ 0.39 & +0.07 [$-$1.21, +1.34] & 63.98 $\pm$ 0.29 & +0.72 [+0.12, +1.31]$^{\uparrow}$ \\
\multicolumn{5}{@{}l}{\textit{LoRA r8 $-$ frozen, same head}} \\
Linear &  & +2.11 [+0.58, +3.63]$^{\uparrow}$ &  & +9.78 [+9.43, +10.12]$^{\uparrow}$ \\
MLP &  & +0.69 [$-$0.07, +1.45]$^{\uparrow}$ &  & +7.12 [+6.91, +7.33]$^{\uparrow}$ \\
MLP + context &  & +0.39 [$-$0.41, +1.20] &  & +5.12 [+4.52, +5.71]$^{\uparrow}$ \\
\bottomrule
\end{tabular}

\end{table*}

\section{Discussion and Limitations}\label{sec:discussion}

\subsection{Evaluation Pitfalls}\label{sec:disc-pitfalls}

Table~\ref{tab:pitfalls} lists six choices of protocol whose effect we measured
on our own runs. Two concern which split is reported: reporting validation as the
test result changes the conclusions of Section~\ref{sec:loveda-gap}, and choosing
hyperparameters on validation picks a setting that ranks last on test. Two
concern how far a single number can be trusted. Choosing the best epoch on
validation instead of the last raises LoveDA validation scores by a median of
0.84 mIoU over 115 runs, by 1.62 for full fine-tuning and by up to 4.23 in the
urban-to-rural runs, against 0.07 on iSAID (Table~S8); and the run-to-run SD
reaches 1.44 on validation, so a single run cannot separate configurations that
differ by about one point. The last two are technical: scoring overlapping tiles
twice, and splitting a token probe by token rather than by image, which puts
neighbouring tokens of one image on both sides~\cite{karasiak2022spatial}; our
first probe, which also sampled tokens differently, reported 96.0\% balanced
accuracy for frozen features, against 76.1\% with the split by image. All but the repeated
runs are avoided by a choice of protocol alone.

\subsection{Cost}\label{sec:disc-cost}

Table~\ref{tab:efficiency} gives the cost of each configuration at batch size 32,
and Table~S20 that of every backbone at batch size 8, ViT-B full fine-tuning
included; the ranges below span both batch sizes.
LoRA saves memory and storage rather than compute: against full fine-tuning it
needs 37--42\% less peak memory and stores checkpoints 73 to 1,900 times
smaller, but takes only 12--16\% less time per training image, since gradients
must still pass through every block. Rank costs almost nothing: from $r=1$ to
$r=32$, training slows by 2\% and peak memory grows by 0.08~GB. Unmerged adapters
add 9--12\% to inference time; merged into the frozen weights, they add
nothing~\cite{hu2022lora}. The backbone sets the cost: ViT-L with LoRA $r=32$,
our best test score (54.33), trains 2.5 times slower than ViT-B with full
fine-tuning at batch size 8, with 1.5 times its memory and 3.4 times its
inference time, both measured at batch size 8, for $+0.56$ mIoU; only this
accuracy difference crosses batch sizes, since the ViT-B run was trained at batch
size 32.

\subsection{Relation to Published Results}\label{sec:disc-published}

Published results with the same backbone family order these methods
differently. Earth-Adapter~\cite{hu2026earth} (DINOv2-L, Mask2Former~\cite{cheng2021mask2former}, validation
splits) reports LoRA and full fine-tuning below the frozen backbone with registers
on LoveDA (51.0 and 43.9 against 56.0) and iSAID (48.5 and 12.0 against 67.5),
whereas we find both above the frozen probe. Baselines also differ between papers
that share backbone, decoder, framework and benchmarks: for LoveDA rural-to-urban
adaptation, LoRA scores 24.5 mIoU in Earth-Adapter and in
Bridge~\cite{wang2026Bridge}, which follows its implementation, but 56.2 in
CrossEarth-Gate~\cite{Cao2026crossrearth}, whose frozen, LoRA and full
fine-tuning baselines on both LoveDA tasks are 20 to 34 mIoU higher, while
Earth-Adapter's own scores agree within 2.5 mIoU across the three papers (the two
papers state learning rates of $10^{-4}$ and $10^{-5}$). Such differences exceed
every effect in our study, which is why we compare methods within one pipeline,
with three runs each and scores from the test server.

The order of LoRA and full fine-tuning also differs. CrossEarth-Gate reports full
fine-tuning below the frozen backbone on the same tasks (42.6 and 35.8 against
54.9 and 45.5), Bridge finds that in cross-domain adaptation it collapses only
for ViT-L (ours is ViT-B),
and Marti-Escofet et al.~\cite{marti2026FTsmarter} find LoRA equal to or better
than full fine-tuning on five Earth-observation datasets with multispectral
images at 10 to 30~m, sensor-specific backbones and tuned learning rates. We find
full fine-tuning ahead ($+0.98$ on LoveDA test, $+2.18$ on iSAID validation), but
Section~\ref{sec:loveda-gap} shows that this order can change with the split
alone, so orderings from different settings are not directly comparable.

\subsection{Limitations}\label{sec:disc-limits}

\emph{Scope.} We study one backbone family, one adaptation method and two
datasets. DINOv3~\cite{simeoni2025dinov3}, with satellite-pretrained weights,
reports 54.4 mIoU on LoveDA with a frozen ViT-L under settings taken from
MTP~\cite{wang2024mtp}, which trains on Train and Val; the split and scoring are
not stated, so the number is not comparable with ours, and we did not evaluate
DINOv3. Our conclusions concern how adaptation behaves
and is evaluated, not which backbone is best. In image classification, carefully
tuned PEFT methods reach similar accuracy~\cite{Mai2025prapmefficient}; we test
only LoRA. The backbone-size and label-fraction studies use LoveDA alone, and the
urban-to-rural results are validation-only.

\emph{Evidence.} With three runs per configuration, the Welch 95\% intervals,
which allow for so few runs through the $t$ distribution, often span a point or
more (Table~\ref{tab:ledger}), so smaller effects may remain unresolved, and the
placement and sensitivity screens are single runs (Tables~S3 and~S4).
iSAID has no public test labels; Section~\ref{sec:isaid-capacity} calibrates its
validation results against LoveDA under an assumption we cannot check.

\emph{Interpretation.} The role of the split composition in the gap
(Section~\ref{sec:loveda-gap}) and the reading of the rank results as an effect
of capacity, although rank and update scale change together
(Section~\ref{sec:isaid-capacity}), are interpretations rather than tests. The larger heads use the learning rate of
the linear head, which was not tuned for them, and the iSAID results are at a
fixed budget of 16 epochs. Finally, the published results of
Section~\ref{sec:loveda-published} give context, not a controlled comparison.

\begin{table}[!t]
\centering
\caption{Evaluation pitfalls measured on our runs: the size of each and the
protocol used in this paper. Differences in mIoU points; correlations are
Pearson's over runs.}
\label{tab:pitfalls}
\small
\begin{tabular}{@{}>{\raggedright\arraybackslash}p{0.28\linewidth}>{\raggedright\arraybackslash}p{0.67\linewidth}@{}}
\toprule
Pitfall & Measured size here; protocol in this paper \\
\midrule
Validation reported as the test result (LoveDA) & Rank slope per doubling +0.41 (val) vs +0.06 (test); full FT $-$ LoRA r32 $-$0.93 vs +0.98; run-level val/test correlation 0.05 within the rank sweep (18 runs; 0.80 over all 103). \emph{Here: every run scored on the test server.} \\
\addlinespace[2pt]
Checkpoint chosen on validation (best epoch) & LoveDA median +0.84 (max +4.23, 115 runs; full FT +1.62); iSAID median +0.07 (max +0.32, 39 runs). \emph{Here: final epoch.} \\
\addlinespace[2pt]
Hyperparameters chosen on validation & Best of 5 r1 settings on val (52.77) ranks 10 of 10 on test (50.80). \emph{Here: fixed defaults; sensitivity runs reported as screens.} \\
\addlinespace[2pt]
One run per configuration & Within-configuration SD, pooled over 18 configurations: val 0.61, test 0.32; up to 1.44 on val (ViT-S LoRA r32). \emph{Here: n = 3 per configuration; Welch intervals.} \\
\addlinespace[2pt]
Overlapping tiles scored twice & 2.38\% of LoveDA and 16.55\% of iSAID val pixels counted twice; LoveDA mIoU effect +0.06 (one run). \emph{Here: every labelled pixel scored once (checked pixel-exact).} \\
\addlinespace[2pt]
Token probe split by token, from few images & Frozen backbone, balanced accuracy: 96.0\% vs 76.1\% split by image (74.7\% on Val tokens); LoRA r8 98.3\% (superseded checkpoint) vs 77.8 $\pm$ 0.2\%. \emph{Here: val tokens, split by image, at most 8 tokens per class per tile.} \\
\bottomrule
\end{tabular}

\end{table}

\begin{table*}[!t]
\centering
\caption{Cost of ViT-B/14 at batch size 32 on one RTX 3090 Ti at 292.5~W.
Training: $518\times518$ crops per second, without data loading or validation;
inference: time per $1024\times1024$ image (four tiles), LoRA unmerged; peak
memory: as stored by each run and reproduced by the benchmark ($^{*}$set by the
validation pass). Test mIoU: mean $\pm$ SD of three runs. Batch-8 runs:
Table~S20.}
\label{tab:efficiency}
\small
\begin{tabular}{@{}lrrrrrr@{}}
\toprule
Method & Trainable & Checkpoint & Peak memory & Training & Inference & Test \\
 & params & (MB) & (GB) & (img/s) & (ms/img) & mIoU \\
\midrule
Frozen probe & 5.4K & 0.02 & 3.65$^{*}$ & 138 & 28.8 & 50.60 $\pm$ 0.07 \\
LoRA r1 & 42.2K & 0.18 & 12.91 & 48.3 & 31.4 & 52.60 $\pm$ 0.44 \\
LoRA r8 & 300.3K & 1.22 & 12.92 & 47.5 & 31.7 & 52.71 $\pm$ 0.62 \\
LoRA r32 & 1.19M & 4.75 & 12.99 & 47.2 & 31.7 & 52.78 $\pm$ 0.38 \\
Full FT & 86.59M & 346 & 20.62 & 41.4 & 28.7 & 53.77 $\pm$ 0.18 \\
\bottomrule
\end{tabular}

\end{table*}

\section{Conclusion}\label{sec:conclusion}

Whether a validation conclusion about adapting a frozen DINOv2 holds on held-out
areas depends on the size of the effect. On LoveDA test, the conclusions about
small differences failed: the gain per doubling of the LoRA rank fell from
$+0.41$ mIoU on validation to $+0.06$, and full fine-tuning, $0.93$ below LoRA on validation,
was $0.98$ above it on test. The larger effects held: adapting at all helps, a
larger backbone is worth more than a larger adapter, and more labels help. On
iSAID validation, adaptation capacity matters, and the token grid limits small
objects while context limits large ones; on both datasets, the ceiling lies in
the features rather than the decoder.

For benchmarks whose test labels are withheld, a choice between similar
configurations should therefore be made on validation, never on test, but
confirmed with repeated runs scored on the test server before it is reported as a
finding, and validation scores should be reported as such; all but the repeated
runs cost nothing extra. Two questions remain open: whether the
composition of LoveDA's splits explains the gap, which cross-validation over its
labeled areas could test, and whether these findings extend to other backbones,
such as DINOv3, and to other parameter-efficient methods.

\bibliographystyle{IEEEtran}
\bibliography{bibliography}

\onecolumn
\setcounter{table}{0}\renewcommand{\thetable}{S\arabic{table}}
\setcounter{figure}{0}\renewcommand{\thefigure}{S\arabic{figure}}
\setcounter{section}{0}\renewcommand{\thesection}{S-\Roman{section}}
\renewcommand{\theHtable}{S\arabic{table}}%
\renewcommand{\theHfigure}{S\arabic{figure}}%
\renewcommand{\theHsection}{S\arabic{section}}%
\makeatletter
\setlength{\LTcapwidth}{\textwidth}
\def\LT@makecaption#1#2#3{\LT@mcol\LT@cols c{\hbox to\z@{\hss\parbox[t]\LTcapwidth{%
  \@makecaption{\fnum@table}{#3}\endgraf\vskip2pt}\hss}}}
\newcommand{\supp@roomfor}[1]{\setbox\@tempboxa\vbox{\hsize\textwidth\@makecaption{\fnum@table}{#1}}%
  \Needspace{\dimexpr\ht\@tempboxa+\dp\@tempboxa+10\baselineskip\relax}}
\renewenvironment{table}[1][]{\par\begingroup
  \def\@captype{table}\let\supp@label\label
  \def\caption##1{\gdef\supp@captext{##1}\supp@roomfor{##1}}\def\label##1{\gdef\supp@lab{##1}}%
  \let\supp@longtable\longtable
  \def\longtable##1{\supp@longtable{##1}\caption{\supp@captext}\supp@label{\supp@lab}\\}%
  \setlength{\LTpre}{0pt}\setlength{\LTpost}{1.5\baselineskip}}%
  {\par\endgroup}
\makeatother

\section*{Supplementary Material}

This supplement gives the numbers behind the paper's summaries and how each was
obtained. Every table is generated by one script from the run records
(Table~S17), which are available with the code, together with the values behind each table as CSV files at full precision. Unless marked, a value is the mean over three
independent runs (seeds 0--2) of one configuration, evaluated with the weights of
its final epoch, and $^{\dagger}$ marks a single run. Differences between two
configurations carry Welch 95\% intervals, and slopes and shifts carry $t$
intervals; $^{\uparrow}$ ($^{\downarrow}$) means that every run of the first
configuration scores above (below) every run of the second, reported without a
test (Section~\mainref{sec:stats}{III-E}). LoveDA test scores come from the
official server, and iSAID results are on its validation split.

\section{Per-Class Results}\label{supp:per-class}

Table~S1 gives the per-class IoU on LoveDA validation and test for the
configurations of Sections~\mainref{sec:loveda}{IV} and~\mainref{sec:heads}{VI},
and Table~S2 the per-class IoU on iSAID validation for those of
Sections~\mainref{sec:isaid}{V} and~\mainref{sec:heads}{VI}. Each validation value
comes from the same confusion matrix as the mIoU of its run, with every pixel
scored once; each test value is the class IoU in the server's scoring output for
that run, and every run's class IoUs average to its reported mIoU. In Table~S2,
the 2$\times$ input and the 266-pixel crops are the two settings that separate
resolution from context in Section~\mainref{sec:isaid-split}{V-B}; the per-class
effects in Fig.~\mainref{fig:isaid-split}{3} are differences between these
columns, with intervals computed from the per-run values.

\begin{table}[!htbp]
\centering
\caption{LoveDA per-class IoU (\%) on validation (top) and test (bottom), mean
over the $n$ runs of each configuration. Rank sweep: ViT-B/14 at batch size 32;
backbone: ViT-S/14, ViT-B/14 and ViT-L/14 at batch size 8, with single-run
probes; heads: Section~\mainref{sec:heads-decoder}{VI-A}. Test values are those
of the official server.}
\label{tab:S1}
\footnotesize
\begin{longtable}{@{}lrrrrrrrrr@{}}
\toprule
Configuration & n & Backgr. & Build. & Road & Water & Barren & Forest & Agric. & mIoU \\
\midrule
\endfirsthead
\multicolumn{10}{@{}l}{\textit{Table S1 (continued)}} \\
\toprule
Configuration & n & Backgr. & Build. & Road & Water & Barren & Forest & Agric. & mIoU \\
\midrule
\endhead
\multicolumn{10}{@{}l}{\textit{Validation}} \\
\multicolumn{10}{@{}l}{\textit{Rank sweep, ViT-B, batch 32}} \\
Frozen probe & 3 & 48.7 & 62.1 & 54.9 & 67.9 & 16.7 & 35.6 & 55.3 & 48.75 \\
LoRA r1 & 3 & 48.3 & 63.7 & 56.4 & 67.0 & 22.3 & 45.6 & 57.5 & 51.55 \\
LoRA r2 & 3 & 50.2 & 64.3 & 56.4 & 68.9 & 23.2 & 45.7 & 59.1 & 52.52 \\
LoRA r4 & 3 & 51.0 & 64.2 & 56.0 & 68.6 & 24.3 & 44.9 & 59.3 & 52.61 \\
LoRA r8 & 3 & 51.0 & 64.9 & 56.7 & 68.8 & 24.7 & 44.1 & 59.6 & 52.81 \\
LoRA r16 & 3 & 51.6 & 66.0 & 56.7 & 69.2 & 24.5 & 45.3 & 59.7 & 53.29 \\
LoRA r32 & 3 & 54.4 & 67.1 & 57.1 & 69.6 & 26.0 & 44.4 & 58.9 & 53.93 \\
Full FT (backbone lr 1e-5) & 3 & 54.4 & 67.7 & 57.3 & 69.0 & 23.2 & 42.8 & 56.7 & 53.00 \\
\multicolumn{10}{@{}l}{\textit{Backbone, batch 8}} \\
ViT-S probe & 1 & 50.0 & 56.2 & 52.8 & 65.9 & 17.6 & 34.5 & 56.3 & 47.61 \\
ViT-S LoRA r32 & 3 & 49.7 & 58.4 & 55.3 & 66.0 & 27.2 & 39.6 & 56.3 & 50.35 \\
ViT-B probe & 1 & 48.8 & 61.7 & 54.9 & 67.4 & 16.0 & 35.9 & 55.8 & 48.65 \\
ViT-B LoRA r32 & 3 & 51.2 & 65.6 & 56.5 & 67.5 & 26.3 & 44.4 & 58.7 & 52.89 \\
ViT-L probe & 1 & 48.2 & 65.1 & 56.8 & 66.9 & 13.7 & 36.2 & 57.7 & 49.23 \\
ViT-L LoRA r32 & 3 & 54.0 & 67.4 & 58.2 & 70.9 & 25.9 & 43.4 & 60.1 & 54.28 \\
\multicolumn{10}{@{}l}{\textit{Decoder heads, ViT-B}} \\
MLP head, probe & 3 & 47.7 & 65.2 & 55.8 & 67.1 & 17.7 & 40.7 & 53.4 & 49.67 \\
MLP + context head, probe & 3 & 47.3 & 66.3 & 56.1 & 67.5 & 18.6 & 41.8 & 53.0 & 50.08 \\
MLP head, LoRA r8 & 3 & 53.3 & 66.1 & 56.7 & 68.8 & 24.2 & 44.4 & 56.9 & 52.90 \\
MLP + context head, LoRA r8 & 3 & 51.9 & 66.3 & 56.7 & 69.7 & 23.6 & 43.9 & 57.0 & 52.72 \\
\multicolumn{10}{@{}l}{\textit{Test (server)}} \\
\multicolumn{10}{@{}l}{\textit{Rank sweep, ViT-B, batch 32}} \\
Frozen probe & 3 & 44.1 & 56.3 & 54.1 & 78.4 & 13.7 & 46.9 & 60.7 & 50.60 \\
LoRA r1 & 3 & 45.3 & 59.2 & 56.8 & 80.8 & 17.2 & 47.7 & 61.3 & 52.60 \\
LoRA r2 & 3 & 45.1 & 59.3 & 57.0 & 81.0 & 16.5 & 47.8 & 60.2 & 52.40 \\
LoRA r4 & 3 & 45.2 & 59.5 & 57.3 & 80.8 & 17.6 & 47.6 & 59.8 & 52.57 \\
LoRA r8 & 3 & 45.5 & 59.7 & 57.2 & 81.1 & 16.9 & 48.0 & 60.6 & 52.71 \\
LoRA r16 & 3 & 45.6 & 60.0 & 57.5 & 80.9 & 17.4 & 47.6 & 60.5 & 52.78 \\
LoRA r32 & 3 & 45.8 & 60.0 & 57.4 & 80.8 & 17.2 & 47.5 & 60.7 & 52.78 \\
Full FT (backbone lr 1e-5) & 3 & 46.8 & 60.9 & 58.5 & 81.9 & 17.7 & 47.9 & 62.7 & 53.77 \\
\multicolumn{10}{@{}l}{\textit{Backbone, batch 8}} \\
ViT-S probe & 1 & 42.2 & 53.4 & 48.4 & 76.3 & 15.2 & 45.1 & 58.1 & 48.39 \\
ViT-S LoRA r32 & 3 & 44.1 & 58.0 & 56.7 & 79.8 & 15.2 & 46.8 & 58.3 & 51.27 \\
ViT-B probe & 1 & 44.3 & 56.3 & 54.5 & 78.4 & 13.4 & 46.9 & 61.3 & 50.74 \\
ViT-B LoRA r32 & 3 & 45.3 & 59.3 & 57.2 & 81.2 & 16.3 & 47.5 & 59.9 & 52.40 \\
ViT-L probe & 1 & 45.2 & 58.0 & 54.8 & 79.5 & 14.0 & 44.8 & 63.5 & 51.41 \\
ViT-L LoRA r32 & 3 & 47.0 & 61.8 & 57.5 & 81.7 & 20.1 & 48.8 & 63.4 & 54.33 \\
\multicolumn{10}{@{}l}{\textit{Decoder heads, ViT-B}} \\
MLP head, probe & 3 & 44.9 & 58.2 & 54.2 & 79.5 & 17.5 & 47.1 & 62.1 & 51.93 \\
MLP + context head, probe & 3 & 45.2 & 59.1 & 54.6 & 80.1 & 17.6 & 47.6 & 62.4 & 52.38 \\
MLP head, LoRA r8 & 3 & 44.9 & 60.2 & 55.8 & 81.3 & 17.4 & 47.7 & 61.1 & 52.62 \\
MLP + context head, LoRA r8 & 3 & 44.9 & 60.3 & 55.9 & 81.4 & 19.1 & 47.5 & 60.4 & 52.77 \\
\bottomrule
\end{longtable}

\end{table}

\begin{table}[!htbp]
\centering
\caption{iSAID per-class IoU (\%) on validation, mean over three runs per
configuration (ViT-B/14). Native: 518-pixel crops at native resolution; 2$\times$
input: 259-pixel regions upscaled to 518 pixels; 266 px crop: 266-pixel crops at
native resolution; MLP and MLP + ctx: the heads of
Section~\mainref{sec:heads-decoder}{VI-A}. fg-mIoU: mean over the 15 object
classes.}
\label{tab:S2}
\footnotesize
\setlength{\tabcolsep}{4pt}
\begin{longtable}{@{}lrrrrrrrrrrrrr@{}}
\toprule
 & \multicolumn{5}{c}{Native, linear head} & \multicolumn{2}{c}{2$\times$ input} & \multicolumn{2}{c}{266 px crop} & MLP & MLP + ctx & MLP & MLP + ctx \\
\cmidrule(lr){2-6} \cmidrule(lr){7-8} \cmidrule(lr){9-10}
Class & Probe & r1 & r8 & r32 & Full FT & Probe & r8 & Probe & r8 & Probe & Probe & r8 & r8 \\
\midrule
\endfirsthead
\multicolumn{14}{@{}l}{\textit{Table S2 (continued)}} \\
\toprule
 & \multicolumn{5}{c}{Native, linear head} & \multicolumn{2}{c}{2$\times$ input} & \multicolumn{2}{c}{266 px crop} & MLP & MLP + ctx & MLP & MLP + ctx \\
\cmidrule(lr){2-6} \cmidrule(lr){7-8} \cmidrule(lr){9-10}
Class & Probe & r1 & r8 & r32 & Full FT & Probe & r8 & Probe & r8 & Probe & Probe & r8 & r8 \\
\midrule
\endhead
Background & 98.6 & 98.9 & 99.0 & 99.0 & 99.1 & 98.7 & 99.0 & 98.5 & 98.9 & 98.8 & 98.8 & 99.0 & 99.0 \\
Ship & 56.6 & 64.0 & 65.9 & 66.5 & 69.1 & 60.3 & 71.3 & 51.6 & 63.2 & 62.5 & 63.3 & 67.8 & 67.9 \\
Storage tank & 64.2 & 68.1 & 69.9 & 71.1 & 72.7 & 67.7 & 73.2 & 62.2 & 68.7 & 67.0 & 68.2 & 70.8 & 71.4 \\
Baseball diamond & 66.4 & 75.0 & 76.7 & 78.4 & 80.3 & 51.5 & 72.8 & 54.2 & 71.8 & 72.5 & 73.7 & 78.9 & 78.3 \\
Tennis court & 79.3 & 86.0 & 87.4 & 87.8 & 88.8 & 78.6 & 88.3 & 75.8 & 86.4 & 82.2 & 83.7 & 88.0 & 87.8 \\
Basketball court & 51.7 & 62.3 & 62.0 & 66.1 & 68.9 & 52.6 & 65.5 & 49.8 & 63.0 & 56.0 & 59.1 & 65.8 & 64.1 \\
Ground track field & 40.7 & 57.2 & 58.7 & 61.0 & 61.3 & 34.2 & 53.0 & 36.7 & 53.6 & 50.4 & 51.6 & 60.3 & 61.6 \\
Bridge & 13.0 & 21.3 & 30.0 & 32.3 & 37.6 & 13.5 & 25.4 & 11.8 & 25.1 & 19.7 & 26.5 & 34.2 & 35.1 \\
Large vehicle & 49.5 & 54.9 & 57.8 & 58.4 & 60.7 & 52.8 & 62.8 & 46.4 & 56.1 & 53.5 & 54.2 & 59.0 & 58.9 \\
Small vehicle & 32.6 & 37.9 & 41.2 & 42.3 & 43.9 & 42.5 & 50.3 & 31.3 & 39.0 & 36.2 & 36.6 & 41.8 & 42.2 \\
Helicopter & 37.5 & 43.8 & 43.7 & 43.5 & 46.4 & 34.6 & 44.4 & 29.3 & 39.5 & 38.5 & 36.9 & 43.8 & 39.6 \\
Swimming pool & 36.7 & 46.2 & 48.1 & 50.0 & 51.3 & 38.7 & 50.7 & 32.9 & 46.2 & 37.6 & 37.4 & 47.7 & 47.4 \\
Roundabout & 52.9 & 60.4 & 68.0 & 66.0 & 73.3 & 43.6 & 60.7 & 44.3 & 58.6 & 57.7 & 59.5 & 71.0 & 64.1 \\
Soccer field & 64.1 & 73.6 & 74.7 & 75.6 & 76.7 & 56.5 & 71.9 & 59.5 & 72.2 & 69.3 & 71.2 & 76.0 & 76.0 \\
Plane & 72.0 & 77.2 & 79.1 & 80.0 & 81.3 & 77.0 & 83.5 & 69.6 & 77.0 & 74.6 & 75.5 & 80.1 & 80.1 \\
Harbor & 39.8 & 47.4 & 50.2 & 51.1 & 52.7 & 45.9 & 56.1 & 36.6 & 48.0 & 44.2 & 45.5 & 50.5 & 50.2 \\
\midrule
mIoU & 53.5 & 60.9 & 63.3 & 64.3 & 66.5 & 53.0 & 64.3 & 49.4 & 60.5 & 57.5 & 58.9 & 64.7 & 64.0 \\
fg-mIoU & 50.5 & 58.4 & 60.9 & 62.0 & 64.3 & 50.0 & 62.0 & 46.1 & 57.9 & 54.8 & 56.2 & 62.4 & 61.6 \\
Runs & 3 & 3 & 3 & 3 & 3 & 3 & 3 & 3 & 3 & 3 & 3 & 3 & 3 \\
\bottomrule
\end{longtable}

\end{table}

\section{Screens and Sensitivity}\label{supp:screens}

Table~S3 collects the screens on LoveDA, each comparing one change with a
three-run reference trained the same way. In the head rows, the linear head reads
the normalized patch tokens of several blocks concatenated along the channel
dimension, blocks 3, 6, 9 and 12 or blocks 9 to 12 of the 12 in ViT-B, instead of
the last block alone, with no learned fusion weights
(Section~\mainref{sec:model}{III-B}). The loss row adds the Lov\'{a}sz-Softmax
loss~\cite{Berman2018lovasz} to the cross-entropy with weight 0.5, computed per
image over the classes present in it and averaged over the batch. The placement
rows change which projections of each block carry LoRA: query and value (the
default); key, query, value and the attention output projection (q/k/v/o); the
output projection alone; the two linear layers of the block's MLP; or
combinations of these. Here ``layers 0--5'' and ``layers 6--11'' restrict LoRA to
the first or last six of the 12 blocks, numbered from 0, whereas the head layers
above are block outputs numbered from 1. One row also trains the MLP adapters at
a LoRA learning rate of $5\times10^{-5}$. LoRA $r=8$ on q/k/v/o has as many
parameters as $r=16$ on query and value and is compared with that configuration;
it is the only placement with three runs, and its difference on test,
$+0.39$ $[+0.03, +0.75]$, is the difference in
Table~\mainref{tab:ledger}{I} that appears only on test. Restricting LoRA to the first six blocks is the
only placement below its reference on both splits. The last row repeats full
fine-tuning with the backbone learning rate that was not selected,
$5\times10^{-5}$, which also scores above every LoRA $r=32$ run on test
(Section~\mainref{sec:protocol}{III-D}). Single runs carry no interval; their
arrows compare them with all three reference runs.

\begin{table}[!htbp]
\centering
\caption{Screens on LoveDA (ViT-B/14), each against the three-run reference named
in its block. $\Delta$: difference from the reference, with a Welch 95\% interval
for three-run rows; $^{\dagger}$: single run; $^{\uparrow}$/$^{\downarrow}$: all
runs above/below all reference runs. LoRA layers are numbered 0--11; head layers
are block outputs numbered 1--12.}
\label{tab:S3}
\footnotesize
\begin{longtable}{@{}lrrrr@{}}
\toprule
Configuration & Val & Val $\Delta$ vs reference & Test & Test $\Delta$ vs reference \\
\midrule
\endfirsthead
\multicolumn{5}{@{}l}{\textit{Table S3 (continued)}} \\
\toprule
Configuration & Val & Val $\Delta$ vs reference & Test & Test $\Delta$ vs reference \\
\midrule
\endhead
\multicolumn{5}{@{}l}{\textit{Reference: LoRA r8, val 52.81 $\pm$ 0.89, test 52.71 $\pm$ 0.62 (3 runs)}} \\
LoRA r8, head on layers 3/6/9/12 & 52.97 $\pm$ 0.56 & +0.15 [$-$1.66, +1.97] & 52.80 $\pm$ 0.12 & +0.10 [$-$1.38, +1.57] \\
LoRA r8, head on layers 9-12 & 53.18$^\dagger$ & +0.36 & 52.74$^\dagger$ & +0.03 \\
LoRA r8, CE + 0.5 Lov\'{a}sz & 53.15 $\pm$ 1.07 & +0.34 [$-$1.91, +2.60] & 52.68 $\pm$ 0.60 & $-$0.03 [$-$1.41, +1.36] \\
r8 on q/k/v/o, layers 6-11 & 53.75$^\dagger$ & +0.94$^{\uparrow}$ & 53.03$^\dagger$ & +0.32 \\
r8 on q/k/v/o + MLP, all layers & 53.63$^\dagger$ & +0.82$^{\uparrow}$ & 53.62$^\dagger$ & +0.91$^{\uparrow}$ \\
r8 on MLP, all layers & 51.43$^\dagger$ & $-$1.38$^{\downarrow}$ & 52.81$^\dagger$ & +0.10 \\
r8 on MLP, layers 6-11 & 52.92$^\dagger$ & +0.11 & 53.90$^\dagger$ & +1.19$^{\uparrow}$ \\
r8 on MLP, LoRA lr 5e-5 & 51.60$^\dagger$ & $-$1.21$^{\downarrow}$ & 53.03$^\dagger$ & +0.33 \\
r8 on attention output only & 53.03$^\dagger$ & +0.22 & 52.52$^\dagger$ & $-$0.19 \\
r8 on q/v, layers 0-5 & 50.23$^\dagger$ & $-$2.58$^{\downarrow}$ & 51.40$^\dagger$ & $-$1.31$^{\downarrow}$ \\
r8 on q/v, layers 6-11 & 53.24$^\dagger$ & +0.43 & 52.43$^\dagger$ & $-$0.27 \\
r8 on q/v + MLP & 53.19$^\dagger$ & +0.38 & 53.01$^\dagger$ & +0.30 \\
\multicolumn{5}{@{}l}{\textit{Reference: LoRA r16, val 53.29 $\pm$ 0.78, test 52.78 $\pm$ 0.15 (3 runs)}} \\
r8 on q/k/v/o, all layers & 53.56 $\pm$ 0.72 & +0.27 [$-$1.43, +1.97] & 53.17 $\pm$ 0.16 & +0.39 [+0.03, +0.75]$^{\uparrow}$ \\
\multicolumn{5}{@{}l}{\textit{Reference: Full FT (backbone lr 1e-5), val 53.00 $\pm$ 0.64, test 53.77 $\pm$ 0.18 (3 runs)}} \\
Full FT (backbone lr 5e-5) & 53.02$^\dagger$ & +0.01 & 53.70$^\dagger$ & $-$0.06 \\
\bottomrule
\end{longtable}

\end{table}

Table~S4 is the sensitivity check of the settings that were fixed before the
experiments (Section~\mainref{sec:protocol}{III-D}): single runs with seed 0 that
change $\alpha$ or the LoRA learning rate from the defaults ($\alpha=8$,
$2\times10^{-4}$) at $r=1$ and $r=32$, ranked among all ten runs on each split. At
$r=1$, three of the four variants score above the default on validation, and the
one that scores best there, a LoRA learning rate of $10^{-3}$, scores worst of all
ten on test (Section~\mainref{sec:loveda-gap}{IV-A}). At $r=32$, the default
scores highest on validation. The defaults were not changed after this check.

\begin{table}[!htbp]
\centering
\caption{Sensitivity of the fixed settings on LoveDA (ViT-B/14): single runs
(seed 0) that change $\alpha$ or the LoRA learning rate from the defaults
($\alpha=8$, $2\times10^{-4}$), ranked among all ten runs on each split.}
\label{tab:S4}
\footnotesize
\begin{longtable}{@{}lrrrr@{}}
\toprule
Setting (single run) & Val & Test & Val rank & Test rank \\
\midrule
\endfirsthead
\multicolumn{5}{@{}l}{\textit{Table S4 (continued)}} \\
\toprule
Setting (single run) & Val & Test & Val rank & Test rank \\
\midrule
\endhead
\multicolumn{5}{@{}l}{\textit{LoRA r1 (ranks among all 10 runs)}} \\
LoRA r1, defaults (seed 0) & 51.40 & 52.13 & 9 & 8 \\
LoRA r1, alpha 4 & 52.17 & 52.24 & 8 & 7 \\
LoRA r1, alpha 16 & 51.17 & 51.92 & 10 & 9 \\
LoRA r1, LoRA lr 1e-3 & 52.77 & 50.80 & 5 & 10 \\
LoRA r1, LoRA lr 5e-5 & 52.46 & 52.72 & 6 & 5 \\
\multicolumn{5}{@{}l}{\textit{LoRA r32 (ranks among all 10 runs)}} \\
LoRA r32, defaults (seed 0) & 53.87 & 53.19 & 1 & 2 \\
LoRA r32, alpha 4 & 53.35 & 53.00 & 4 & 3 \\
LoRA r32, alpha 16 & 53.66 & 52.36 & 3 & 6 \\
LoRA r32, LoRA lr 1e-3 & 53.69 & 53.39 & 2 & 1 \\
LoRA r32, LoRA lr 5e-5 & 52.44 & 52.94 & 7 & 4 \\
\bottomrule
\end{longtable}

\end{table}

\section{LoveDA Studies}\label{supp:loveda}

Table~S5 gives the label-fraction chains of Fig.~\mainref{fig:scale}{2}(b). For
each seed, the Train images are shuffled once and the first 5, 10, 25 or 50\% are
kept, so every smaller subset lies inside every larger one, and the $r=1$ and
$r=32$ runs of a seed train on the same images; each chain ends with the
full-data run of the same seed from the rank sweep. The smaller fractions train
for proportionally more epochs, but incomplete batches are dropped, so the runs
at 100, 50, 25, 10 and 5\% take 2,340, 2,340, 2,280, 2,100 and 1,800 steps. Each
chain's slope is fitted on $\log_2$ of the fraction over its five points; the last
rows of the table test whether the three chains of one rank share a slope
(Section~\mainref{sec:stats}{III-E}) and give the mean of the three slopes with a
$t$ interval. The chains are not smooth: on test, the chain of seed 2 scores
lower at 25\% than at 10\% at both ranks.

\begin{table}[!htbp]
\centering
\caption{LoveDA label fractions (ViT-B/14, batch size 32): validation and test
mIoU of each nested chain, one per seed, with $r=1$ and $r=32$ of a seed trained
on the same images; 100\% is the rank-sweep run of that seed. Slope:
least-squares slope of test mIoU on $\log_2$ of the fraction, per doubling. 25\%
share: test mIoU at 25\% as a share of the chain's test mIoU at 100\%. Last rows:
$F$ test of one common slope for the three chains, and the mean chain slope with a
$t$ 95\% interval.}
\label{tab:S5}
\footnotesize
\begin{longtable}{@{}lrrrrrrrrrrrr@{}}
\toprule
 & \multicolumn{5}{c}{Validation mIoU at \% of labels} & \multicolumn{5}{c}{Test mIoU at \% of labels} & \multicolumn{2}{c}{Test} \\
\cmidrule(lr){2-6} \cmidrule(lr){7-11} \cmidrule(lr){12-13}
Chain & 5 & 10 & 25 & 50 & 100 & 5 & 10 & 25 & 50 & 100 & slope & 25\% share \\
\midrule
\endfirsthead
\multicolumn{13}{@{}l}{\textit{Table S5 (continued)}} \\
\toprule
 & \multicolumn{5}{c}{Validation mIoU at \% of labels} & \multicolumn{5}{c}{Test mIoU at \% of labels} & \multicolumn{2}{c}{Test} \\
\cmidrule(lr){2-6} \cmidrule(lr){7-11} \cmidrule(lr){12-13}
Chain & 5 & 10 & 25 & 50 & 100 & 5 & 10 & 25 & 50 & 100 & slope & 25\% share \\
\midrule
\endhead
\multicolumn{13}{@{}l}{\textit{LoRA r1}} \\
seed 0 & 43.5 & 46.2 & 50.1 & 51.8 & 51.4 & 46.9 & 50.1 & 51.1 & 52.0 & 52.1 & +1.13 & 98.0\% \\
seed 1 & 48.9 & 50.0 & 50.2 & 51.9 & 51.3 & 50.1 & 50.7 & 51.9 & 52.8 & 53.0 & +0.73 & 97.9\% \\
seed 2 & 47.9 & 50.6 & 51.2 & 52.2 & 52.0 & 49.8 & 52.1 & 50.3 & 51.9 & 52.7 & +0.49 & 95.5\% \\
mean & 46.8 & 48.9 & 50.5 & 52.0 & 51.5 & 48.9 & 51.0 & 51.1 & 52.2 & 52.6 & +0.78 &  \\
\multicolumn{13}{@{}l}{\textit{LoRA r32}} \\
seed 0 & 47.3 & 50.3 & 52.2 & 53.1 & 53.9 & 45.8 & 50.3 & 51.4 & 51.9 & 53.2 & +1.49 & 96.7\% \\
seed 1 & 49.9 & 51.1 & 51.7 & 52.2 & 53.8 & 49.6 & 50.2 & 51.1 & 52.1 & 52.4 & +0.69 & 97.5\% \\
seed 2 & 51.4 & 52.1 & 52.7 & 53.1 & 54.1 & 51.5 & 52.7 & 51.6 & 52.4 & 52.7 & +0.18 & 97.9\% \\
mean & 49.5 & 51.2 & 52.2 & 52.8 & 53.9 & 49.0 & 51.1 & 51.4 & 52.1 & 52.8 & +0.79 &  \\
\midrule
\multicolumn{13}{@{}l}{\textit{r1 val: common-slope test F(2,9) = 6.8, p = 0.016; mean chain slope +1.16 [$-$0.65, +2.97] per doubling}} \\
\multicolumn{13}{@{}l}{\textit{r1 test: common-slope test F(2,9) = 1.7, p = 0.231; mean chain slope +0.78 [$-$0.02, +1.58] per doubling}} \\
\multicolumn{13}{@{}l}{\textit{r32 val: common-slope test F(2,9) = 8.6, p = 0.008; mean chain slope +0.95 [$-$0.18, +2.08] per doubling}} \\
\multicolumn{13}{@{}l}{\textit{r32 test: common-slope test F(2,9) = 7.4, p = 0.012; mean chain slope +0.79 [$-$0.85, +2.43] per doubling}} \\
\bottomrule
\end{longtable}

\end{table}

Table~S6 gives the urban-to-rural runs: the frozen probe and LoRA $r=1$, 8 and
32, three runs each, trained for 30 epochs on the 1,156 urban images of Train and
scored on the 992 rural images of Val~\cite[Table~8]{wang2021loveda}. Every LoRA
run scores above every probe run, and the differences at $r=8$ and $r=32$ exclude
zero, but rank shows no trend: $+0.21$ $[-0.25, +0.67]$ per doubling over the nine
LoRA runs. These runs cannot be checked on test, because the server scores the
urban and rural test images together (Table~\mainref{tab:ledger}{I}).

\begin{table}[!htbp]
\centering
\caption{Urban-to-rural transfer on LoveDA (ViT-B/14, batch size 32): trained on
the urban Train images and scored on the rural Val images, three runs each; not
scored on test. $\Delta$: difference from the probe with a Welch 95\% interval;
slope: least-squares slope on $\log_2 r$ over the nine LoRA runs, with a $t$ 95\%
interval.}
\label{tab:S6}
\footnotesize
\begin{longtable}{@{}lrr@{}}
\toprule
Configuration & Val mIoU & $\Delta$ vs probe [95\% CI] \\
\midrule
\endfirsthead
\multicolumn{3}{@{}l}{\textit{Table S6 (continued)}} \\
\toprule
Configuration & Val mIoU & $\Delta$ vs probe [95\% CI] \\
\midrule
\endhead
Urban$\rightarrow$Rural, probe & 37.75 $\pm$ 0.09 & -- \\
Urban$\rightarrow$Rural, LoRA r1 & 40.23 $\pm$ 1.93 & +2.47 [$-$2.31, +7.26]$^{\uparrow}$ \\
Urban$\rightarrow$Rural, LoRA r8 & 41.28 $\pm$ 0.66 & +3.53 [+1.93, +5.12]$^{\uparrow}$ \\
Urban$\rightarrow$Rural, LoRA r32 & 41.19 $\pm$ 0.79 & +3.44 [+1.50, +5.38]$^{\uparrow}$ \\
\midrule
LoRA r32 $-$ r1 &  & +0.97 [$-$3.17, +5.10] \\
Slope per rank doubling (r1--r32) &  & +0.21 [$-$0.25, +0.67] \\
\bottomrule
\end{longtable}

\end{table}

Table~S7 gives the run-to-run SD of each configuration on both splits and its
same-run shift, the test minus the validation mIoU of each run, averaged over its
three runs with a $t$ interval. Pooled as the root mean square over the 18
full-data configurations, the SD is 0.61 on validation and 0.32 on test, and it is
larger on validation in 11 of the 18: validation is the noisier split on average
but not in every configuration, and its largest SD, 1.44 for ViT-S, compares with
0.12 on test. The shift is $+1.05$ $[-0.41, +2.52]$ at $r=1$ and $-1.15$
$[-2.16, -0.14]$ at $r=32$. The label-fraction rows, one run per chain, are listed
below the others and are not included in the pooled SD.

The other fact in Section~\mainref{sec:loveda-gap}{IV-A} is the composition of the
splits, given in Table~8 of~\cite{wang2021loveda}. Train comes from eight areas of
Nanjing and Wuhan. Val comes from four areas: two in Nanjing, one in Changzhou, and
Huangpi in Wuhan, which supplies 672 of its 1,669 images (40\%), so that 81\% of
Val comes from the two cities in Train. Test comes from six areas, three of them in
Changzhou, which supply 53\% of its images, so that 47\% comes from Nanjing and
Wuhan. No area appears in two splits.

\begin{table}[!htbp]
\centering
\caption{Run-to-run spread and same-run shift on LoveDA (ViT-B/14 unless named;
backbone rows at batch size 8). SD: over the three runs of each configuration.
Shift: each run's test minus validation mIoU, mean with a $t$ 95\% interval.
Pooled SD: root mean square over the 18 full-data configurations. Label-fraction
rows: one run per chain.}
\label{tab:S7}
\footnotesize
\begin{longtable}{@{}lrrrrr@{}}
\toprule
Configuration & Val SD & Test SD & Val & Test & Shift test $-$ val [95\% CI] \\
\midrule
\endfirsthead
\multicolumn{6}{@{}l}{\textit{Table S7 (continued)}} \\
\toprule
Configuration & Val SD & Test SD & Val & Test & Shift test $-$ val [95\% CI] \\
\midrule
\endhead
\multicolumn{6}{@{}l}{\textit{Full training data}} \\
Frozen probe & 0.02 & 0.07 & 48.75 & 50.60 & +1.85 [+1.69, +2.00] \\
LoRA r1 & 0.39 & 0.44 & 51.55 & 52.60 & +1.05 [$-$0.41, +2.52] \\
LoRA r2 & 0.55 & 0.11 & 52.52 & 52.40 & $-$0.12 [$-$1.26, +1.02] \\
LoRA r4 & 0.03 & 0.41 & 52.61 & 52.57 & $-$0.04 [$-$1.12, +1.05] \\
LoRA r8 & 0.89 & 0.62 & 52.81 & 52.71 & $-$0.11 [$-$3.74, +3.53] \\
LoRA r16 & 0.78 & 0.15 & 53.29 & 52.78 & $-$0.51 [$-$2.34, +1.32] \\
LoRA r32 & 0.15 & 0.38 & 53.93 & 52.78 & $-$1.15 [$-$2.16, $-$0.14] \\
Full FT (backbone lr 1e-5) & 0.64 & 0.18 & 53.00 & 53.77 & +0.76 [$-$1.08, +2.60] \\
ViT-S LoRA r32 & 1.44 & 0.12 & 50.35 & 51.27 & +0.92 [$-$2.94, +4.78] \\
ViT-B LoRA r32 & 0.21 & 0.21 & 52.89 & 52.40 & $-$0.49 [$-$1.21, +0.22] \\
ViT-L LoRA r32 & 0.42 & 0.05 & 54.28 & 54.33 & +0.04 [$-$1.09, +1.18] \\
MLP head, probe & 0.14 & 0.27 & 49.67 & 51.93 & +2.27 [+1.54, +2.99] \\
MLP head, LoRA r8 & 0.15 & 0.37 & 52.90 & 52.62 & $-$0.28 [$-$0.87, +0.31] \\
MLP + context head, probe & 0.29 & 0.26 & 50.08 & 52.38 & +2.30 [+0.96, +3.64] \\
MLP + context head, LoRA r8 & 0.36 & 0.39 & 52.72 & 52.77 & +0.05 [$-$1.62, +1.72] \\
LoRA r8, head on layers 3/6/9/12 & 0.56 & 0.12 & 52.97 & 52.80 & $-$0.16 [$-$1.36, +1.03] \\
LoRA r8, CE + 0.5 Lov\'{a}sz & 1.07 & 0.60 & 53.15 & 52.68 & $-$0.47 [$-$4.43, +3.48] \\
r8 on q/k/v/o, all layers & 0.72 & 0.16 & 53.56 & 53.17 & $-$0.39 [$-$2.15, +1.37] \\
\multicolumn{6}{@{}l}{\textit{Nested data fractions (one chain per seed)}} \\
LoRA r1, 5\% of Train & 2.88 & 1.78 & 46.76 & 48.92 & +2.16 [$-$0.60, +4.93] \\
LoRA r32, 5\% of Train & 2.05 & 2.87 & 49.53 & 48.97 & $-$0.56 [$-$2.61, +1.49] \\
LoRA r1, 10\% of Train & 2.40 & 1.01 & 48.93 & 50.98 & +2.05 [$-$2.17, +6.27] \\
LoRA r32, 10\% of Train & 0.92 & 1.45 & 51.17 & 51.07 & $-$0.11 [$-$2.00, +1.78] \\
LoRA r1, 25\% of Train & 0.62 & 0.77 & 50.50 & 51.09 & +0.59 [$-$2.67, +3.85] \\
LoRA r32, 25\% of Train & 0.47 & 0.24 & 52.20 & 51.39 & $-$0.81 [$-$1.39, $-$0.24] \\
LoRA r1, 50\% of Train & 0.22 & 0.53 & 51.98 & 52.23 & +0.25 [$-$1.40, +1.90] \\
LoRA r32, 50\% of Train & 0.49 & 0.23 & 52.80 & 52.13 & $-$0.67 [$-$1.89, +0.55] \\
\midrule
Pooled SD, 18 full-data configurations & 0.61 & 0.32 &  &  & val SD larger in 11 of 18 \\
\bottomrule
\end{longtable}

\end{table}

Table~S8 measures how much reporting the best epoch would have added
(Section~\mainref{sec:disc-pitfalls}{VII-A}). Validation mIoU is computed after
every epoch of a LoveDA run, at 30 evenly spaced epochs of a label-fraction run
and after each of the 16 epochs of an iSAID run, and each run's best value minus
its final value is summarized by study. The median is 0.84 mIoU over the 115
LoveDA runs, the 103 test-scored runs and the 12 urban-to-rural runs, and 0.07
over the 39 iSAID runs. All results in the paper use the final epoch.

\begin{table}[!htbp]
\centering
\caption{Best-epoch optimism: each run's best validation mIoU over its evaluated
epochs minus its final-epoch validation mIoU, summarized by study (median, mean
and maximum over runs).}
\label{tab:S8}
\footnotesize
\begin{longtable}{@{}lrrrr@{}}
\toprule
Dataset / study & Runs & Median & Mean & Max \\
\midrule
\endfirsthead
\multicolumn{5}{@{}l}{\textit{Table S8 (continued)}} \\
\toprule
Dataset / study & Runs & Median & Mean & Max \\
\midrule
\endhead
iSAID: heads & 12 & +0.07 & +0.09 & +0.28 \\
iSAID: rank & 15 & +0.09 & +0.09 & +0.32 \\
iSAID: resolution and context & 12 & +0.07 & +0.08 & +0.32 \\
LoveDA: backbone & 15 & +0.83 & +0.82 & +1.70 \\
LoveDA: urban-to-rural & 12 & +1.23 & +1.50 & +4.23 \\
LoveDA: label fractions & 24 & +0.58 & +0.75 & +2.25 \\
LoveDA: full fine-tuning & 4 & +1.62 & +1.73 & +2.61 \\
LoveDA: head layers & 4 & +1.19 & +1.19 & +1.49 \\
LoveDA: heads & 12 & +0.79 & +0.66 & +1.10 \\
LoveDA: loss & 3 & +0.49 & +1.00 & +2.03 \\
LoveDA: placement & 12 & +0.73 & +0.73 & +1.39 \\
LoveDA: rank & 21 & +0.87 & +0.83 & +1.87 \\
LoveDA: sensitivity & 8 & +0.63 & +0.84 & +1.65 \\
\midrule
All LoveDA runs & 115 & +0.84 & +0.90 & +4.23 \\
All iSAID runs & 39 & +0.07 & +0.09 & +0.32 \\
\bottomrule
\end{longtable}

\end{table}

\section{Diagnostics}\label{supp:diagnostics}

The diagnostics of Section~\mainref{sec:heads-features}{VI-B} use the
final-epoch weights of LoRA $r=8$ (three runs) and of the frozen probe, rebuilt
from each run's recorded arguments. Every validation pixel is scored once, and
each script that scores pixels first reproduces the run's stored validation
score.

Table~S9 gives the token probe. A logistic-regression classifier is fitted on
tokens whose $14\times14$-pixel block is at least 90\% one class and scored by
7-way balanced accuracy. Every tile of the split is visited and at most 8 tokens
per class are taken from each, up to 12,000 per class, so each class is drawn from
710 to 1,622 validation images, and every model is probed on the same tokens. The
probe's own split is by image: 1,168 validation images for fitting and 501 for
testing. The probe uses validation tokens because the adapters were trained on the
Train images: on Train tokens, LoRA leads the frozen features by 4.89 points
(seed 0), against 3.03 on validation tokens. The last two rows repeat the legacy
design, which took Train tokens, filled each class's quota from the first images
it met and split the tokens by token, so that neighbouring tokens of one image fall
on both sides; it reports 95.98\% for frozen features, against 76.10\% for Train
tokens with the current design (Section~\mainref{sec:disc-pitfalls}{VII-A}). Its
LoRA row comes from an earlier run trained at batch size 16 under the superseded
evaluation protocol.

\begin{table}[!htbp]
\centering
\caption{Token probe on LoveDA: 7-way balanced accuracy of a logistic-regression
probe on tokens at least 90\% one class (up to 12,000 per class, at most 8 per
class from each tile), with the probe's fitting and test sets split by image or,
in the legacy design, by token. LoRA $r=8$: final-epoch weights; three runs as
mean $\pm$ SD.}
\label{tab:S9}
\footnotesize
\begin{longtable}{@{}lllr@{}}
\toprule
Features & Tokens & Probe split & Balanced accuracy (\%) \\
\midrule
\endfirsthead
\multicolumn{4}{@{}l}{\textit{Table S9 (continued)}} \\
\toprule
Features & Tokens & Probe split & Balanced accuracy (\%) \\
\midrule
\endhead
Frozen backbone & Val & by image & 74.73 \\
Frozen backbone & Train & by image & 76.10 \\
LoRA r8 (3 runs) & Val & by image & 77.76 $\pm$ 0.22 \\
LoRA r8, seed 0 & Train & by image & 80.99 \\
Frozen backbone, legacy design & Train & by token & 95.98 \\
LoRA r8, legacy design (superseded checkpoint) & Train & by token & 98.25 \\
\bottomrule
\end{longtable}

\end{table}

Table~S10 asks whether the trained linear head reads all that is linearly
available in the tokens. Heads are fitted by logistic regression on 112,421 Train
tokens, sampled from every Train tile, and evaluated densely on validation in
place of the trained head, dropping the probe's simplifications one at a time:
balanced classes on tokens at least 90\% one class (A), natural class frequencies
on the same tokens (B), and natural frequencies on all tokens (C). The first row
re-scores each run's trained head and reproduces its stored mIoU to within 0.05.
The trained head scores $2.13 \pm 0.30$ above the best fitted head, and balancing
the classes costs $4.11 \pm 0.23$, both as mean $\pm$ SD of the per-run
differences.

\begin{table}[!htbp]
\centering
\caption{Linear readouts on LoveDA validation (mIoU): the trained linear head
against heads fitted by logistic regression on Train tokens and evaluated densely
on validation. Pure tokens: at least 90\% one class. LoRA $r=8$: mean $\pm$ SD
over three runs; frozen: seed 0.}
\label{tab:S10}
\footnotesize
\begin{longtable}{@{}lrr@{}}
\toprule
Head on last-layer tokens & LoRA r8 (3 runs) & Frozen (seed 0) \\
\midrule
\endfirsthead
\multicolumn{3}{@{}l}{\textit{Table S10 (continued)}} \\
\toprule
Head on last-layer tokens & LoRA r8 (3 runs) & Frozen (seed 0) \\
\midrule
\endhead
Trained linear head (the run's own) & 52.82 $\pm$ 0.90 & 48.75 \\
Fitted: balanced classes, pure tokens & 45.94 $\pm$ 1.04 & 43.49 \\
Fitted: natural class frequencies, pure tokens & 50.06 $\pm$ 0.95 & 47.43 \\
Fitted: natural class frequencies, all tokens & 50.69 $\pm$ 0.84 & 47.96 \\
\midrule
Trained $-$ best fitted (per run) & +2.13 $\pm$ 0.30 & +0.79 \\
Cost of balancing classes (B $-$ A, per run) & +4.11 $\pm$ 0.23 & +3.94 \\
\bottomrule
\end{longtable}

\end{table}

Table~S11 groups the validation pixels by the purity of their token, the share of
the token's labeled pixels that belong to its most common class, computed from the
full tile labels. Tokens at least 99\% one class hold 84.3\% of the pixels and
75.0\% of LoRA's errors (76.2\% of the frozen probe's). The four less pure bands
are 1.43 to 2.06 times as error-prone per pixel but together hold 15.7\% of the
pixels and 25.0\% of the errors, so most errors fall inside uniform regions rather
than at class boundaries.

\begin{table}[!htbp]
\centering
\caption{LoveDA validation pixels by the purity of their $14\times14$-pixel token
(the share of its labeled pixels in its most common class). Error ratio: share of
the errors over share of the pixels. LoRA $r=8$: mean over three runs; frozen:
seed 0.}
\label{tab:S11}
\footnotesize
\begin{longtable}{@{}lrrrrr@{}}
\toprule
Token purity & Pixels (\%) & Errors, LoRA r8 (\%) & Error ratio & Accuracy, LoRA r8 (\%) & Errors, frozen (\%) \\
\midrule
\endfirsthead
\multicolumn{6}{@{}l}{\textit{Table S11 (continued)}} \\
\toprule
Token purity & Pixels (\%) & Errors, LoRA r8 (\%) & Error ratio & Accuracy, LoRA r8 (\%) & Errors, frozen (\%) \\
\midrule
\endhead
$<$0.50 & 0.2 & 0.4 & 2.06 & 40.2 & 0.4 \\
0.50--0.70 & 5.5 & 9.4 & 1.70 & 50.5 & 8.9 \\
0.70--0.90 & 5.9 & 9.3 & 1.58 & 53.9 & 8.9 \\
0.90--0.99 & 4.1 & 5.9 & 1.43 & 58.5 & 5.7 \\
0.99--1.00 & 84.3 & 75.0 & 0.89 & 74.1 & 76.2 \\
\bottomrule
\end{longtable}

\end{table}

Tables~S12 and~S14 give, for each class, its share of the validation pixels, how
often it is predicted relative to that share, its recall and precision, and the
share of its misclassified pixels that were predicted as background, each the mean
over three runs of LoRA $r=8$ and three of the frozen probe; the last row pools the
misclassified pixels of all classes other than background. On LoveDA, background
is predicted 1.17 times as often as it occurs (1.26 for the probe), and barren land
0.46 times (0.55), with recall 28.8\% and precision 63.6\% (22.2\% and 40.3\%). On iSAID, with LoRA, 13 of the 15 object classes, all but basketball court and helicopter, are
predicted less often than they occur and have recall below precision.

\begin{table}[!htbp]
\centering
\caption{LoveDA validation confusion summary, mean over three runs each of LoRA
$r=8$ and the frozen probe. Predicted / true share: how often a class is predicted
relative to its share of the pixels. Misses to background: share of a class's
misclassified pixels predicted as background; last row pooled over all classes
other than background.}
\label{tab:S12}
\footnotesize
\begin{longtable}{@{}lrrrrrrrrr@{}}
\toprule
 &  & \multicolumn{2}{c}{Predicted / true share} & \multicolumn{2}{c}{Recall (\%)} & \multicolumn{2}{c}{Precision (\%)} & \multicolumn{2}{c}{Misses to background (\%)} \\
\cmidrule(lr){3-4} \cmidrule(lr){5-6} \cmidrule(lr){7-8} \cmidrule(lr){9-10}
Class & True share (\%) & LoRA r8 & Frozen & LoRA r8 & Frozen & LoRA r8 & Frozen & LoRA r8 & Frozen \\
\midrule
\endfirsthead
\multicolumn{10}{@{}l}{\textit{Table S12 (continued)}} \\
\toprule
 &  & \multicolumn{2}{c}{Predicted / true share} & \multicolumn{2}{c}{Recall (\%)} & \multicolumn{2}{c}{Precision (\%)} & \multicolumn{2}{c}{Misses to background (\%)} \\
\cmidrule(lr){3-4} \cmidrule(lr){5-6} \cmidrule(lr){7-8} \cmidrule(lr){9-10}
Class & True share (\%) & LoRA r8 & Frozen & LoRA r8 & Frozen & LoRA r8 & Frozen & LoRA r8 & Frozen \\
\midrule
\endhead
Background & 36.10 & 1.17 & 1.26 & 73.3 & 74.1 & 62.6 & 58.7 & -- & -- \\
Building & 7.21 & 1.05 & 1.04 & 80.8 & 78.2 & 76.7 & 75.1 & 94.7 & 95.0 \\
Road & 4.67 & 0.75 & 0.74 & 63.4 & 61.6 & 84.2 & 83.4 & 90.9 & 91.6 \\
Water & 11.71 & 1.06 & 1.04 & 83.8 & 82.6 & 79.4 & 79.3 & 72.3 & 71.5 \\
Barren & 4.36 & 0.46 & 0.55 & 28.8 & 22.2 & 63.6 & 40.3 & 80.3 & 76.2 \\
Forest & 7.37 & 0.79 & 0.64 & 54.9 & 43.0 & 69.3 & 67.6 & 83.7 & 82.6 \\
Agriculture & 28.58 & 0.92 & 0.85 & 71.8 & 65.8 & 78.0 & 77.7 & 77.9 & 83.5 \\
\midrule
All other classes & 63.90 & -- & -- & -- & -- & -- & -- & 81.1 & 82.6 \\
\bottomrule
\end{longtable}

\end{table}

Table~S13 gives post-hoc logit adjustment~\cite{menon2021longtail}: $\tau$ times
the logarithm of the training class prior, counted over every labeled Train pixel
once, is subtracted from the logits before the argmax; $\tau=0$ is the model as
trained and $\tau=1$ the balanced-error setting. Each entry is the change in
validation mIoU from $\tau=0$. The grid is finer on iSAID because its log priors
span about 9.4 nats, against 1.9 on LoveDA, so the same $\tau$ moves iSAID logits
about five times as far. The best $\tau$ is chosen on validation, so its gain is an
upper bound, but the gain appears in every run: at $\tau=0.25$ on LoveDA (at least
$+0.35$ with LoRA and $+0.43$ frozen), and on iSAID at $\tau=0.075$ with LoRA (at
least $+0.61$) and $\tau=0.1$ frozen (at least $+1.15$). The balanced-error
setting costs 1.46 and 3.62 mIoU on LoveDA.

\begin{table}[!htbp]
\centering
\caption{Post-hoc logit adjustment on validation: change in mIoU from $\tau=0$ when
$\tau$ times the log training prior is subtracted from the logits, mean (min, max)
over three runs each of LoRA $r=8$ and the frozen probe.}
\label{tab:S13}
\footnotesize
\begin{longtable}{@{}lrr@{}}
\toprule
$\tau$ & LoRA r8: $\Delta$ mIoU, mean (min, max) & Frozen: $\Delta$ mIoU, mean (min, max) \\
\midrule
\endfirsthead
\multicolumn{3}{@{}l}{\textit{Table S13 (continued)}} \\
\toprule
$\tau$ & LoRA r8: $\Delta$ mIoU, mean (min, max) & Frozen: $\Delta$ mIoU, mean (min, max) \\
\midrule
\endhead
\multicolumn{3}{@{}l}{\textit{LoveDA val}} \\
0.25 & +0.43 (+0.35, +0.58) & +0.46 (+0.43, +0.49) \\
0.5 & +0.32 (+0.14, +0.60) & $-$0.09 ($-$0.15, $-$0.04) \\
0.75 & $-$0.31 ($-$0.57, +0.05) & $-$1.53 ($-$1.61, $-$1.46) \\
1 & $-$1.46 ($-$1.76, $-$1.05) & $-$3.62 ($-$3.73, $-$3.55) \\
1.25 & $-$3.06 ($-$3.33, $-$2.61) & $-$6.10 ($-$6.22, $-$6.03) \\
1.5 & $-$4.97 ($-$5.20, $-$4.53) & $-$8.63 ($-$8.75, $-$8.54) \\
\multicolumn{3}{@{}l}{\textit{iSAID val}} \\
0.025 & +0.34 (+0.32, +0.35) & +0.50 (+0.48, +0.51) \\
0.05 & +0.55 (+0.53, +0.58) & +0.86 (+0.83, +0.88) \\
0.075 & +0.64 (+0.61, +0.70) & +1.09 (+1.05, +1.13) \\
0.1 & +0.61 (+0.54, +0.71) & +1.20 (+1.15, +1.24) \\
0.15 & +0.22 (+0.12, +0.37) & +1.01 (+0.96, +1.07) \\
0.2 & $-$0.57 ($-$0.67, $-$0.38) & +0.34 (+0.26, +0.39) \\
0.25 & $-$1.70 ($-$1.87, $-$1.48) & $-$0.83 ($-$0.93, $-$0.76) \\
0.5 & $-$10.84 ($-$11.42, $-$10.29) & $-$11.87 ($-$12.00, $-$11.78) \\
1 & $-$30.54 ($-$30.74, $-$30.35) & $-$33.85 ($-$33.95, $-$33.72) \\
\bottomrule
\end{longtable}

\end{table}

\begin{table}[!htbp]
\centering
\caption{iSAID validation confusion summary, mean over three runs each of LoRA
$r=8$ and the frozen probe; columns as in Table~S12.}
\label{tab:S14}
\footnotesize
\begin{longtable}{@{}lrrrrrrrrr@{}}
\toprule
 &  & \multicolumn{2}{c}{Predicted / true share} & \multicolumn{2}{c}{Recall (\%)} & \multicolumn{2}{c}{Precision (\%)} & \multicolumn{2}{c}{Misses to background (\%)} \\
\cmidrule(lr){3-4} \cmidrule(lr){5-6} \cmidrule(lr){7-8} \cmidrule(lr){9-10}
Class & True share (\%) & LoRA r8 & Frozen & LoRA r8 & Frozen & LoRA r8 & Frozen & LoRA r8 & Frozen \\
\midrule
\endfirsthead
\multicolumn{10}{@{}l}{\textit{Table S14 (continued)}} \\
\toprule
 &  & \multicolumn{2}{c}{Predicted / true share} & \multicolumn{2}{c}{Recall (\%)} & \multicolumn{2}{c}{Precision (\%)} & \multicolumn{2}{c}{Misses to background (\%)} \\
\cmidrule(lr){3-4} \cmidrule(lr){5-6} \cmidrule(lr){7-8} \cmidrule(lr){9-10}
Class & True share (\%) & LoRA r8 & Frozen & LoRA r8 & Frozen & LoRA r8 & Frozen & LoRA r8 & Frozen \\
\midrule
\endhead
Background & 97.11 & 1.00 & 1.01 & 99.7 & 99.6 & 99.3 & 99.0 & -- & -- \\
Ship & 0.38 & 0.94 & 0.88 & 77.2 & 68.1 & 81.8 & 77.1 & 77.5 & 83.5 \\
Storage tank & 0.09 & 0.91 & 0.88 & 78.7 & 73.3 & 86.2 & 83.7 & 99.9 & 99.4 \\
Baseball diamond & 0.08 & 0.93 & 0.84 & 83.7 & 73.6 & 90.1 & 87.1 & 99.0 & 97.6 \\
Tennis court & 0.24 & 0.95 & 0.95 & 91.1 & 86.3 & 95.5 & 90.8 & 91.5 & 89.3 \\
Basketball court & 0.05 & 1.00 & 0.82 & 76.6 & 62.0 & 76.4 & 75.7 & 68.3 & 81.7 \\
Ground track field & 0.20 & 0.79 & 0.58 & 66.2 & 45.6 & 83.9 & 78.9 & 73.3 & 82.9 \\
Bridge & 0.04 & 0.51 & 0.25 & 34.8 & 14.4 & 69.0 & 58.6 & 99.5 & 97.7 \\
Large vehicle & 0.26 & 0.85 & 0.78 & 67.8 & 59.0 & 79.7 & 75.5 & 93.4 & 95.6 \\
Small vehicle & 0.37 & 0.67 & 0.55 & 48.6 & 38.1 & 72.8 & 69.3 & 95.2 & 95.9 \\
Helicopter & 0.01 & 1.23 & 1.31 & 67.8 & 62.9 & 55.2 & 48.1 & 94.5 & 93.0 \\
Swimming pool & 0.02 & 0.69 & 0.53 & 54.8 & 41.0 & 79.8 & 77.8 & 99.5 & 95.8 \\
Roundabout & 0.02 & 0.90 & 0.79 & 76.9 & 61.9 & 85.5 & 78.4 & 99.8 & 98.4 \\
Soccer field & 0.38 & 0.94 & 0.94 & 82.7 & 75.9 & 88.5 & 80.6 & 79.3 & 89.5 \\
Plane & 0.35 & 0.99 & 0.97 & 87.7 & 82.3 & 89.0 & 85.2 & 99.3 & 99.5 \\
Harbor & 0.39 & 0.75 & 0.65 & 58.3 & 47.0 & 78.2 & 72.2 & 78.8 & 81.4 \\
\midrule
All other classes & 2.89 & -- & -- & -- & -- & -- & -- & 86.8 & 89.8 \\
\bottomrule
\end{longtable}

\end{table}

\section{iSAID Training Length and Resolution Ceiling}\label{supp:isaid}

Table~S15 gives the training-length runs behind the iSAID budget
(Section~\mainref{sec:protocol}{III-D}): LoRA $r=8$ with seed 0, trained for 2,
4, 8 and 16 epochs with otherwise identical arguments. Each doubling gains less,
$+2.80$, $+1.84$ and $+0.73$ mIoU, and the best validation epoch is the last in the 2-, 4- and 8-epoch runs and the 15th in the 16-epoch run, 0.003 above the last, so the iSAID results are at a fixed budget, not at convergence. These
runs were made at an earlier commit than the paper runs; the 16-epoch run has the
configuration and seed of the first paper run, which scores 63.11.

\begin{table}[!htbp]
\centering
\caption{iSAID training length: validation mIoU of LoRA $r=8$ (seed 0) trained
for 2 to 16 epochs with otherwise identical arguments, at the final and at the
best epoch, and of the three paper runs at 16 epochs (mean $\pm$ SD).}
\label{tab:S15}
\footnotesize
\begin{longtable}{@{}lrrl@{}}
\toprule
Training length & Final mIoU & Best-epoch mIoU & Commit \\
\midrule
\endfirsthead
\multicolumn{4}{@{}l}{\textit{Table S15 (continued)}} \\
\toprule
Training length & Final mIoU & Best-epoch mIoU & Commit \\
\midrule
\endhead
2 epochs (LoRA r8, seed 0) & 57.68 & 57.68 & 27f7d66 \\
4 epochs (LoRA r8, seed 0) & 60.48 & 60.48 & 27f7d66 \\
8 epochs (LoRA r8, seed 0) & 62.32 & 62.32 & 27f7d66 \\
16 epochs (LoRA r8, seed 0) & 63.05 & 63.05 & 27f7d66 \\
\midrule
16 epochs, paper runs (LoRA r8, 3 runs) & 63.26 $\pm$ 0.17 &  & e4f978c \\
\bottomrule
\end{longtable}

\end{table}

Table~S16 gives the resolution ceiling of Section~\mainref{sec:isaid-split}{V-B},
computed without a model. Each ground-truth tile is pooled to a grid of per-token
class fractions and turned back into a full-resolution prediction, either by
painting each token's majority class over its block (nearest) or by upsampling the
fractions bilinearly, as the model upsamples its logits, and taking the argmax;
the prediction is then scored like a model's, every validation pixel once. The
$37\times37$ grid is the model's (518-pixel tiles, 14-pixel patches), and the
$74\times74$ and $148\times148$ grids show what finer grids would allow; the first
row, one token per pixel, checks that the procedure scores 100.00. The last two
columns use the 259-pixel tiles of the 2$\times$ input setting, in which a token
covers 7 native pixels, and for iSAID the table also gives the mean over the 15
object classes (fg-mIoU).

\begin{table}[!htbp]
\centering
\caption{Model-free resolution ceiling (validation mIoU): each ground-truth tile
pooled to per-token class fractions on the given grid and turned back into a
prediction by nearest neighbour (majority class) or bilinear upsampling (as the
model's logits), then scored. $37\times37$ is the model's grid on 518-pixel tiles;
the last two columns use the 259-pixel tiles of the 2$\times$ input setting.
fg-mIoU: mean over the 15 iSAID object classes.}
\label{tab:S16}
\footnotesize
\begin{longtable}{@{}llrrrrr@{}}
\toprule
Token grid & Upsampling & LoveDA mIoU & iSAID mIoU & iSAID fg-mIoU & iSAID 259 px mIoU & fg-mIoU \\
\midrule
\endfirsthead
\multicolumn{7}{@{}l}{\textit{Table S16 (continued)}} \\
\toprule
Token grid & Upsampling & LoveDA mIoU & iSAID mIoU & iSAID fg-mIoU & iSAID 259 px mIoU & fg-mIoU \\
\midrule
\endhead
none (tile itself) & -- & 100.00 & 100.00 & 100.00 & 100.00 & 100.00 \\
37 $\times$ 37 & nearest & 91.11 & 78.64 & 77.26 & 87.75 & 86.96 \\
37 $\times$ 37 & bilinear & 96.46 & 84.95 & 83.98 & 93.95 & 93.56 \\
74 $\times$ 74 & nearest & 95.40 & 87.76 & 86.97 & 92.97 & 92.51 \\
74 $\times$ 74 & bilinear & 98.72 & 94.01 & 93.62 & 97.64 & 97.48 \\
148 $\times$ 148 & nearest & 97.51 & 92.94 & 92.49 & 95.80 & 95.52 \\
148 $\times$ 148 & bilinear & 99.47 & 97.65 & 97.50 & 99.31 & 99.26 \\
\bottomrule
\end{longtable}

\end{table}

\section{Provenance and Hardware}\label{supp:provenance}

Table~S17 maps the 154 registered runs to the nine code commits they were trained
at. Every run writes its commit into its record, and a run made with uncommitted
edits would carry a ``-dirty'' mark; none of the registered runs does. The runs
form 68 configuration families, and each family has its expected seeds, with
arguments that differ only in the seed, the output folder and, for the label
fractions, the subset seed. Nine further families are kept on record but not used
in the paper: the label-fraction runs drawn before the subsets were nested, and
one reproduction check. Of the registered runs, 103 were scored on the test
server: every LoveDA run except the 12 urban-to-rural runs
(Section~\mainref{sec:protocol}{III-D}). A file that maps every run, diagnostic
and test submission to its commit is released with the code.

\begin{table}[!htbp]
\centering
\caption{Run provenance: the code commit each registered run was trained at, with
the number of runs, of test-scored runs, and the studies they belong to. Families
kept on record but not used in the paper are listed at the bottom.}
\label{tab:S17}
\footnotesize
\begin{longtable}{@{}lrr>{\raggedright\arraybackslash}p{0.55\linewidth}@{}}
\toprule
Commit & Runs & Test-scored & Studies \\
\midrule
\endfirsthead
\multicolumn{4}{@{}l}{\textit{Table S17 (continued)}} \\
\toprule
Commit & Runs & Test-scored & Studies \\
\midrule
\endhead
8260c42 & 64 & 52 & LoveDA: backbone, LoveDA: full fine-tuning, LoveDA: head layers, LoveDA: loss, LoveDA: placement, LoveDA: rank, LoveDA: sensitivity, LoveDA: urban-to-rural \\
1a25526 & 24 & 24 & LoveDA: label fractions \\
1a5c1ae & 24 & 12 & LoveDA: heads, iSAID: heads \\
09df13c & 14 & 14 & LoveDA: rank \\
e4f978c & 12 & 0 & iSAID: rank \\
6e82f73 & 6 & 0 & iSAID: resolution and context \\
bedc1ed & 6 & 0 & iSAID: resolution and context \\
d81c91b & 3 & 0 & iSAID: rank \\
17f49cc & 1 & 1 & LoveDA: rank \\
\midrule
Total & 154 & 103 & 68 configuration families \\
Not in the paper &  &  & 8 families: superseded non-nested data-fraction record (p2\_data05\_r1, p2\_data05\_r32, p2\_data10\_r1, p2\_data10\_r32, p2\_data25\_r1, p2\_data25\_r32, p2\_data50\_r1, p2\_data50\_r32) \\
Not in the paper &  &  & 1 family: reproduction check of p2\_lora\_r8\_s0 on 1a5c1ae (p2\_repro\_lora\_r8) \\
\bottomrule
\end{longtable}

\end{table}

Table~S18 shows what the lowered power limit changes. Every timing in the paper,
in Table~\mainref{tab:efficiency}{V} and Table~S20, was measured with the GPU, an
NVIDIA RTX 3090 Ti, limited to 292.5~W, 65\% of its 450~W default, at stock clocks
and a fixed fan speed; the limit was lowered to keep the card cool through days of
continuous training. Four configurations were run continuously at that limit
and at the default: 60~s of warm-up, 300~s of training and, after another 10~s,
60~s of inference on 1024-pixel images, with 60~s of rest between
configurations, while the driver's power and temperature readings were logged
every 0.5~s; energy is the mean power times the wall time. Compared with the
default, the lower limit makes training 7 to 14\% slower and inference 5 to 7\%
slower, but uses 23 to 25\% less energy per training image and 21 to 24\% less per
inferred image, and the GPU averages 57 to 59\,$^\circ$C over the last minute of
training instead of 70 to 75\,$^\circ$C. At the lower limit, every configuration
trains at 0.998 to 1.024 times the speed measured in its short benchmark for
Table~\mainref{tab:efficiency}{V} or Table~S20, and its temperature had levelled
off, rising by at most 0.2\,$^\circ$C over the last minute. The temperature targets
of the tuning software, 65\,$^\circ$C at the lower limit and 83\,$^\circ$C at the
default, were never reached (peaks of 59 and 76\,$^\circ$C).

\begin{table}[!htbp]
\centering
\caption{Power-limit check on the RTX 3090 Ti: four configurations run
continuously at 65\% (292.5~W) and 100\% (450~W) of the default power limit.
Training: images per second, mean power, energy per image and mean GPU
temperature over the last minute; inference: time, mean power and energy per
1024-pixel LoveDA image (four 518-pixel tiles). Third row of each block: change
at 65\% relative to 100\%.}
\label{tab:S18}
\footnotesize
\begin{longtable}{@{}lrrrrrrr@{}}
\toprule
 & \multicolumn{4}{c}{Training} & \multicolumn{3}{c}{Inference, one 1024 px image} \\
\cmidrule(lr){2-5} \cmidrule(lr){6-8}
Power limit & img/s & W & J/img & $^\circ$C & ms & W & J \\
\midrule
\endfirsthead
\multicolumn{8}{@{}l}{\textit{Table S18 (continued)}} \\
\toprule
 & \multicolumn{4}{c}{Training} & \multicolumn{3}{c}{Inference, one 1024 px image} \\
\cmidrule(lr){2-5} \cmidrule(lr){6-8}
Power limit & img/s & W & J/img & $^\circ$C & ms & W & J \\
\midrule
\endhead
\multicolumn{8}{@{}l}{\textit{Probe, ViT-B, batch 32}} \\
292.5 W (65\%) & 137.2 & 289 & 2.11 & 58.7 & 29.0 & 292 & 8.44 \\
450 W (100\%) & 147.5 & 403 & 2.73 & 70.5 & 27.1 & 404 & 10.97 \\
65\% vs 100\% & $-$6.9\% & $-$28.2\% & $-$22.9\% & $-$11.8 & +6.7\% & $-$27.9\% & $-$23.0\% \\
\multicolumn{8}{@{}l}{\textit{LoRA r32, ViT-B, batch 32}} \\
292.5 W (65\%) & 48.3 & 290 & 6.00 & 58.0 & 31.7 & 291 & 9.24 \\
450 W (100\%) & 54.2 & 434 & 8.00 & 73.3 & 30.1 & 395 & 11.90 \\
65\% vs 100\% & $-$10.9\% & $-$33.1\% & $-$24.9\% & $-$15.3 & +5.4\% & $-$26.3\% & $-$22.3\% \\
\multicolumn{8}{@{}l}{\textit{Full FT, ViT-B, batch 32}} \\
292.5 W (65\%) & 41.8 & 290 & 6.93 & 57.2 & 28.8 & 291 & 8.40 \\
450 W (100\%) & 46.8 & 432 & 9.23 & 73.8 & 27.1 & 405 & 11.01 \\
65\% vs 100\% & $-$10.6\% & $-$32.9\% & $-$24.9\% & $-$16.6 & +6.3\% & $-$28.2\% & $-$23.7\% \\
\multicolumn{8}{@{}l}{\textit{LoRA r32, ViT-L, batch 8}} \\
292.5 W (65\%) & 15.9 & 292 & 18.39 & 57.4 & 97.9 & 291 & 28.49 \\
450 W (100\%) & 18.4 & 443 & 24.01 & 75.1 & 93.6 & 385 & 36.07 \\
65\% vs 100\% & $-$14.0\% & $-$34.1\% & $-$23.4\% & $-$17.8 & +4.6\% & $-$24.5\% & $-$21.0\% \\
\bottomrule
\end{longtable}

\end{table}

\section{Published Results and Cost at Batch Size 8}\label{supp:published-cost}

Table~S19 collects the published LoveDA test results that
Section~\mainref{sec:loveda-published}{IV-C} sets ours against, with what each
paper states about its training split, test-time augmentation (TTA) and checkpoint
selection; ``n.s.'' marks what a paper does not state. Three of the ten results come
from models trained on Train and Val together, 66\% more labeled images than Train
alone, and the dataset paper reports that test-time augmentation adds 0.6 to 1.2
mIoU~\cite{wang2021loveda}. Our rows are means over three submitted runs, scored
at the final epoch without test-time augmentation.

\begin{table}[!htbp]
\centering
\caption{Published LoveDA test-set results and ours. TTA: test-time augmentation
(MS: multi-scale; n.s.: not stated). Split by ref.: training split stated by
reference to an earlier paper. Val selection: checkpoint chosen on the validation
set. Their Table 1 variant: the model in that paper's Table 1. Our rows: mean
$\pm$ SD of three runs, all submitted. The rows differ in training split,
augmentation, selection and number of runs, so they give context, not a
controlled comparison.}
\label{tab:S19}
\footnotesize
\begin{longtable}{@{}llllr@{}}
\toprule
Method & Backbone & TTA & Notes & Test mIoU \\
\midrule
\endfirsthead
\multicolumn{5}{@{}l}{\textit{Table S19 (continued)}} \\
\toprule
Method & Backbone & TTA & Notes & Test mIoU \\
\midrule
\endhead
\multicolumn{5}{@{}l}{\textit{Published, trained on Train}} \\
HRNet-W32~\cite{wang2021loveda} & HRNet-W32 & none & official baseline & 49.79 \\
UNetFormer~\cite{WANG2022Unetformer} & ResNet18 & MS + flip & -- & 52.4 \\
DecoupleNet-D2~\cite{lu2024decouplenet} & DecoupleNet-D2 & n.s. & split by ref. & 53.1 \\
SFA-Net~\cite{hwang2024SFAnet} & EfficientNet-B3 & n.s. & -- & 54.9 \\
D2LS~\cite{zou2025dynamic} & ConvNeXt-B & n.s. & split by ref.; one run & 55.27 \\
U-Net~\cite{Dimitrovski2024Unet} & MaxViT-S & none & val selection & 56.16 \\
U-Net ensemble~\cite{Dimitrovski2024Unet} & 3 backbones & none & ensemble; val selection & 57.36 \\
\multicolumn{5}{@{}l}{\textit{Published, trained on Train + Val}} \\
AerialFormer-B~\cite{hanyu2024Aerialformer} & Swin-B & n.s. & -- & 54.1 \\
MTP~\cite{wang2024mtp} & ViT-L+RVSA / InternImage-XL & n.s. & -- & 54.17 \\
SelectiveMAE~\cite{Wang2025masked} & ViT-L & n.s. & their Table 1 variant & 54.31 \\
\multicolumn{5}{@{}l}{\textit{Ours, trained on Train}} \\
LoRA r32 & DINOv2 ViT-B/14 & none & final epoch; n = 3 & 52.78 $\pm$ 0.38 \\
Full FT & DINOv2 ViT-B/14 & none & final epoch; n = 3 & 53.77 $\pm$ 0.18 \\
LoRA r32 (batch 8) & DINOv2 ViT-L/14 & none & final epoch; n = 3 & 54.33 $\pm$ 0.05 \\
\bottomrule
\end{longtable}

\end{table}

Table~S20 gives the cost of every backbone at batch size 8, the batch size of the
backbone study (Section~\mainref{sec:training}{III-C}), measured as for
Table~\mainref{tab:efficiency}{V}: on the RTX 3090 Ti at 292.5~W, training as the
median time of 30 steps after 10 warm-up steps on synthetic $518\times518$ crops,
without data loading or validation, and inference as the time to segment one
$1024\times1024$ image as four tiles, with LoRA unmerged. Peak memory is the value
each run stored during training, which the benchmark reproduces; for the probes,
the validation pass sets it. ViT-B full fine-tuning was trained at batch size 32,
so its row is benchmarked at batch size 8 and its peak memory comes from the
benchmark, while its test score comes from the batch-size-32 runs
(Section~\mainref{sec:disc-cost}{VII-B}). That row comes from a second benchmark
pass, which ran the batch-size-32 runs at batch size 8; where it overlaps the
first, for the ViT-B probe and LoRA $r=32$, the memory is the same and the step
times agree within 1.7\%.

\begin{table}[!htbp]
\centering
\caption{Cost of every backbone at batch size 8 on one RTX 3090 Ti at 292.5~W,
measured as in Table~\mainref{tab:efficiency}{V}. $^{*}$Peak memory set by the
validation pass. $^{\ddagger}$Trained at batch size 32 and benchmarked at batch
size 8; test score of the batch-size-32 runs. Test mIoU: mean $\pm$ SD of three
runs; $^{\dagger}$single run.}
\label{tab:S20}
\footnotesize
\begin{longtable}{@{}lrrrrrr@{}}
\toprule
Method & Trainable & Checkpoint & Peak memory & Training & Inference & Test \\
 & params & (MB) & (GB) & (img/s) & (ms/img) & mIoU \\
\midrule
\endfirsthead
\multicolumn{7}{@{}l}{\textit{Table S20 (continued)}} \\
\toprule
Method & Trainable & Checkpoint & Peak memory & Training & Inference & Test \\
 & params & (MB) & (GB) & (img/s) & (ms/img) & mIoU \\
\midrule
\endhead
ViT-S probe & 2.7K & 0.01 & 0.59$^{*}$ & 273 & 11.7 & 48.39$^\dagger$ \\
ViT-S LoRA r32 & 592.5K & 2.38 & 1.85 & 101 & 13.1 & 51.27 $\pm$ 0.12 \\
ViT-B probe & 5.4K & 0.02 & 1.19$^{*}$ & 129 & 28.8 & 50.74$^\dagger$ \\
ViT-B LoRA r32 & 1.19M & 4.75 & 3.68 & 46.6 & 31.7 & 52.40 $\pm$ 0.21 \\
ViT-B full FT$^\ddagger$ & 86.59M & 346 & 6.36 & 39.0 & 29.2 & 53.77 $\pm$ 0.18 \\
ViT-L probe & 7.2K & 0.03 & 2.82$^{*}$ & 47.0 & 90.8 & 51.41$^\dagger$ \\
ViT-L LoRA r32 & 3.15M & 12.6 & 9.84 & 15.7 & 98.6 & 54.33 $\pm$ 0.05 \\
\bottomrule
\end{longtable}

\end{table}

\section{Further Qualitative Examples}\label{supp:qualitative}

Figs.~S1 and~S2 extend Fig.~\mainref{fig:qualitative}{4} with more examples,
chosen by the same kind of rule and never by eye, from the same runs: the frozen
probe, LoRA $r=32$ and full fine-tuning of ViT-B/14, seed 0, final epoch. On
LoveDA, the rule ranks the validation images in each domain by the per-image mIoU
gain of LoRA over the probe and takes the lower quartile, the median and the upper
quartile, so the examples span the gain rather than show its best cases. On
iSAID, it takes the validation tile with the most pixels of a given class, using
the ground truth alone. Each row gives the three models' per-image mIoU on LoveDA,
the mean IoU over the classes present in the image's labels or predictions, or their
pixel accuracy on the tile on iSAID, from the same scoring as the tables.

\begin{figure}[p]
\centering
\definecolor{slBackground}{RGB}{255,255,255}
\definecolor{slBuilding}{RGB}{220,20,20}
\definecolor{slRoad}{RGB}{255,215,0}
\definecolor{slWater}{RGB}{30,90,230}
\definecolor{slBarren}{RGB}{160,120,190}
\definecolor{slForest}{RGB}{30,160,50}
\definecolor{slAgriculture}{RGB}{240,180,120}
\definecolor{slNoData}{RGB}{128,128,128}
\providecommand*{\slegend}[2]{%
  \mbox{\fcolorbox{black!60}{#1}{\rule{0pt}{0.5em}\rule{0.5em}{0pt}}\,#2}\quad}
\footnotesize
\setlength{\tabcolsep}{1pt}
{\centering \slegend{slBackground}{background}\slegend{slBuilding}{building}\slegend{slRoad}{road}\slegend{slWater}{water}\slegend{slBarren}{barren}\slegend{slForest}{forest}\slegend{slAgriculture}{agriculture}\slegend{slNoData}{no data}\par}
\vspace{4pt}
\begin{tabular}{@{}ccccc@{}}
Image & Ground truth & Frozen probe (5.4K) & LoRA $r=32$ (1.19M) & Full FT (86.6M) \\[2pt]
\includegraphics[width=0.194\textwidth]{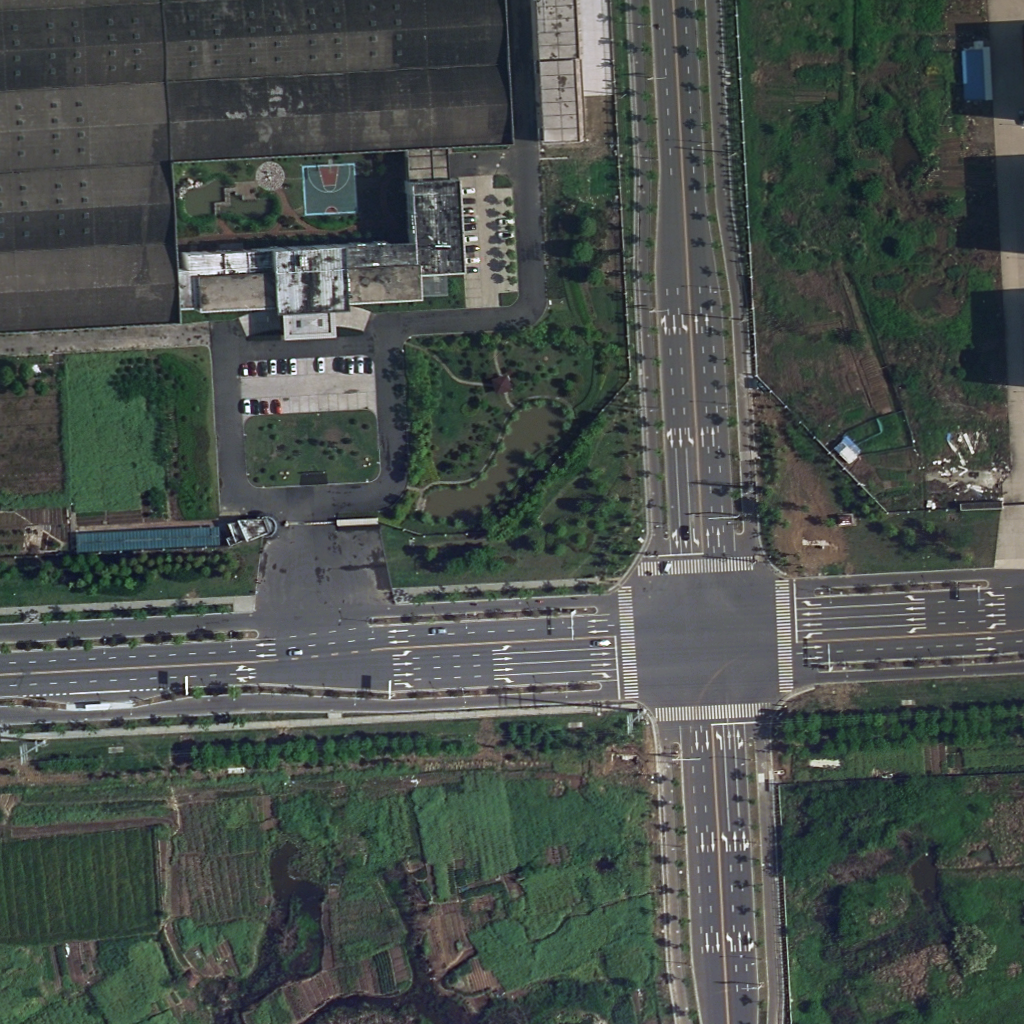} &
\includegraphics[width=0.194\textwidth]{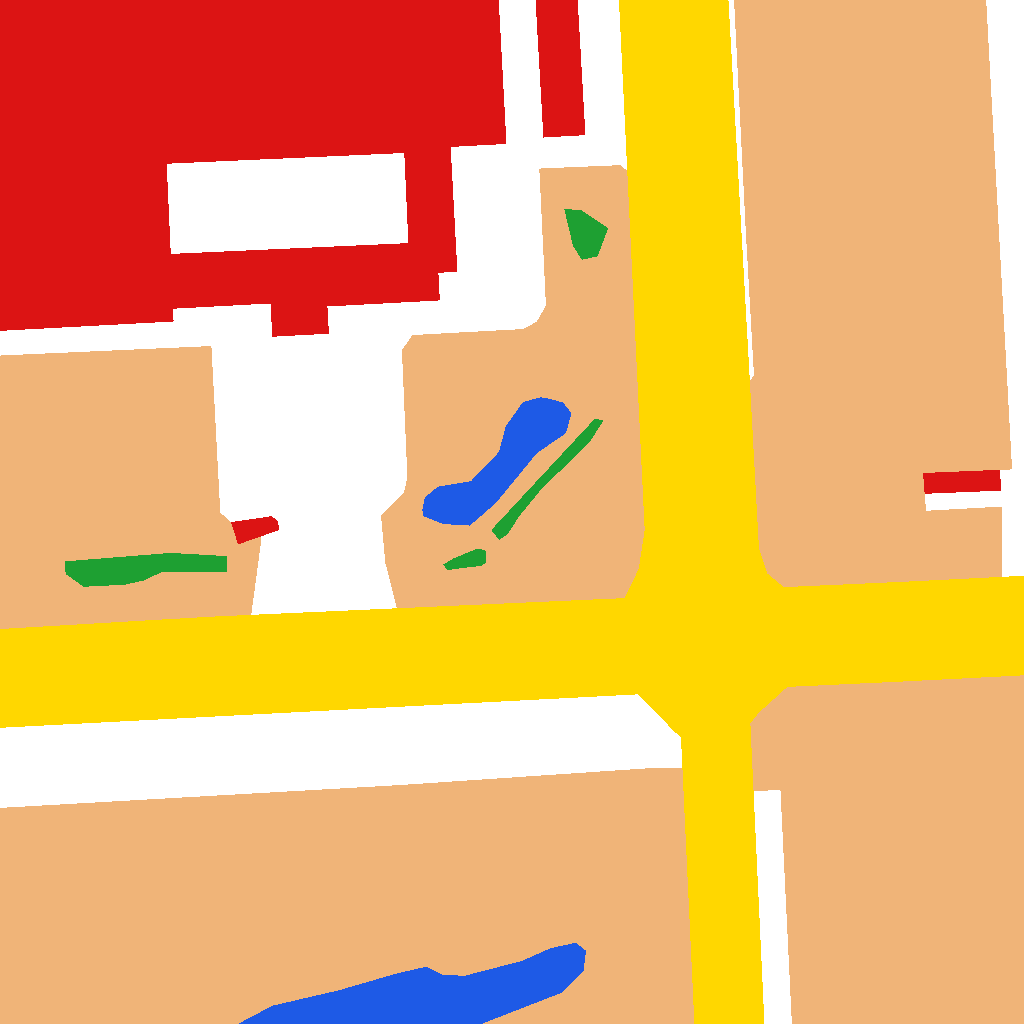} &
\includegraphics[width=0.194\textwidth]{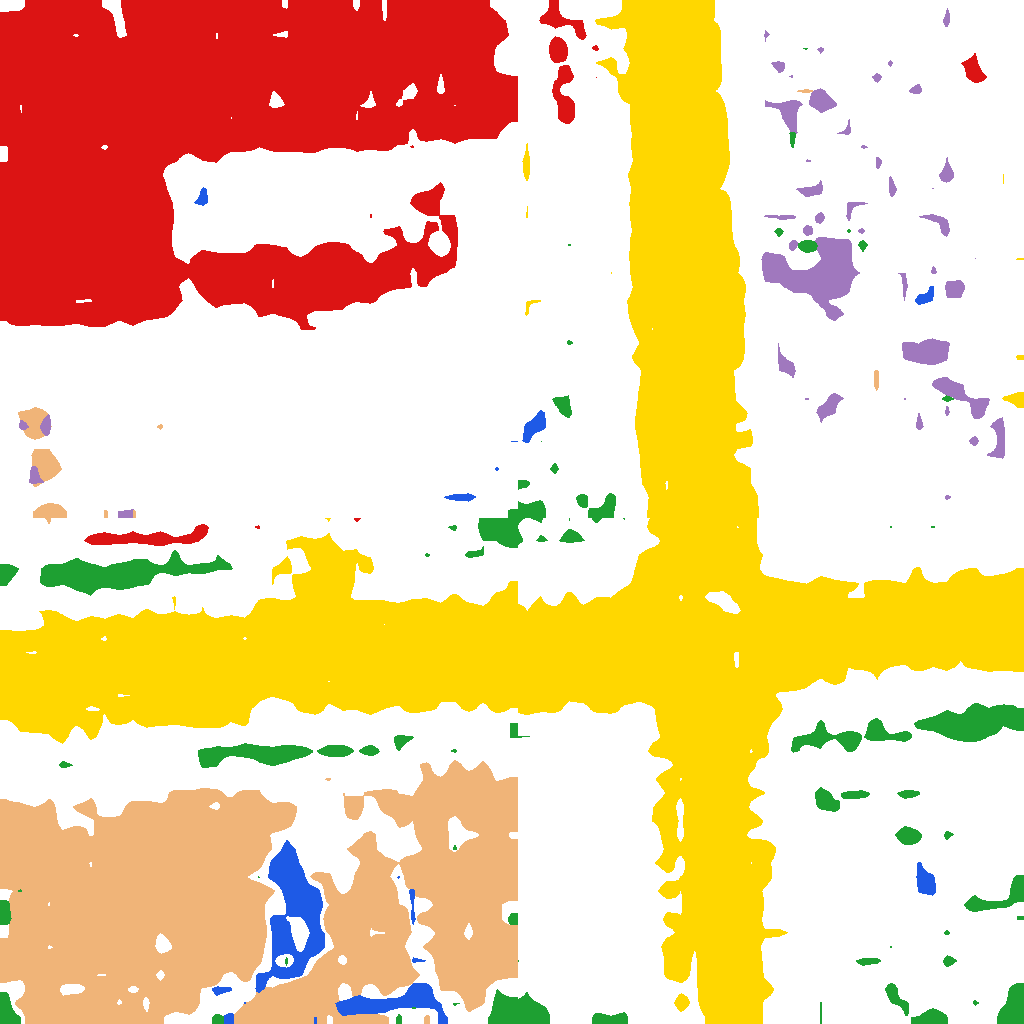} &
\includegraphics[width=0.194\textwidth]{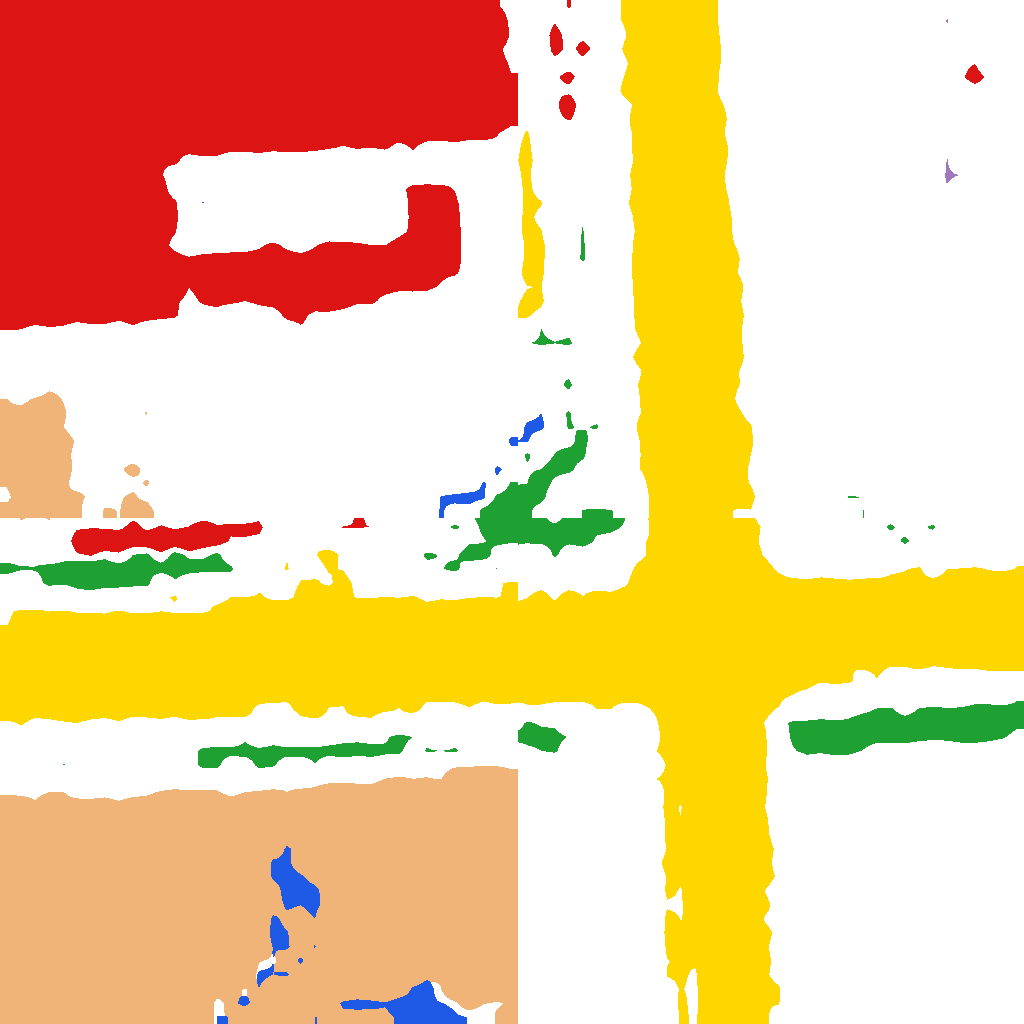} &
\includegraphics[width=0.194\textwidth]{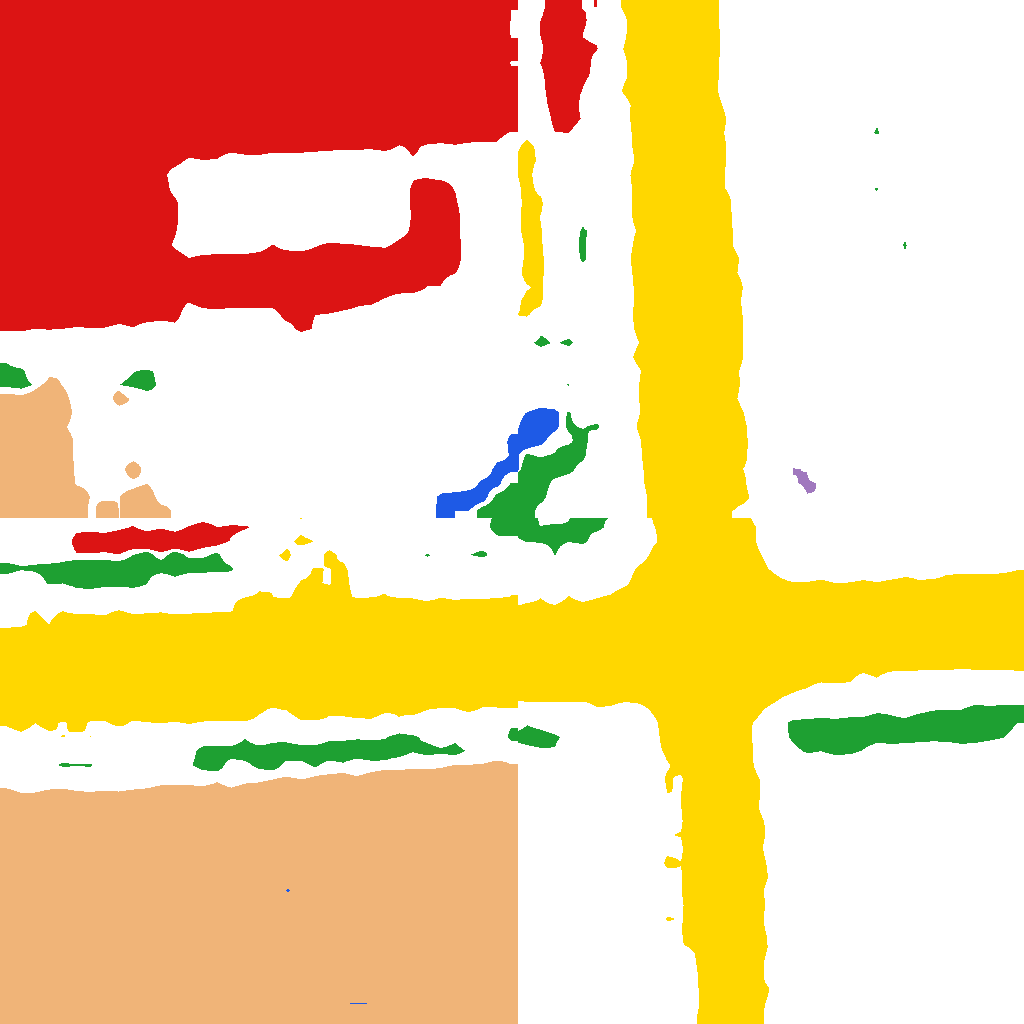} \\
\multicolumn{5}{@{}l@{}}{(a) LoveDA Val, 4067.png (Urban), lower quartile of the gain; per-image mIoU 33.7, 36.5, 37.3} \\[4pt]
\includegraphics[width=0.194\textwidth]{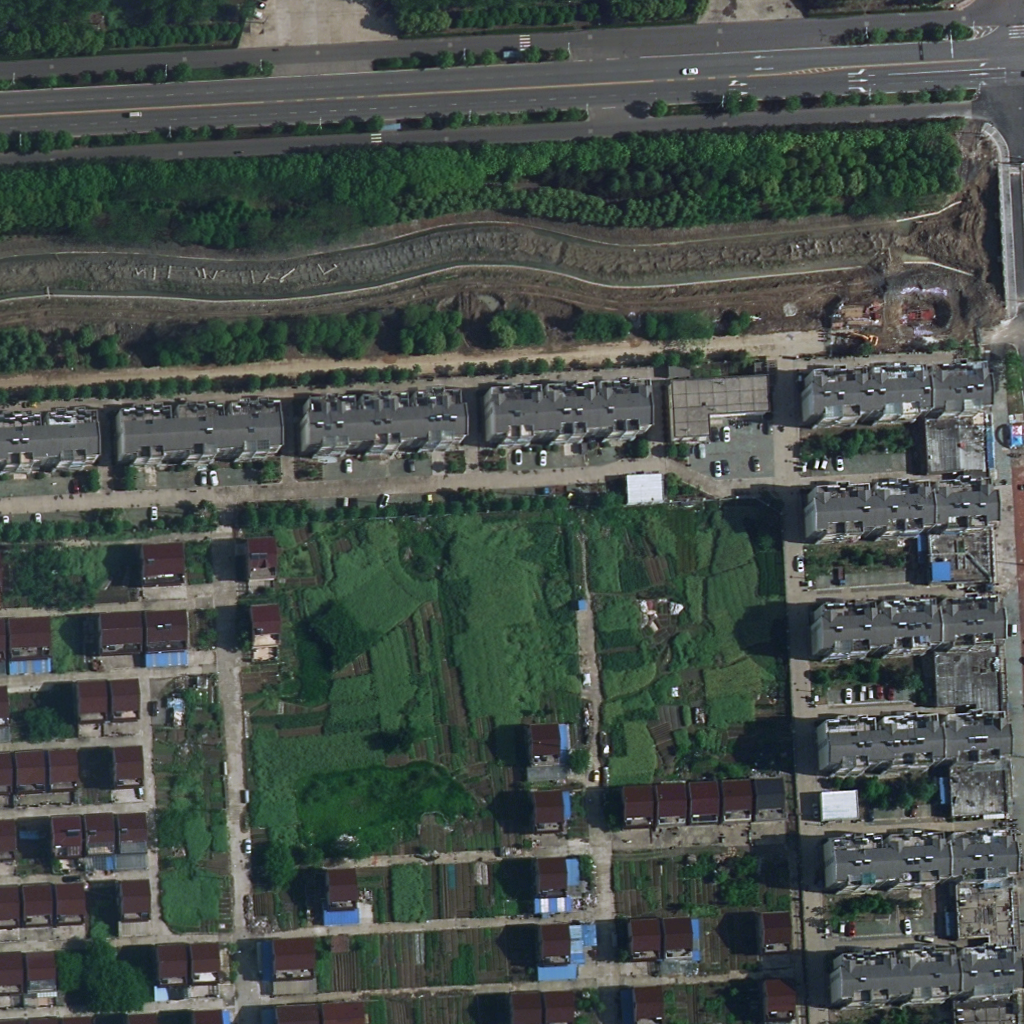} &
\includegraphics[width=0.194\textwidth]{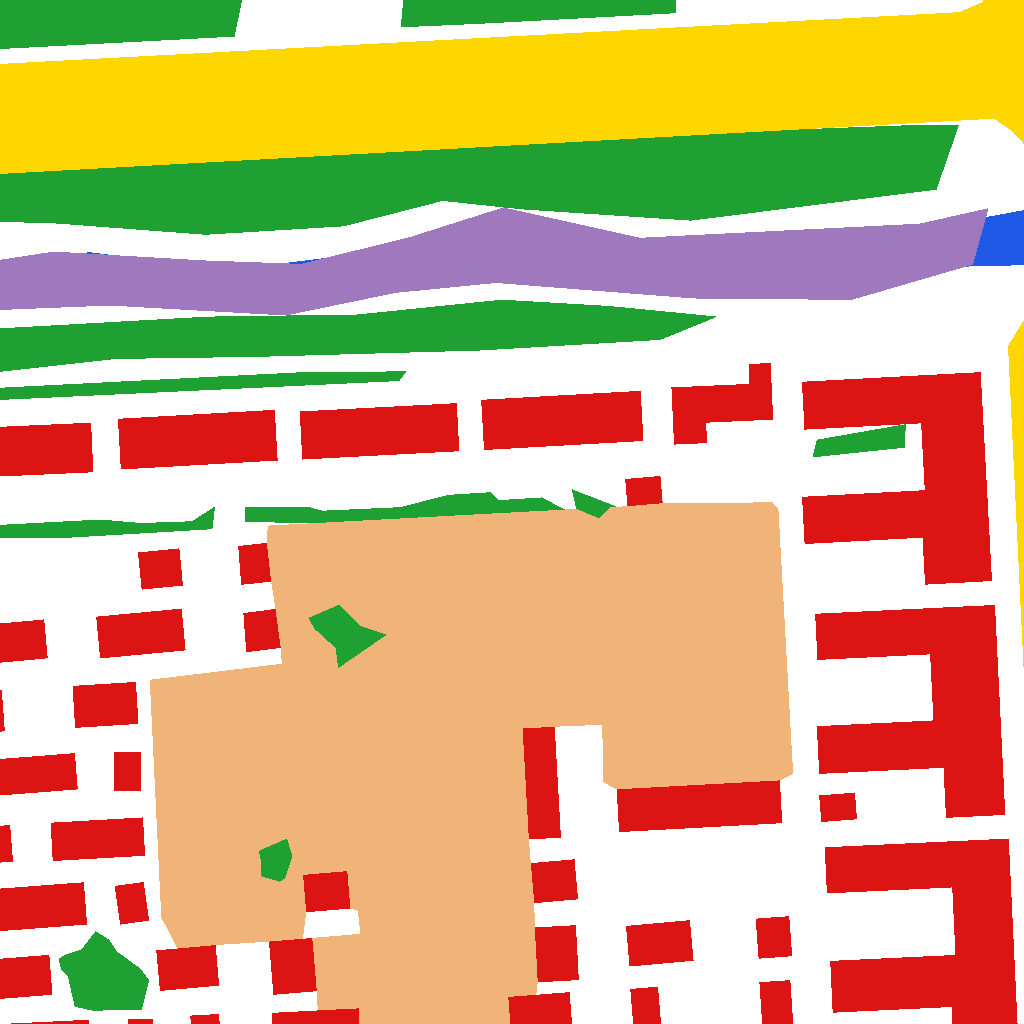} &
\includegraphics[width=0.194\textwidth]{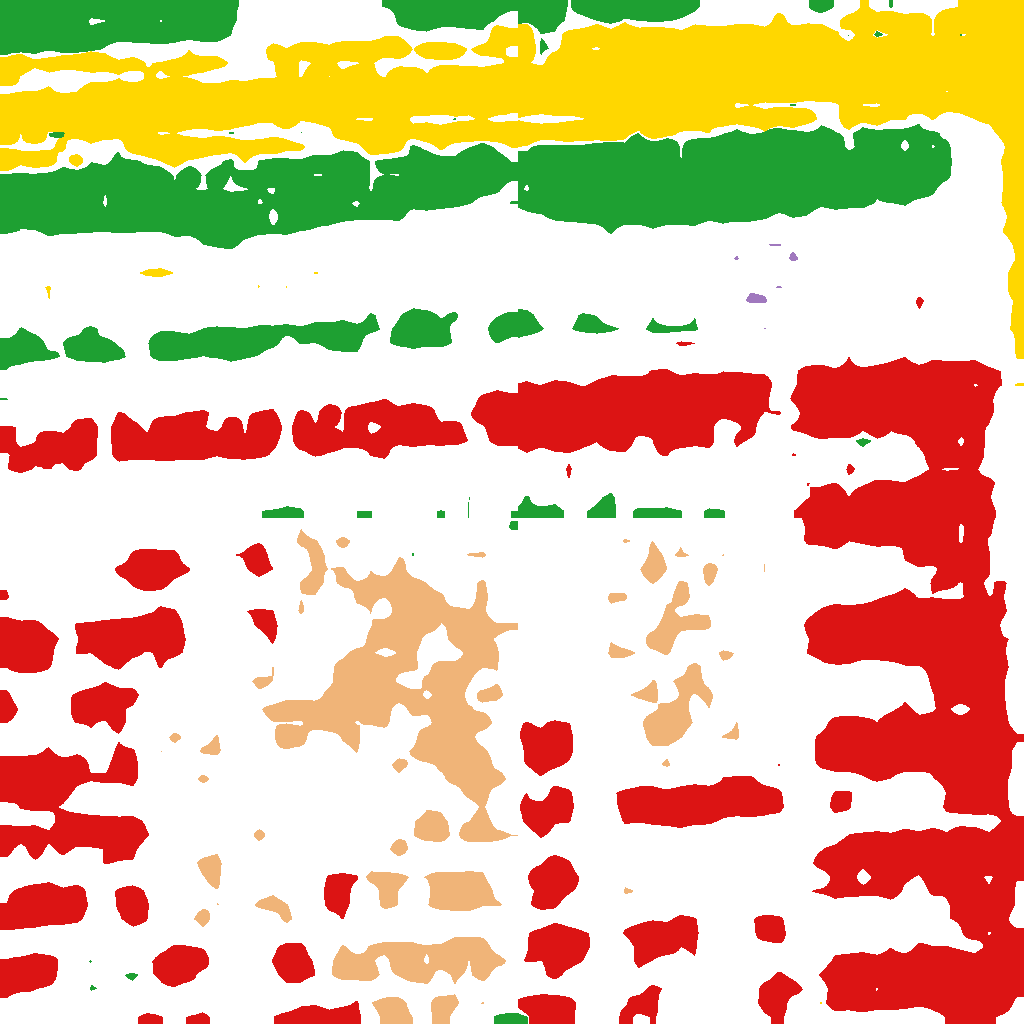} &
\includegraphics[width=0.194\textwidth]{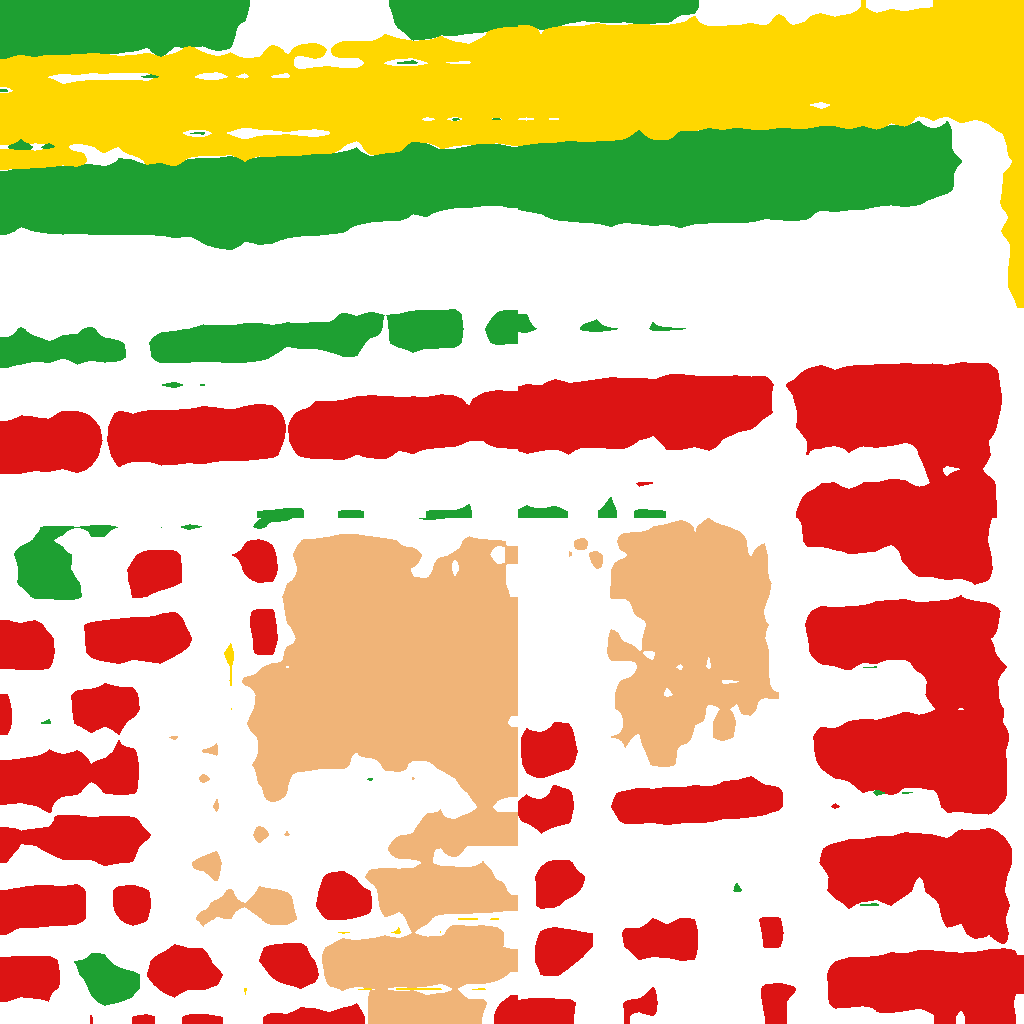} &
\includegraphics[width=0.194\textwidth]{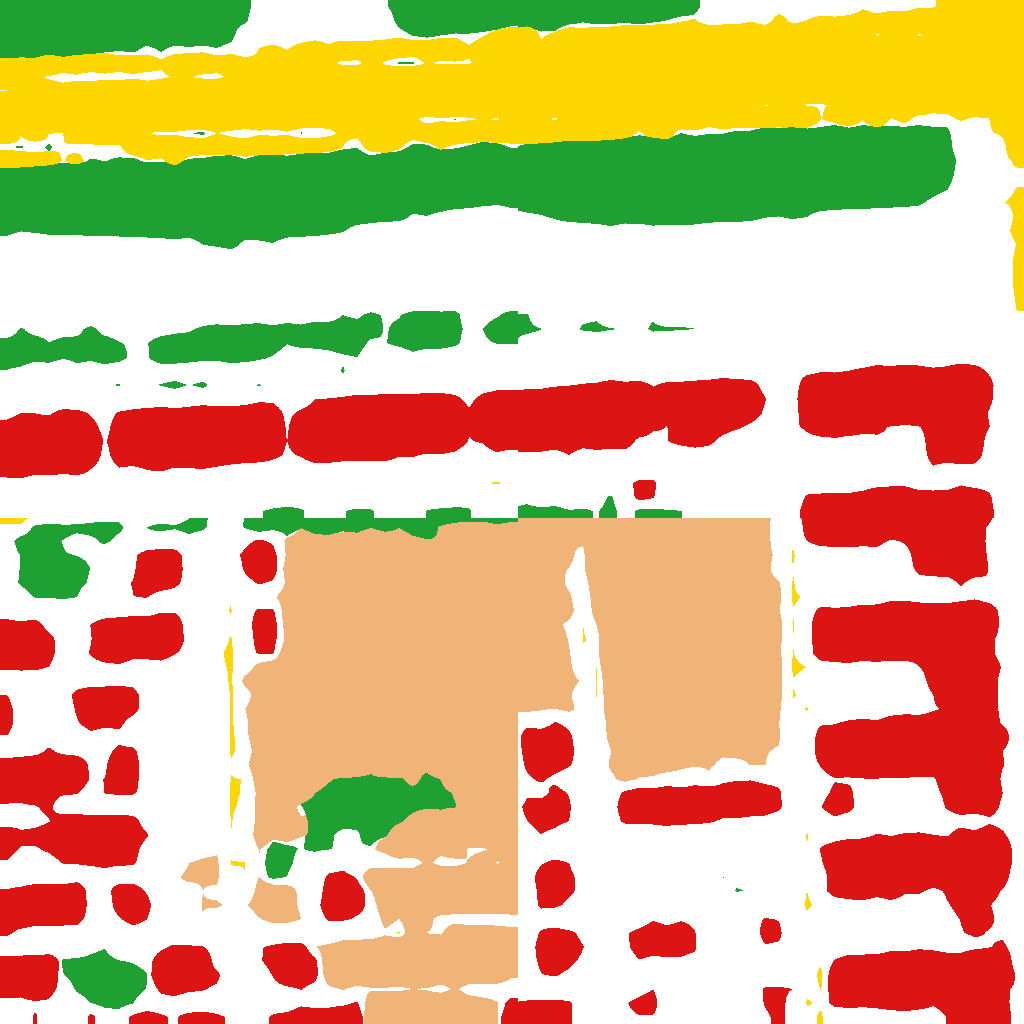} \\
\multicolumn{5}{@{}l@{}}{(b) LoveDA Val, 3624.png (Urban), median of the gain; per-image mIoU 39.5, 46.3, 49.8} \\[4pt]
\includegraphics[width=0.194\textwidth]{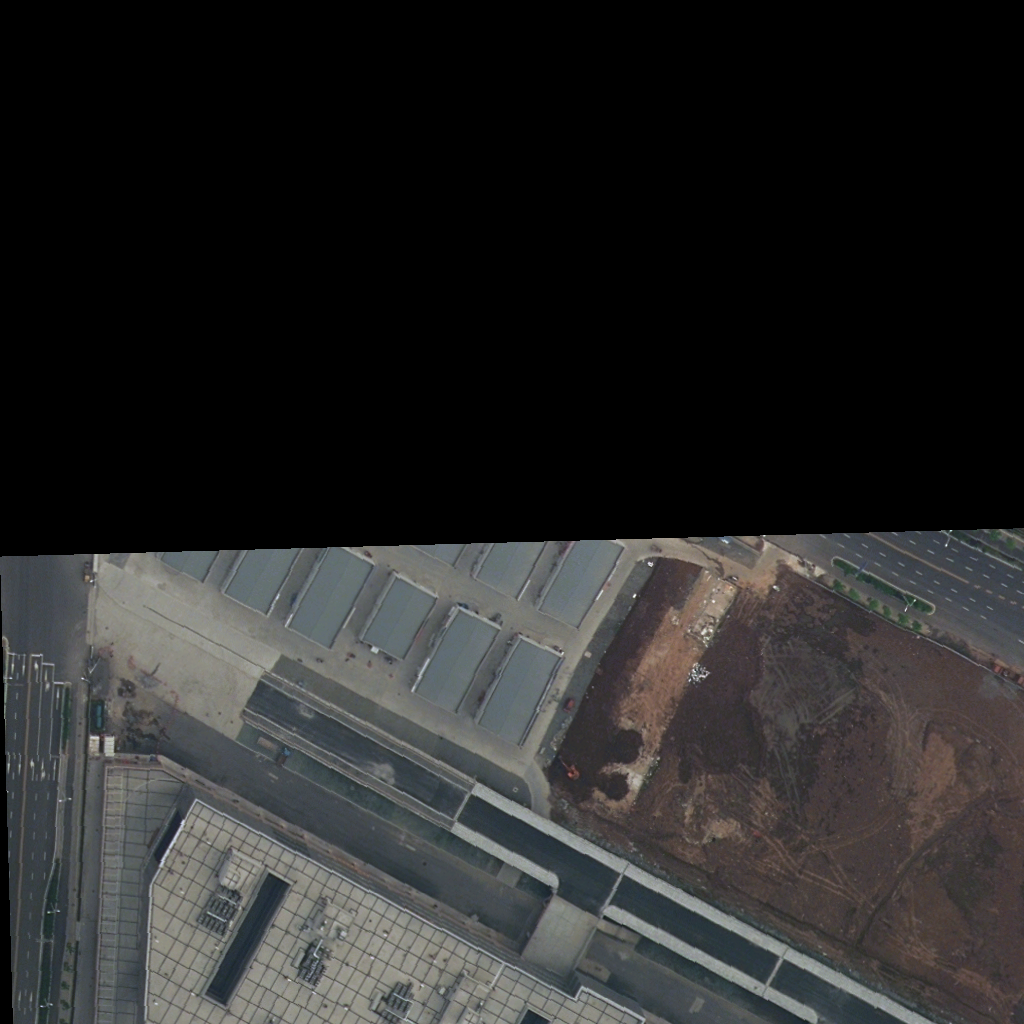} &
\includegraphics[width=0.194\textwidth]{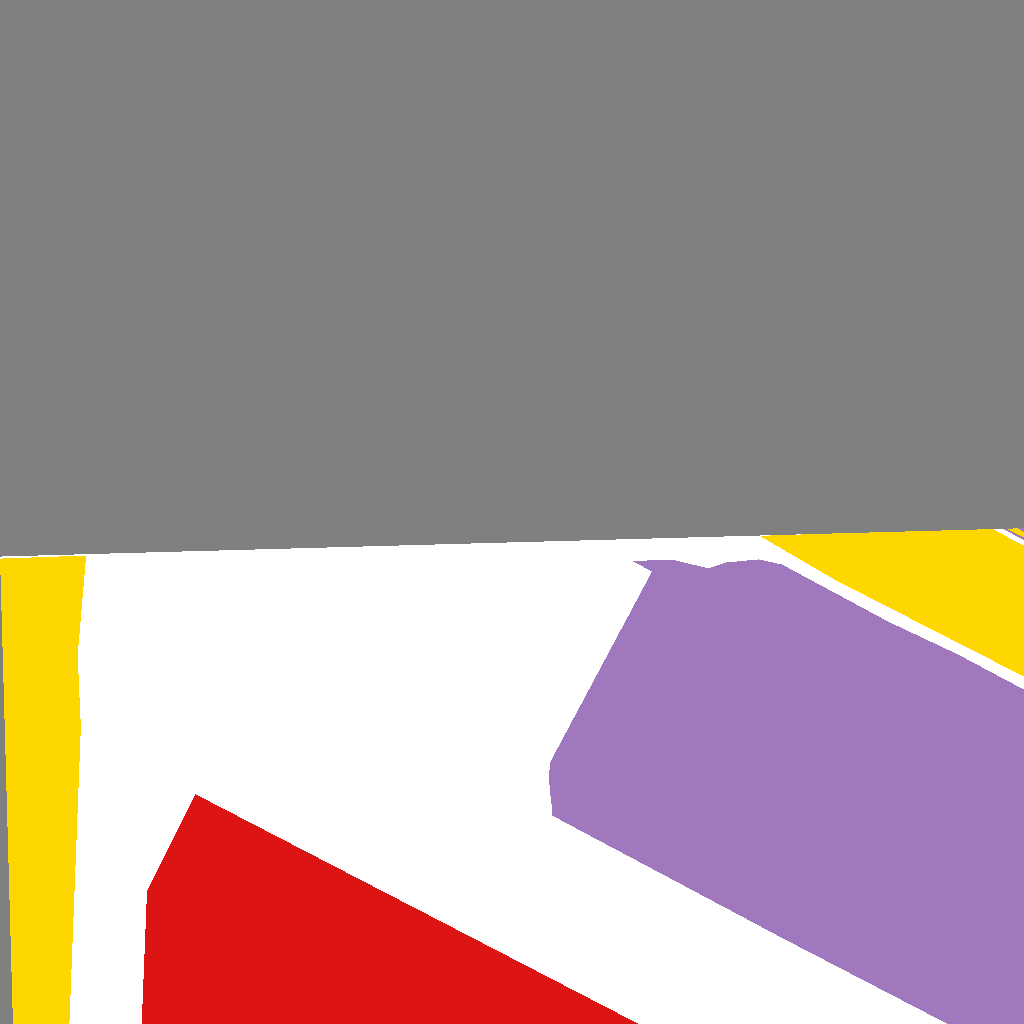} &
\includegraphics[width=0.194\textwidth]{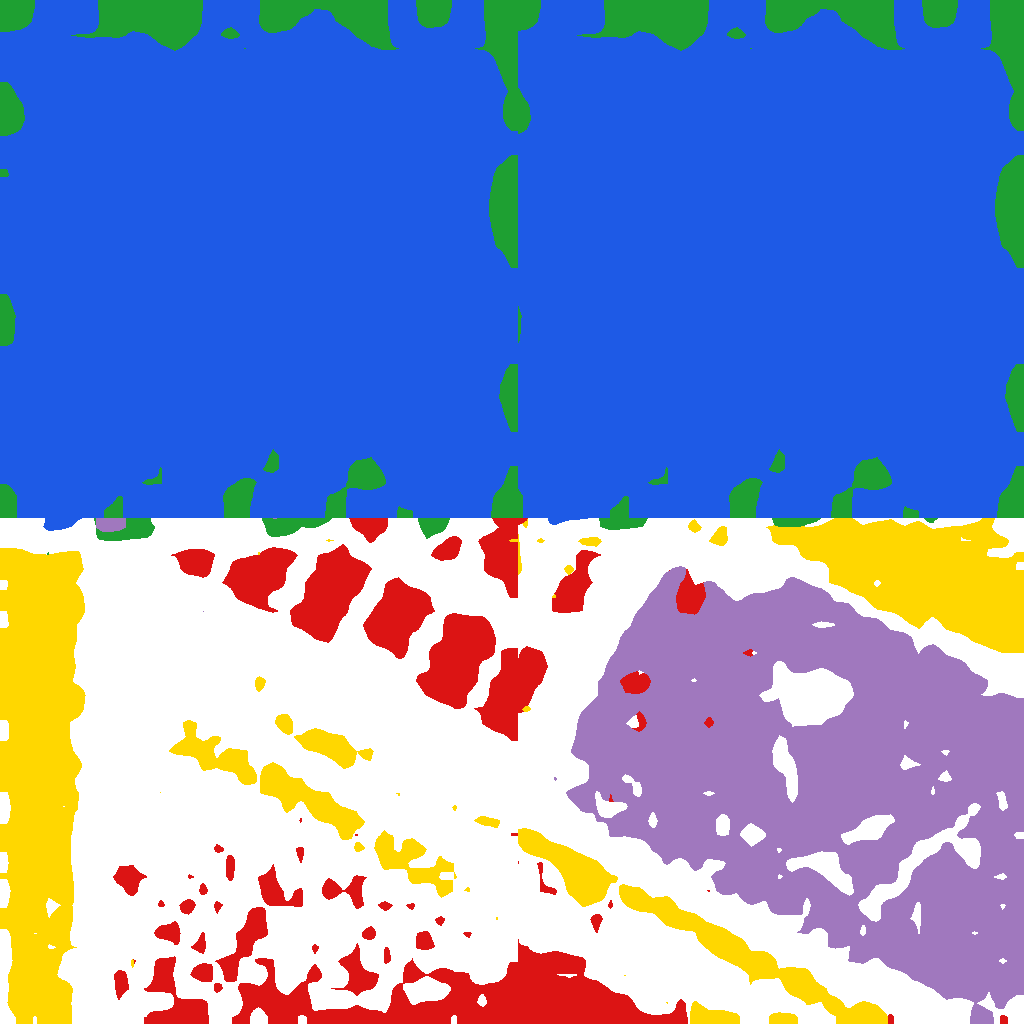} &
\includegraphics[width=0.194\textwidth]{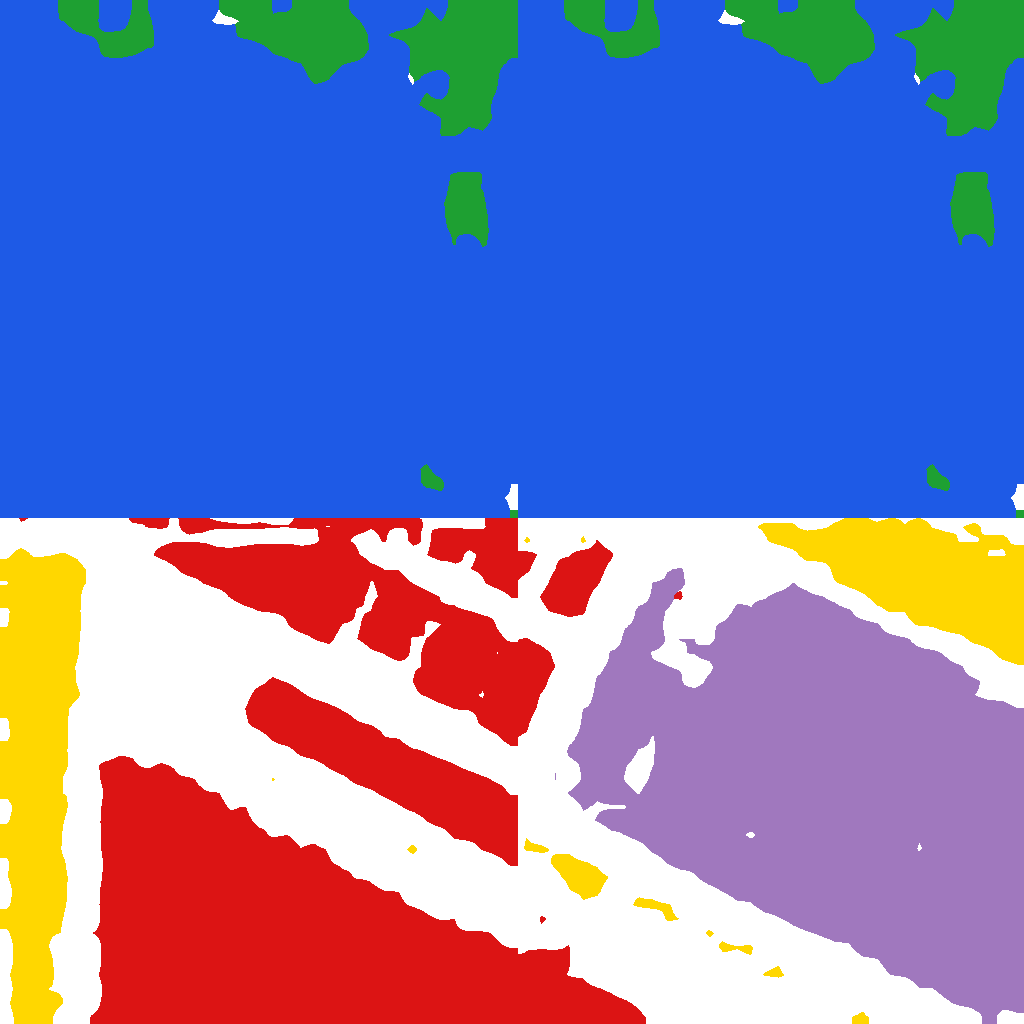} &
\includegraphics[width=0.194\textwidth]{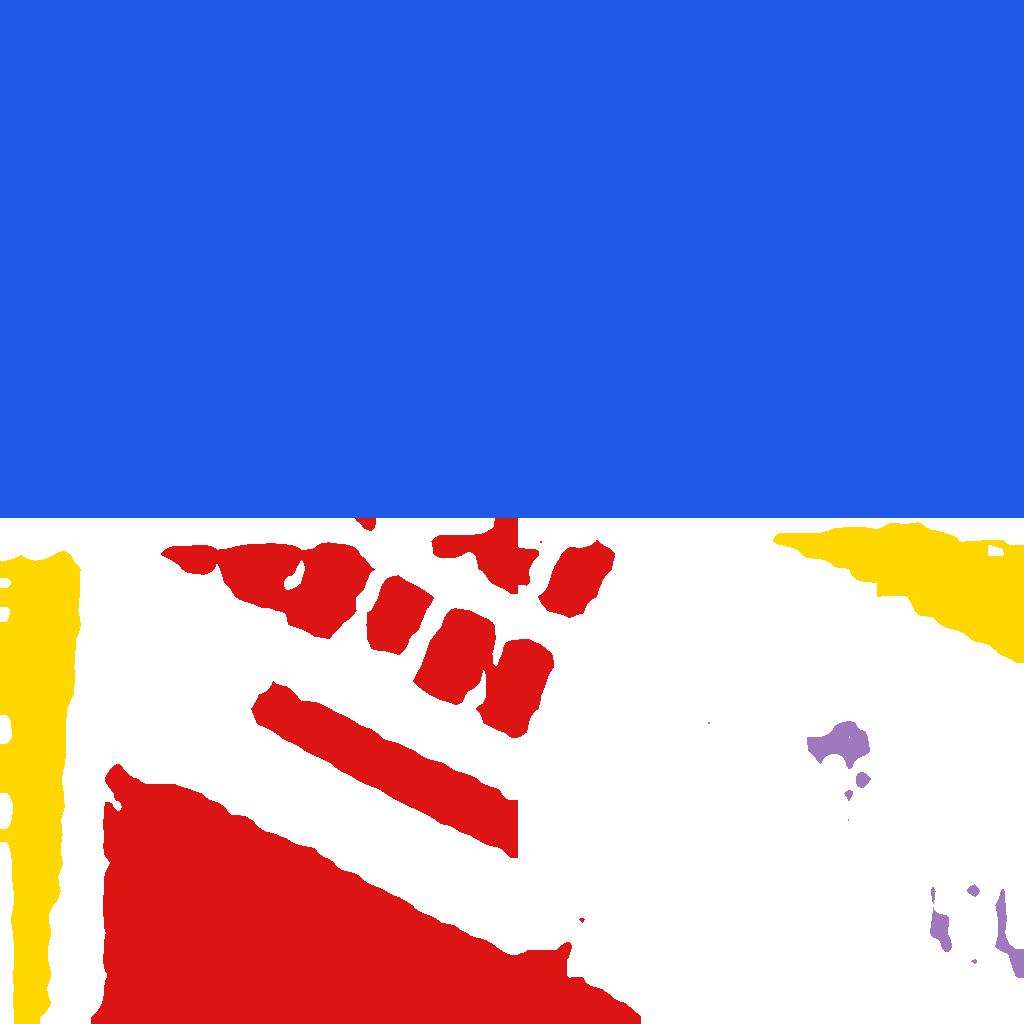} \\
\multicolumn{5}{@{}l@{}}{(c) LoveDA Val, 3868.png (Urban), upper quartile of the gain; per-image mIoU 56.8, 67.9, 43.6} \\[4pt]
\includegraphics[width=0.194\textwidth]{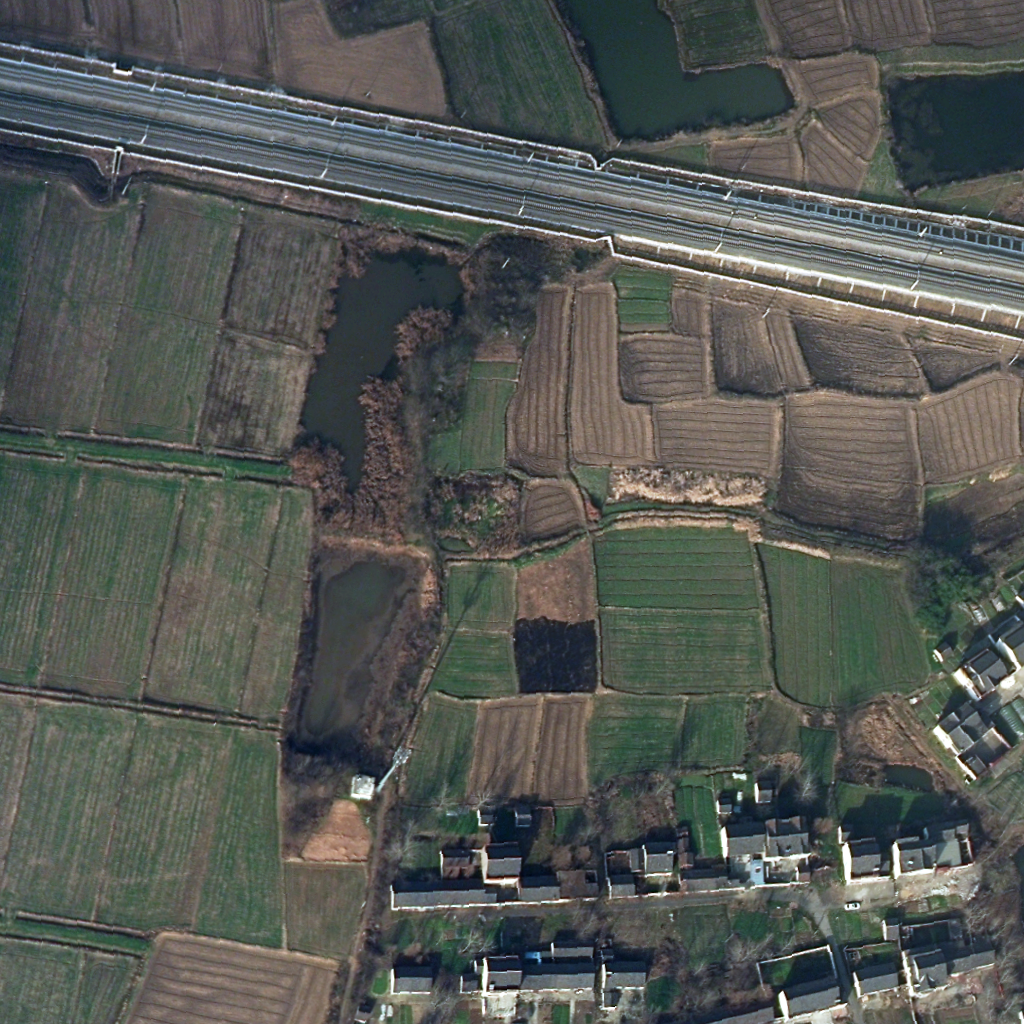} &
\includegraphics[width=0.194\textwidth]{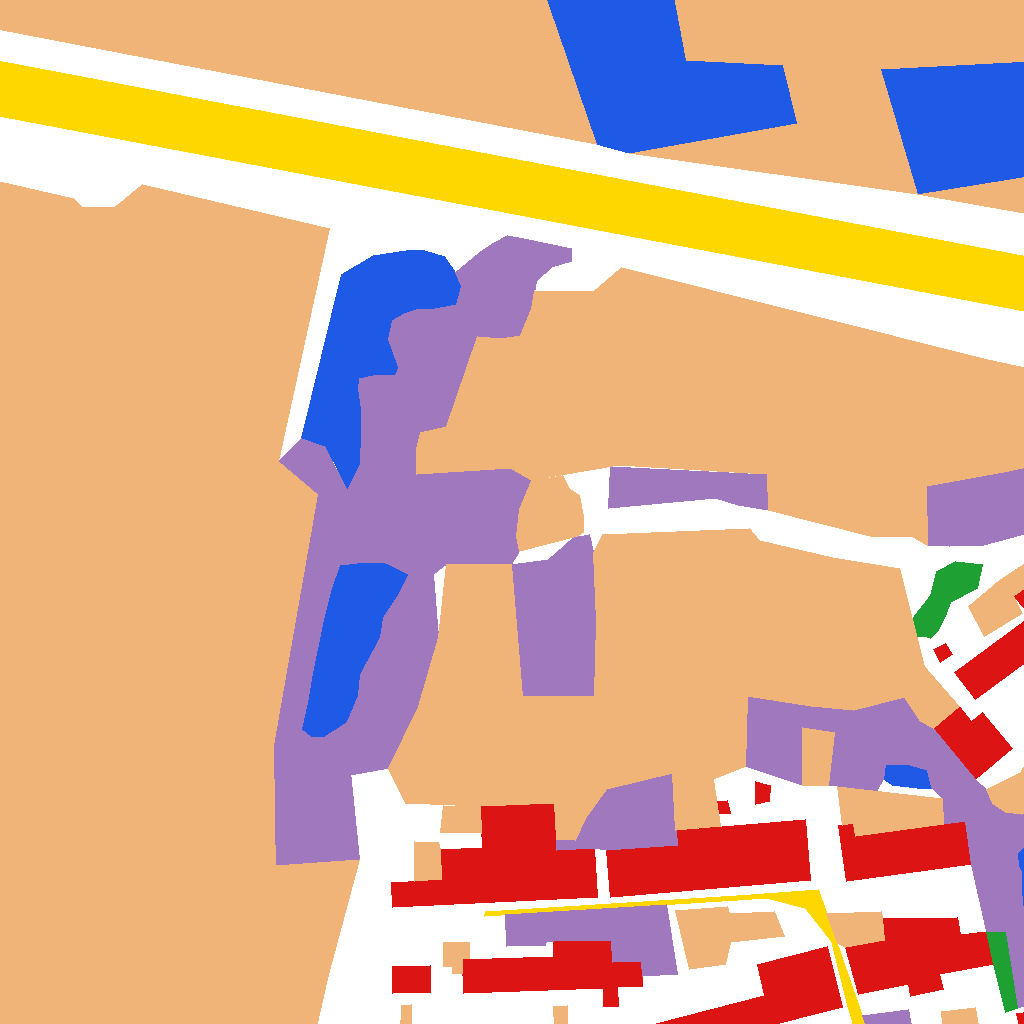} &
\includegraphics[width=0.194\textwidth]{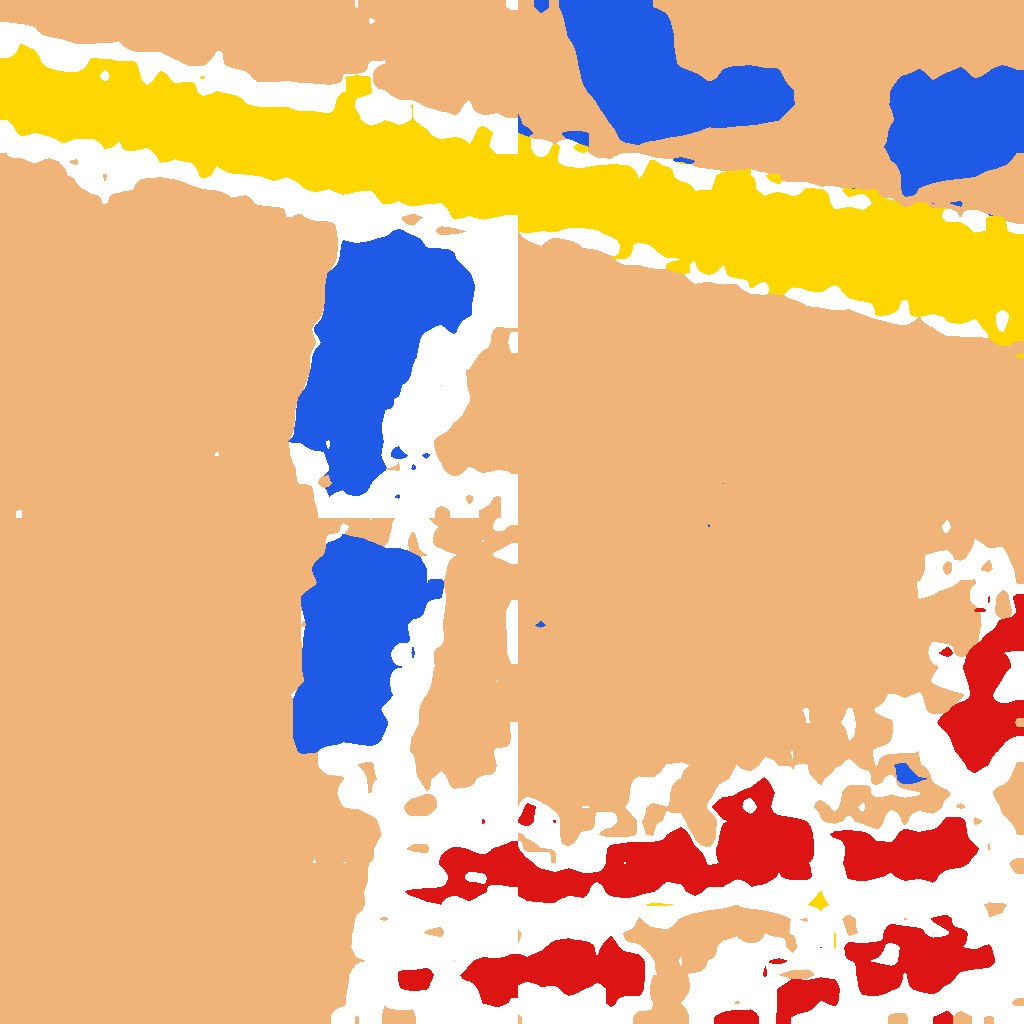} &
\includegraphics[width=0.194\textwidth]{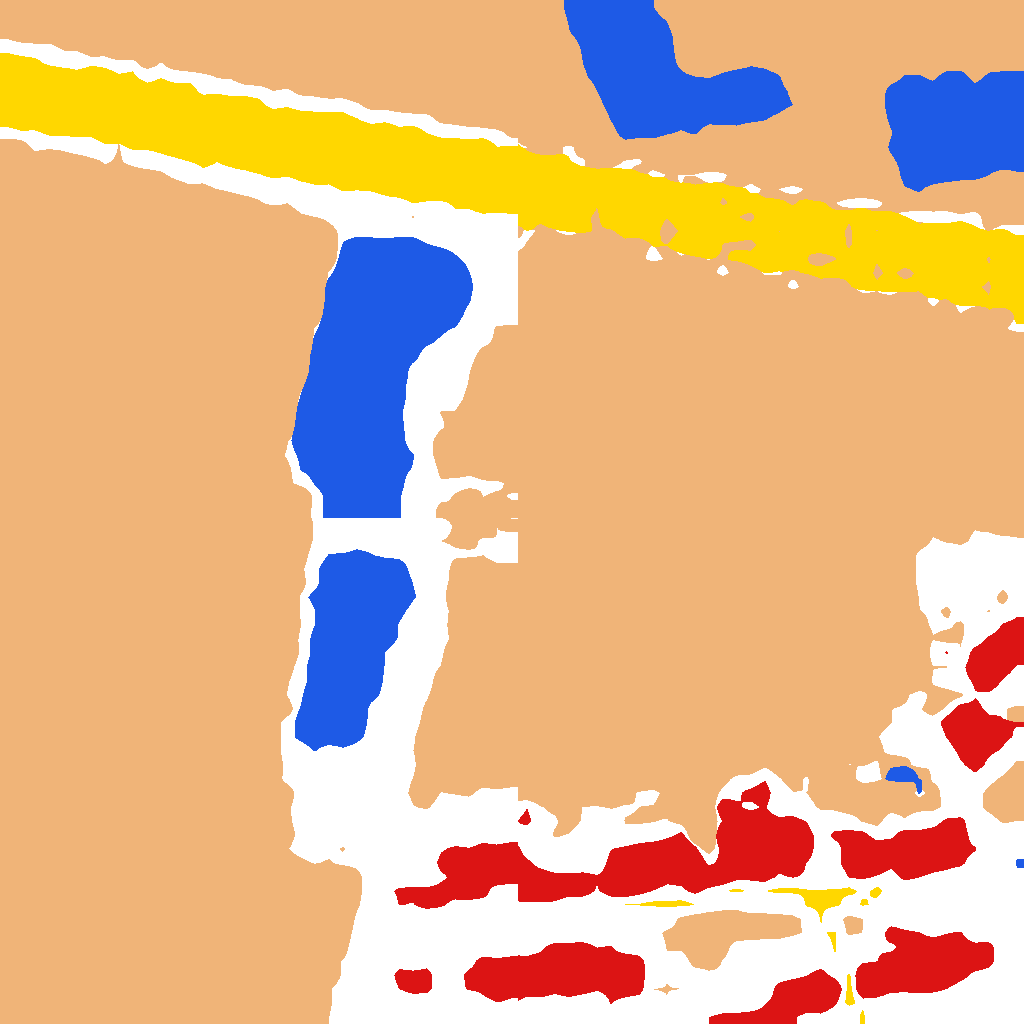} &
\includegraphics[width=0.194\textwidth]{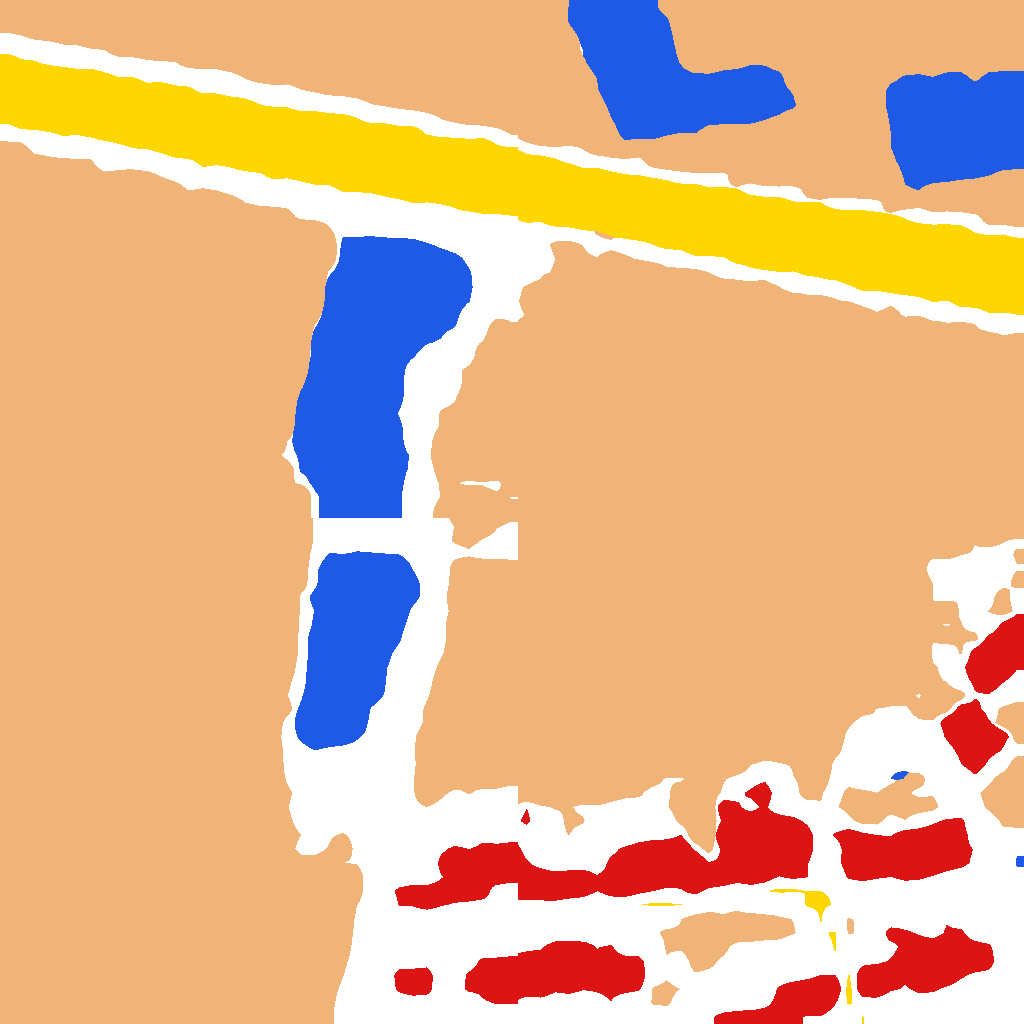} \\
\multicolumn{5}{@{}l@{}}{(d) LoveDA Val, 3020.png (Rural), lower quartile of the gain; per-image mIoU 43.5, 44.8, 46.4} \\[4pt]
\includegraphics[width=0.194\textwidth]{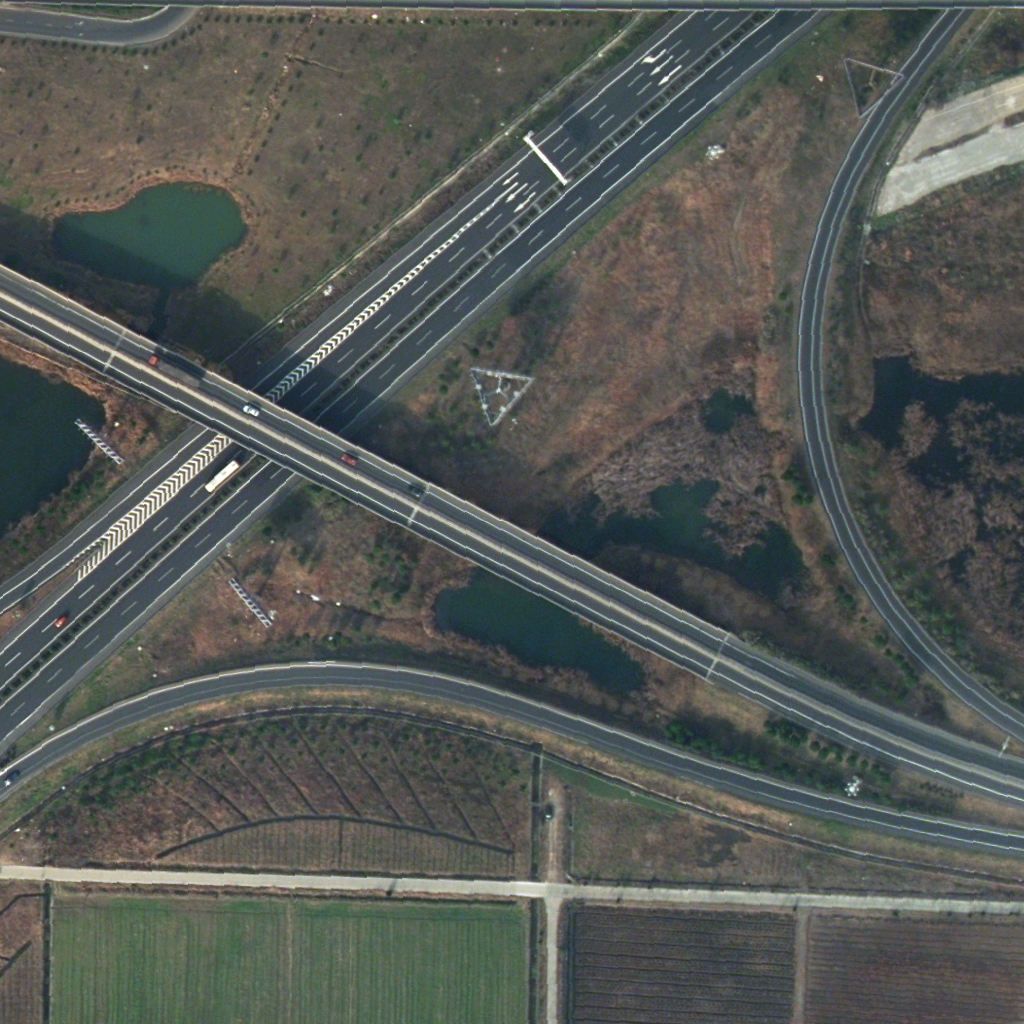} &
\includegraphics[width=0.194\textwidth]{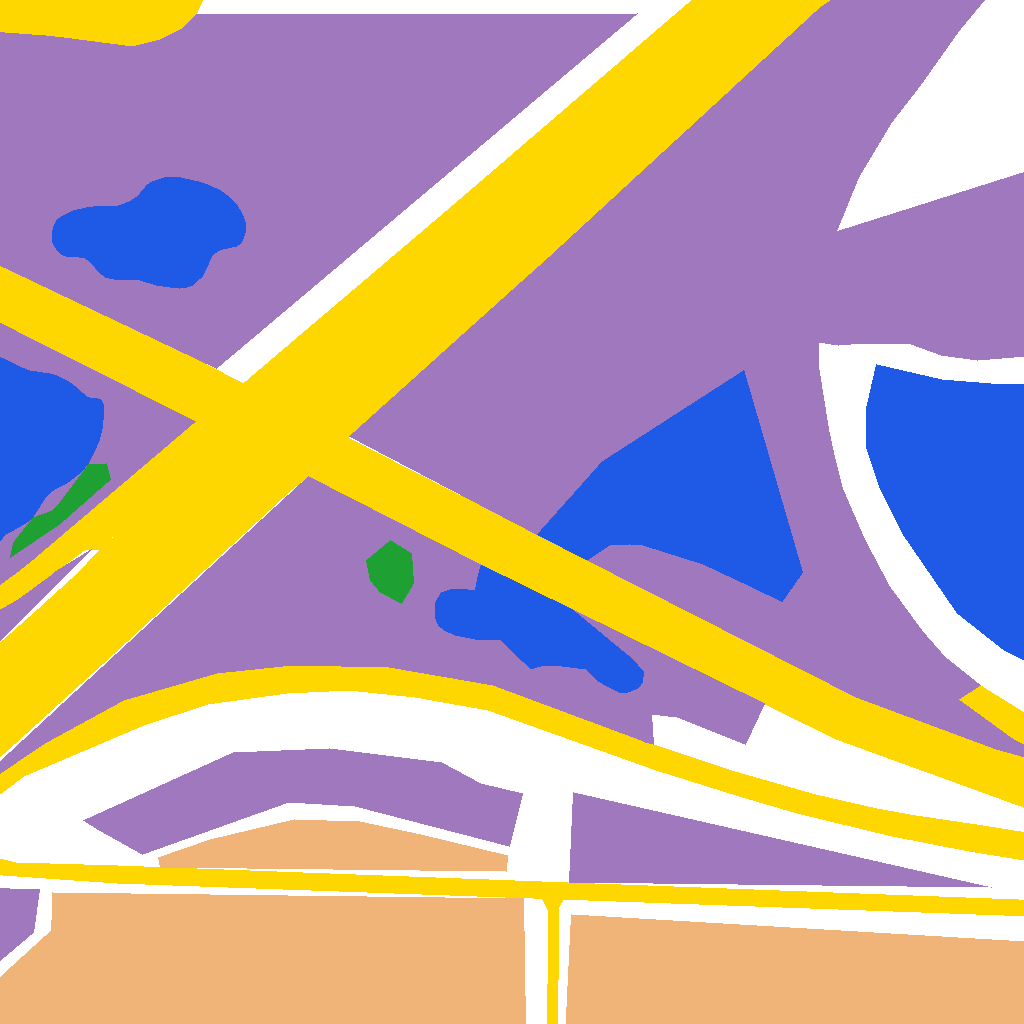} &
\includegraphics[width=0.194\textwidth]{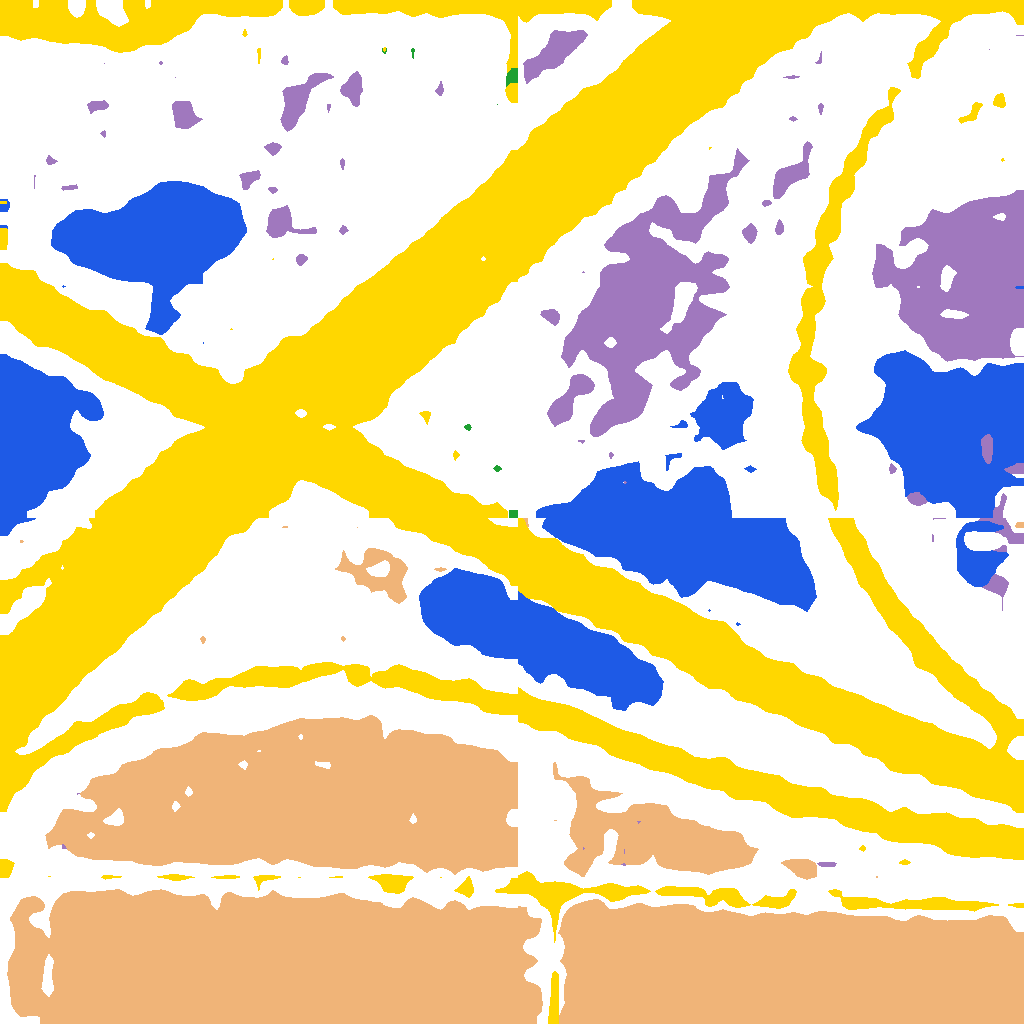} &
\includegraphics[width=0.194\textwidth]{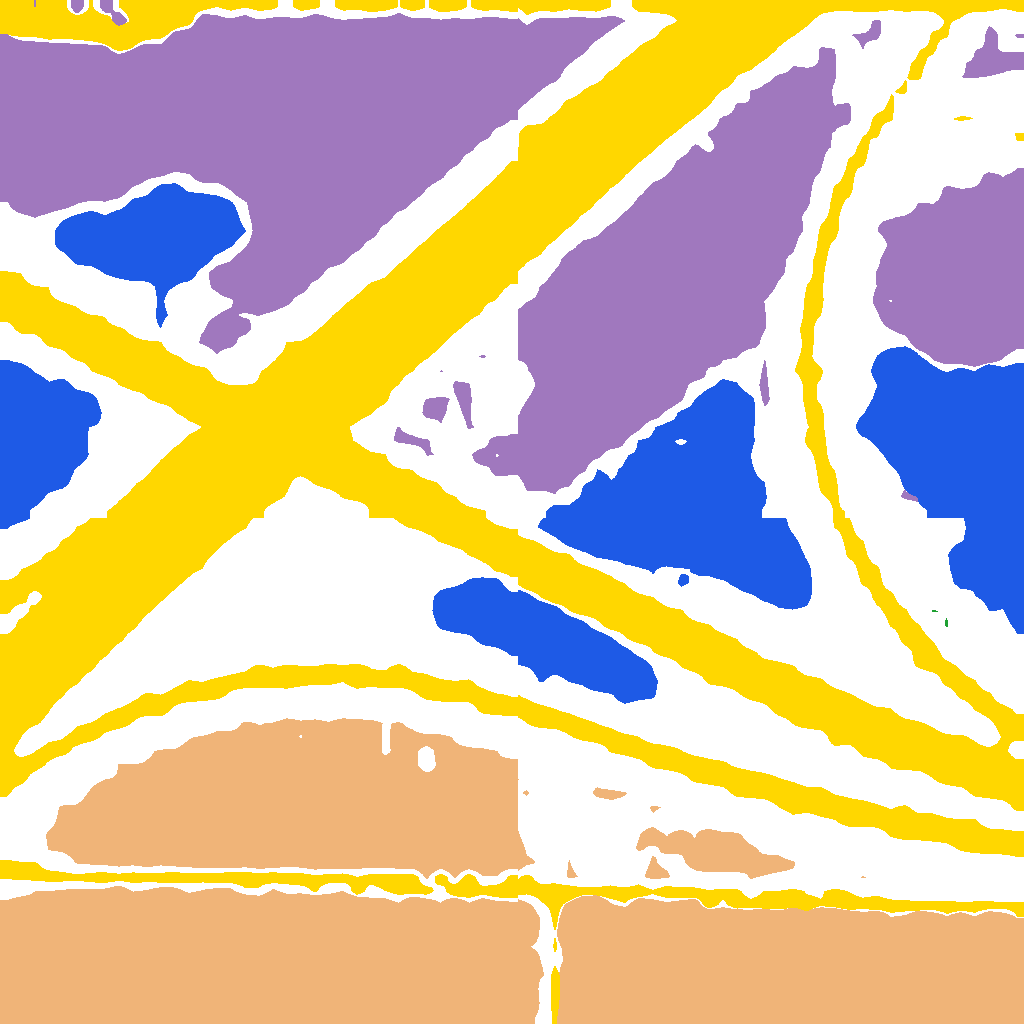} &
\includegraphics[width=0.194\textwidth]{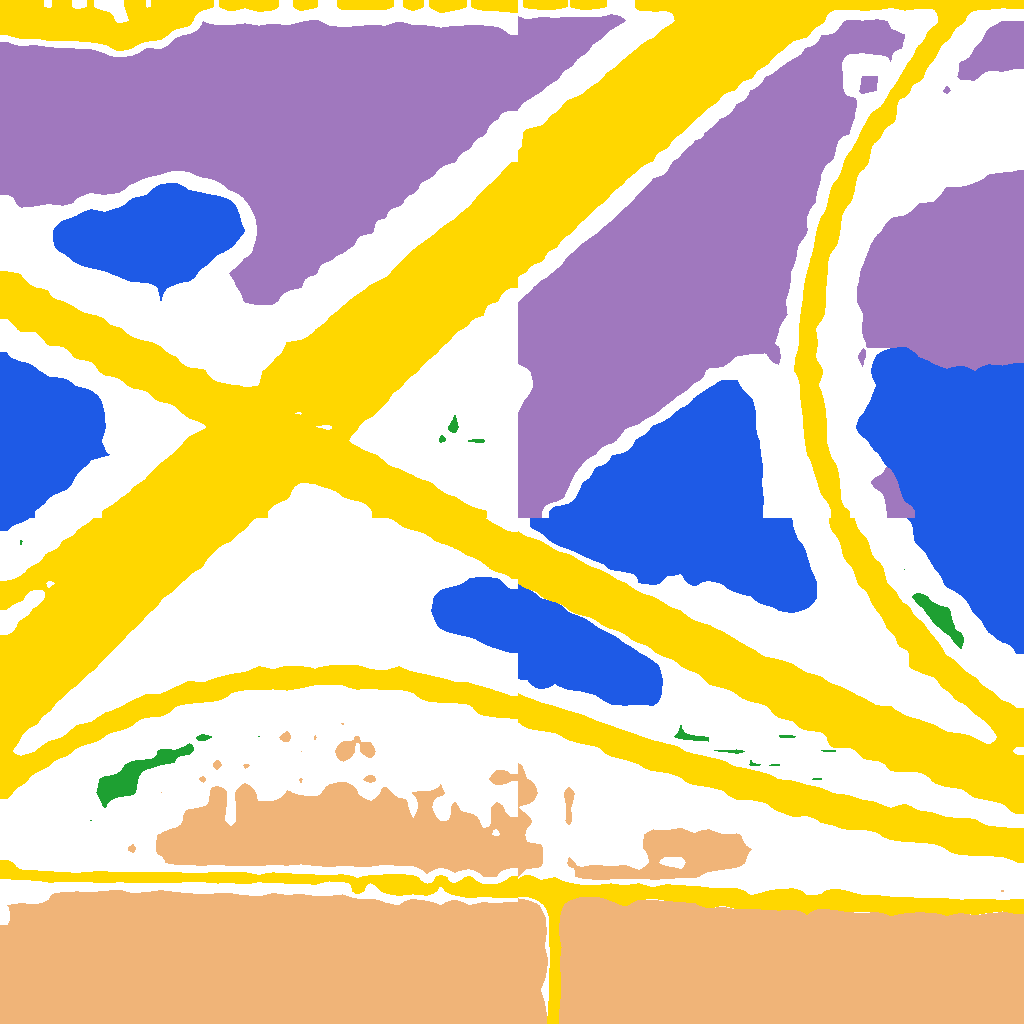} \\
\multicolumn{5}{@{}l@{}}{(e) LoveDA Val, 2701.png (Rural), upper quartile of the gain; per-image mIoU 39.0, 49.2, 52.0} \\[4pt]
\end{tabular}

\caption{LoveDA Val predictions of the frozen probe, LoRA $r=32$ and full
fine-tuning (ViT-B/14, seed 0, final epoch), with their trainable parameters in parentheses. Among the images in which at least
three classes each cover 5\% of the labeled pixels, the images at the lower
quartile, median and upper quartile of the per-image mIoU gain of LoRA over the
probe in each domain; the Rural median is the example in
Fig.~\mainref{fig:qualitative}{4}. Grey in the ground truth marks no-data pixels, which are not
scored. Per-image mIoU in the order of the columns.}
\label{fig:S1}
\end{figure}

\begin{figure}[p]
\centering
\definecolor{siBackground}{RGB}{0,0,0}
\definecolor{siShip}{RGB}{31,119,180}
\definecolor{siStorageTank}{RGB}{255,127,14}
\definecolor{siBaseballDiamond}{RGB}{44,160,44}
\definecolor{siTennisCourt}{RGB}{214,39,40}
\definecolor{siBasketballCourt}{RGB}{148,103,189}
\definecolor{siGroundTrackField}{RGB}{140,86,75}
\definecolor{siBridge}{RGB}{227,119,194}
\definecolor{siLargeVehicle}{RGB}{188,189,34}
\definecolor{siSmallVehicle}{RGB}{255,255,0}
\definecolor{siHelicopter}{RGB}{23,190,207}
\definecolor{siSwimmingPool}{RGB}{174,199,232}
\definecolor{siRoundabout}{RGB}{255,152,150}
\definecolor{siSoccerField}{RGB}{152,223,138}
\definecolor{siPlane}{RGB}{197,176,213}
\definecolor{siHarbor}{RGB}{255,187,120}
\providecommand*{\slegend}[2]{%
  \mbox{\fcolorbox{black!60}{#1}{\rule{0pt}{0.5em}\rule{0.5em}{0pt}}\,#2}\quad}
\footnotesize
\setlength{\tabcolsep}{1pt}
{\centering \slegend{siBackground}{background}\slegend{siShip}{ship}\slegend{siStorageTank}{storage tank}\slegend{siBaseballDiamond}{baseball diamond}\slegend{siTennisCourt}{tennis court}\slegend{siBasketballCourt}{basketball court}\slegend{siGroundTrackField}{ground track field}\slegend{siBridge}{bridge}\slegend{siLargeVehicle}{large vehicle}\slegend{siSmallVehicle}{small vehicle}\slegend{siHelicopter}{helicopter}\slegend{siSwimmingPool}{swimming pool}\slegend{siRoundabout}{roundabout}\slegend{siSoccerField}{soccer field}\slegend{siPlane}{plane}\slegend{siHarbor}{harbor}\par}
\vspace{4pt}
\begin{tabular}{@{}ccccc@{}}
Image & Ground truth & Frozen probe (12.3K) & LoRA $r=32$ (1.19M) & Full FT (86.6M) \\[2pt]
\includegraphics[width=0.194\textwidth]{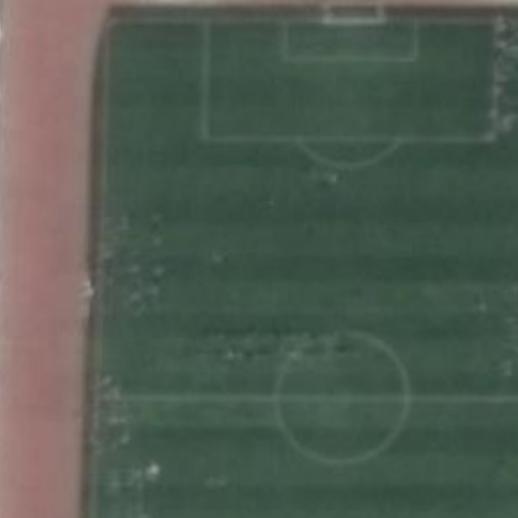} &
\includegraphics[width=0.194\textwidth]{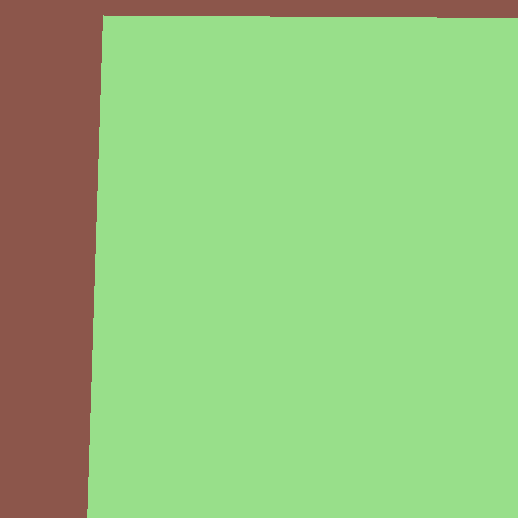} &
\includegraphics[width=0.194\textwidth]{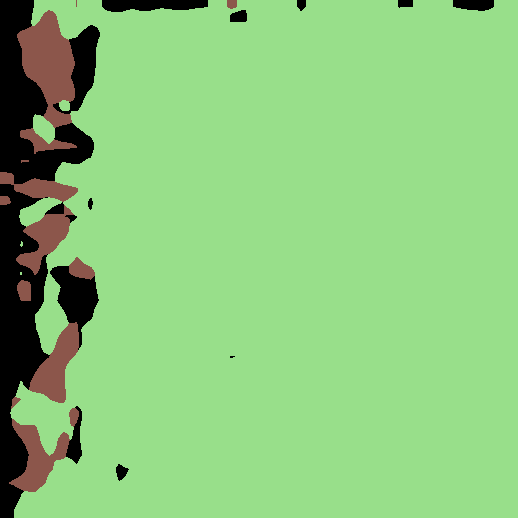} &
\includegraphics[width=0.194\textwidth]{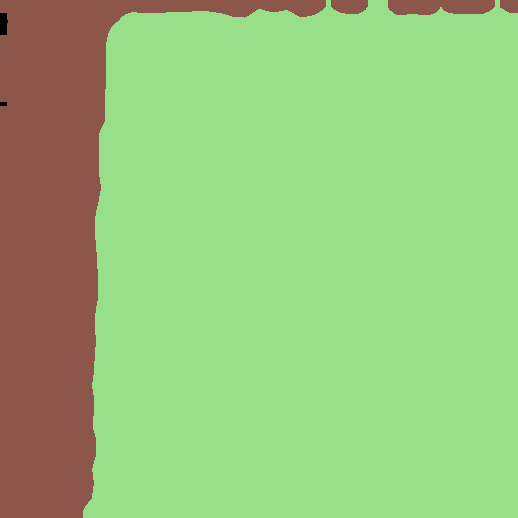} &
\includegraphics[width=0.194\textwidth]{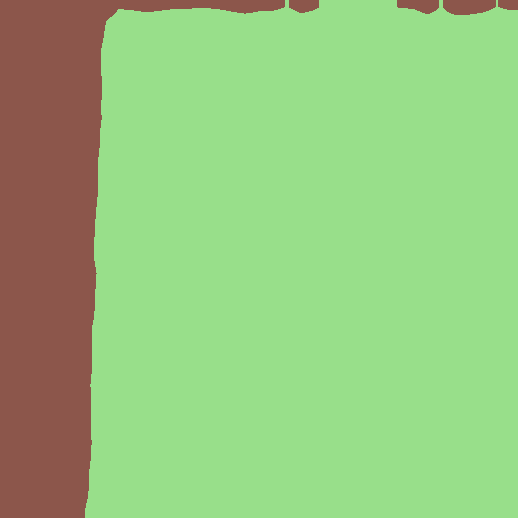} \\
\multicolumn{5}{@{}l@{}}{(a) iSAID validation, P1456.png, tile at $(997, 2480)$: field-scale classes; pixel accuracy 89.6, 99.4, 99.8} \\[4pt]
\includegraphics[width=0.194\textwidth]{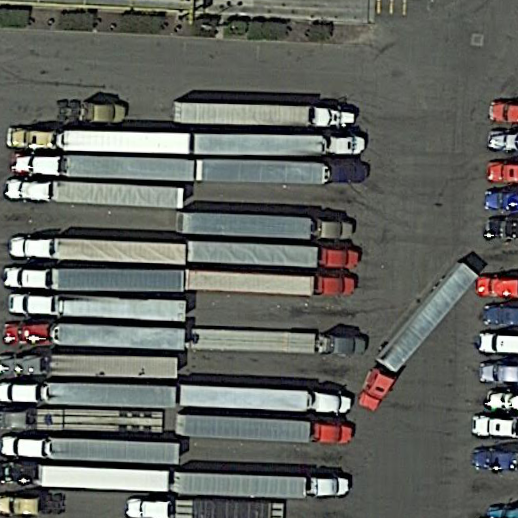} &
\includegraphics[width=0.194\textwidth]{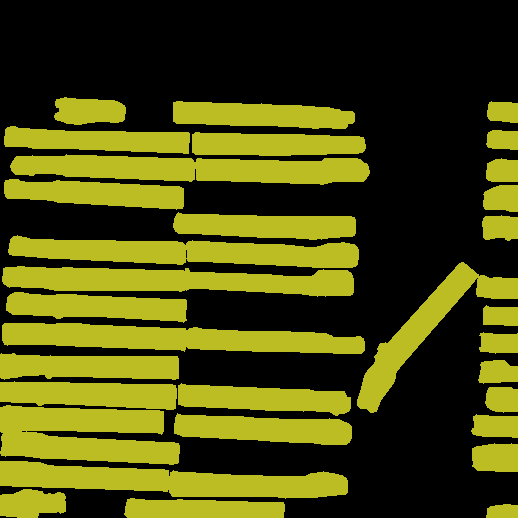} &
\includegraphics[width=0.194\textwidth]{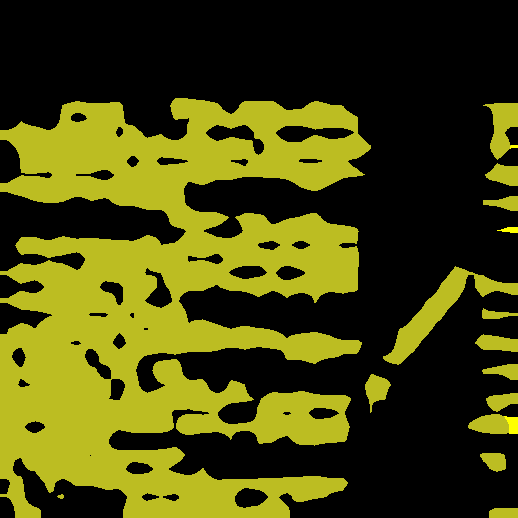} &
\includegraphics[width=0.194\textwidth]{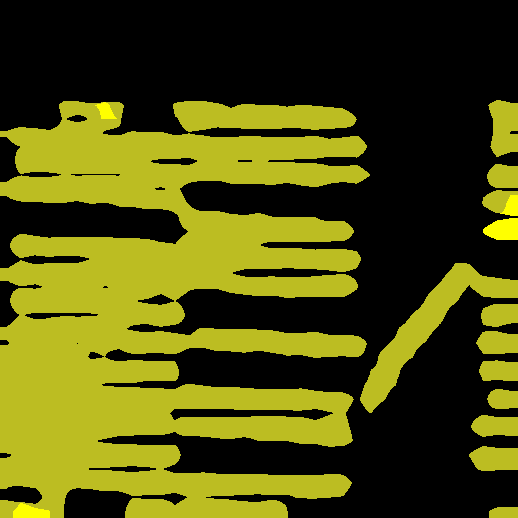} &
\includegraphics[width=0.194\textwidth]{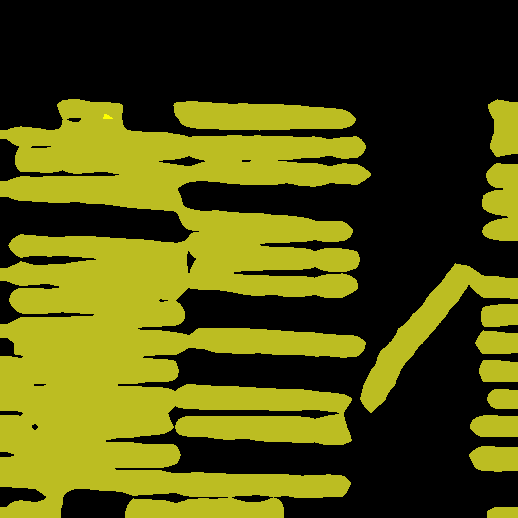} \\
\multicolumn{5}{@{}l@{}}{(b) iSAID validation, P0007.png, tile at $(1214, 486)$: large vehicle; pixel accuracy 82.6, 87.6, 88.5} \\[4pt]
\includegraphics[width=0.194\textwidth]{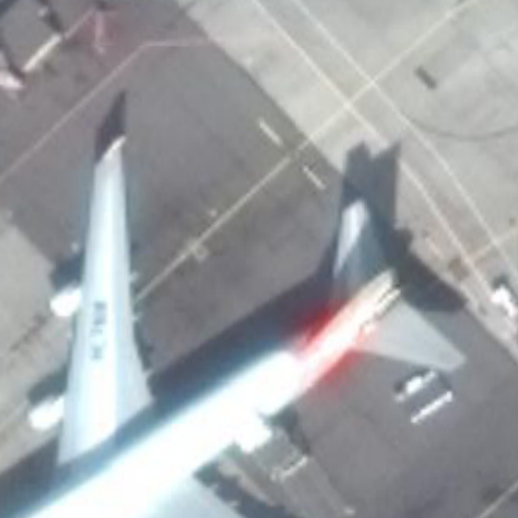} &
\includegraphics[width=0.194\textwidth]{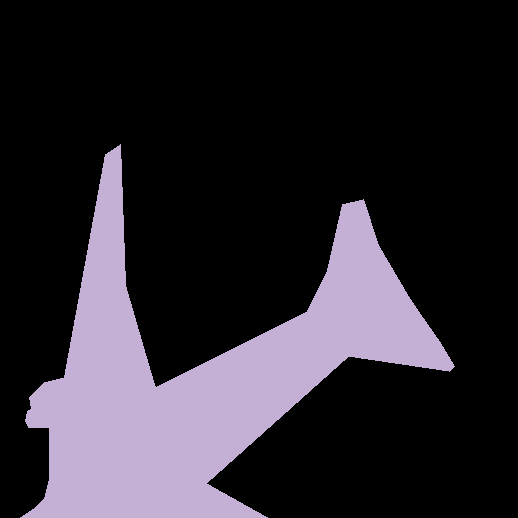} &
\includegraphics[width=0.194\textwidth]{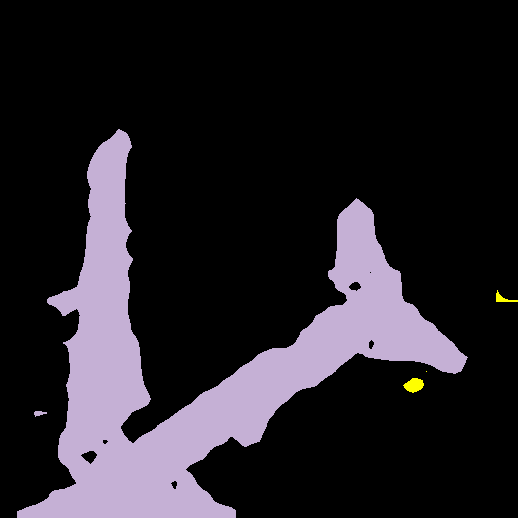} &
\includegraphics[width=0.194\textwidth]{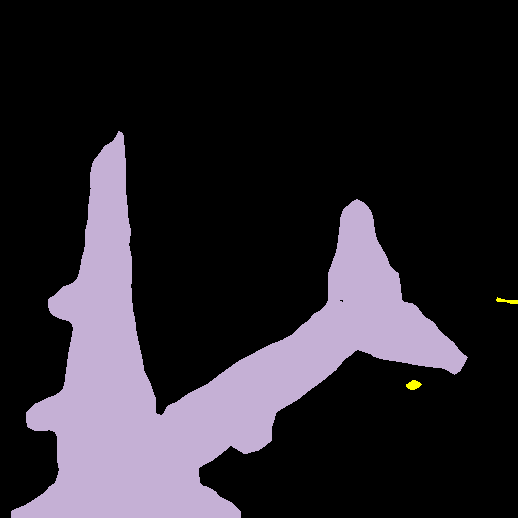} &
\includegraphics[width=0.194\textwidth]{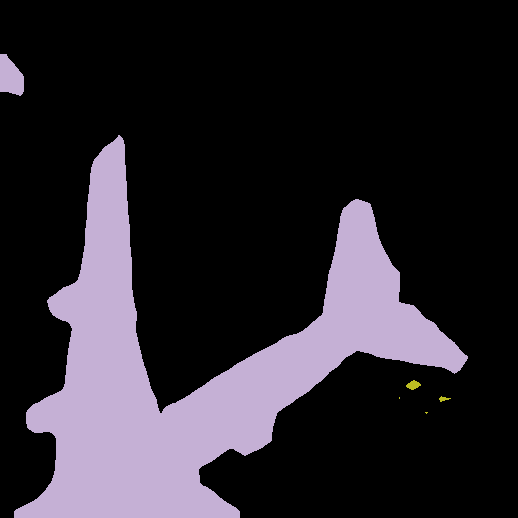} \\
\multicolumn{5}{@{}l@{}}{(c) iSAID validation, P1147.png, tile at $(1972, 462)$: plane; pixel accuracy 93.6, 95.8, 95.7} \\[4pt]
\includegraphics[width=0.194\textwidth]{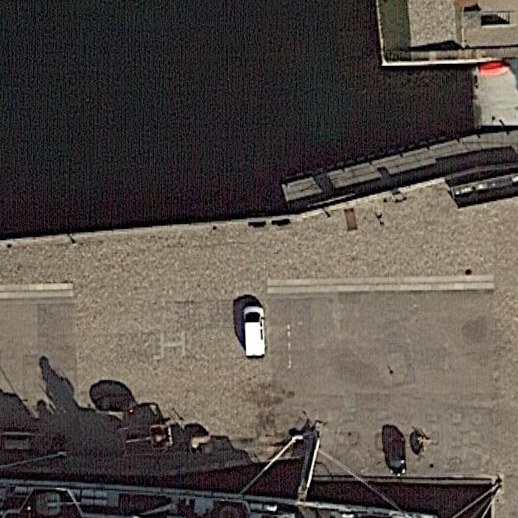} &
\includegraphics[width=0.194\textwidth]{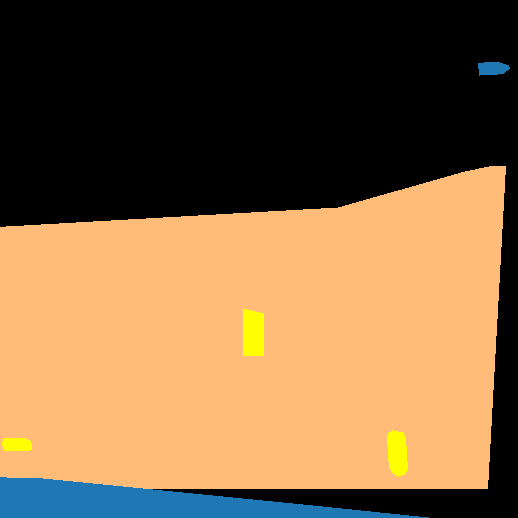} &
\includegraphics[width=0.194\textwidth]{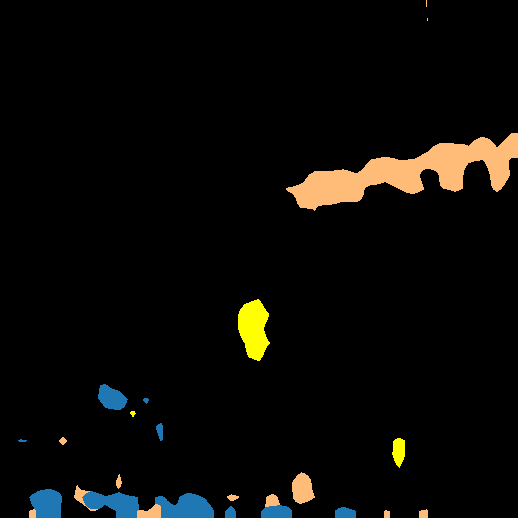} &
\includegraphics[width=0.194\textwidth]{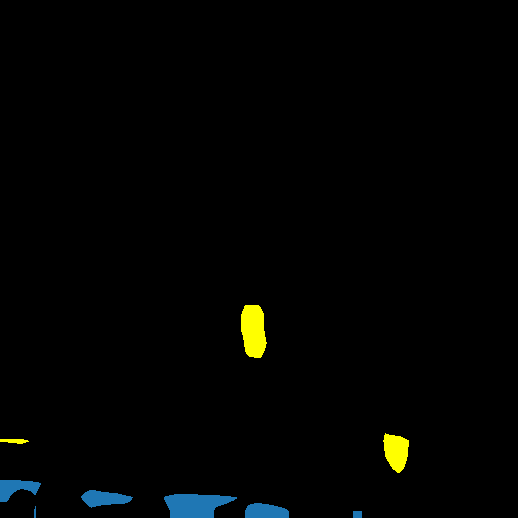} &
\includegraphics[width=0.194\textwidth]{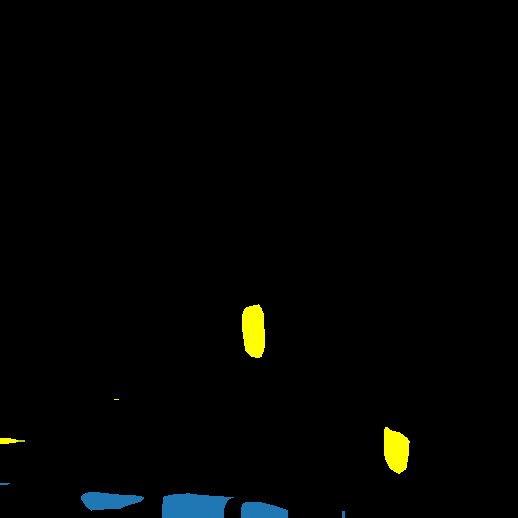} \\
\multicolumn{5}{@{}l@{}}{(d) iSAID validation, P2789.png, tile at $(2984, 1034)$: harbor; pixel accuracy 41.8, 43.9, 43.9} \\[4pt]
\includegraphics[width=0.194\textwidth]{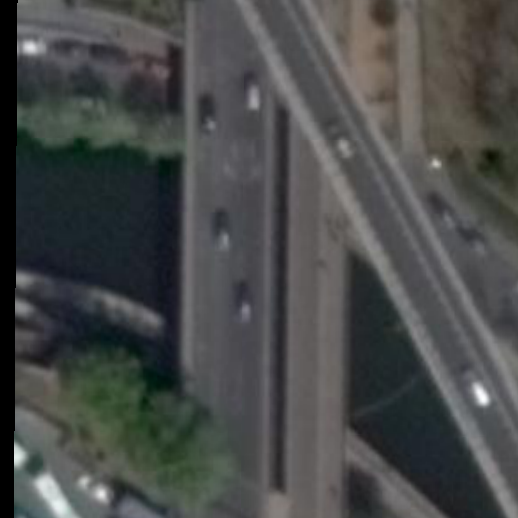} &
\includegraphics[width=0.194\textwidth]{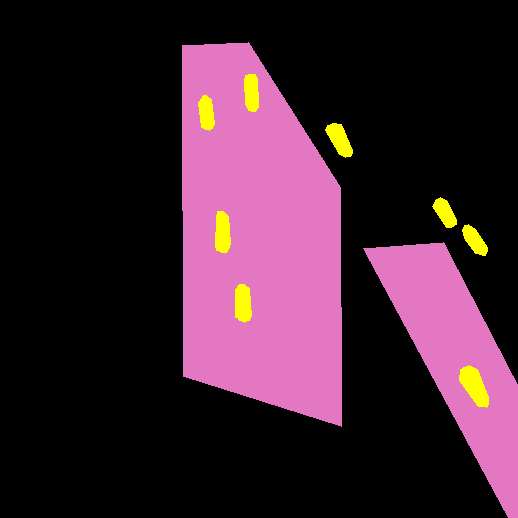} &
\includegraphics[width=0.194\textwidth]{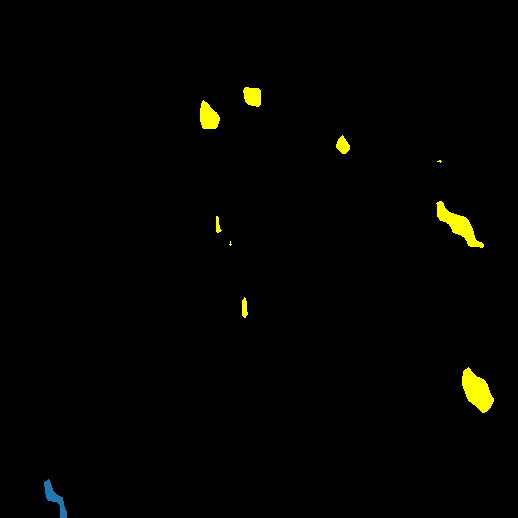} &
\includegraphics[width=0.194\textwidth]{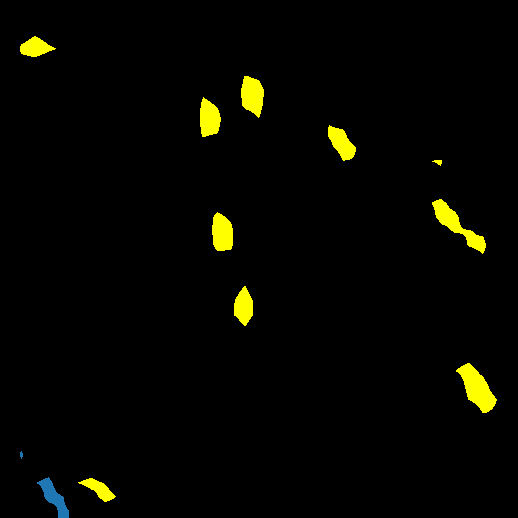} &
\includegraphics[width=0.194\textwidth]{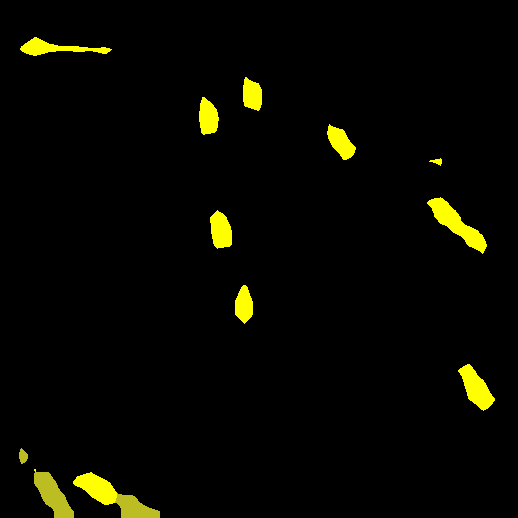} \\
\multicolumn{5}{@{}l@{}}{(e) iSAID validation, P1471.png, tile at $(2516, 0)$: bridge; pixel accuracy 74.0, 74.2, 73.4} \\[4pt]
\end{tabular}

\caption{iSAID validation tiles (the 518-pixel evaluation grid) and the predictions
of the frozen probe, LoRA $r=32$ and full fine-tuning (ViT-B/14, seed 0, final epoch; trainable parameters in parentheses), chosen by ground truth alone: the tile with the most pixels of the
field-scale classes (baseball diamond, ground track field, roundabout, soccer
field), then the tile with the most pixels of each of large vehicle, plane, harbor
and bridge, skipping tiles already chosen; the tile with the most small-vehicle
pixels is the example in Fig.~\mainref{fig:qualitative}{4}. Pixel accuracy on the
tile in the order of the columns. Tile positions: row and column of the top-left pixel.}
\label{fig:S2}
\end{figure}

\end{document}